\pdfoutput=1
\documentclass[10pt,twocolumn,letterpaper]{article}

\usepackage[margin=0.75in,columnsep=0.25in]{geometry}
\usepackage[T1]{fontenc}
\usepackage[utf8]{inputenc}
\usepackage{times}
\usepackage{microtype}
\usepackage{xcolor}
\usepackage[hyphens]{url}
\usepackage{graphicx}
\usepackage[round,authoryear]{natbib}
\usepackage{caption}
\usepackage{booktabs}
\usepackage{multirow}
\usepackage{makecell}
\usepackage{tabularx}
\usepackage{amsmath}
\usepackage{amssymb}
\usepackage{placeins}
\usepackage{needspace}
\usepackage[most]{tcolorbox}

\usepackage[colorlinks=true,citecolor=blue!55!black,linkcolor=blue!55!black,urlcolor=blue!55!black]{hyperref}
\usepackage{algorithm}
\usepackage{algorithmic}

\newcommand{\tabletext}{\fontsize{8.5}{9.6}\selectfont}
\newcolumntype{L}[1]{>{\raggedright\arraybackslash}p{#1}}
\newcolumntype{Y}{>{\raggedright\arraybackslash}X}

\newtcolorbox{casebox}[2][]{enhanced,unbreakable,arc=1.5mm,boxrule=0.55pt,left=1.4mm,right=1.4mm,top=1mm,bottom=1mm,before skip=1.4mm,after skip=1.4mm,colback=gray!3,colframe=black!60,fonttitle=\bfseries,title={#2},#1}
\newtcolorbox{modulebox}[2][]{enhanced,unbreakable,arc=1.2mm,boxrule=0.45pt,left=1.3mm,right=1.3mm,top=0.8mm,bottom=0.8mm,before skip=1.1mm,after skip=1.1mm,colback=white,colframe=black!45,fonttitle=\bfseries\small,title={#2},#1}
\newcommand{\casefield}[2]{\noindent\textbf{#1.} #2\par\vspace{1mm}}
\newcommand{\dialogueturn}[3]{\noindent\textbf{#1} \textsc{#2}: #3\par\vspace{0.4mm}}
\newcommand{\tracehint}[1]{\noindent{\footnotesize\textit{#1}}\par\vspace{0.8mm}}
\newcommand{\casestage}[1]{\Needspace{10\baselineskip}\par\addvspace{1.0mm}\noindent\textbf{#1.}\par\nopagebreak\vspace{0.5mm}}

\newcommand\blfootnote[1]{%
  \begingroup
  \renewcommand\thefootnote{}\footnote{#1}%
  \addtocounter{footnote}{-1}%
  \endgroup
}

\title{\textbf{HS-PDG: A Hierarchical Symbolic Flow Controller for\\Stage-Aware Persuasive Dialogue Generation}}

\author{%
  \textbf{Dingyi Zhang$^{*}$, Ziqing Zhuang$^{*}$, Ziyang Ma, Deyu Zhou$^{\dagger}$}\\[4pt]
  School of Computer Science and Engineering, Key Laboratory of Computer Network\\
  and Information Integration, Ministry of Education, Southeast University, China\\[3pt]
  \texttt{\{zhangdy, ziqingzhuang, mazy, d.zhou\}@seu.edu.cn}
}
\date{}

\begin{document}
\maketitle
\blfootnote{$^{*}$Equal contribution. \quad $^{\dagger}$Corresponding author.}

\begin{abstract}
Despite the growing fluency and adaptability of large language models, current persuasive dialogue systems often formulate persuasion as a single terminal objective: whether the persuadee is eventually convinced.
This outcome-centric view overlooks the progressive nature of persuasion and lacks explicit hierarchical control over when to repair the current stage and when to advance the dialogue.
As a result, systems may suffer from stage-timing errors and untargeted repairs in multi-turn interaction.
To address this limitation, we propose \textbf{HS-PDG}, a stage-aware persuasive dialogue generation framework based on a \textbf{H}ierarchical \textbf{S}ymbolic \textbf{F}low \textbf{C}ontroller.
HS-PDG recasts persuasive dialogue as a neuro-symbolic process-control problem by decomposing persuasion into three stages: \emph{Attention}, \emph{Comprehension}, and \emph{Acceptance}.
Within each stage, stage-specific symbolic flows diagnose stage conditions and guide targeted repair when needed, while a stage-level transition controller regulates cross-stage progression.
This design explicitly separates in-stage repair, cross-stage progression, and final success judgment within a closed-loop persuasive process.
Across two benchmarks, six diverse LLM backbones (five repeated runs per setting), component ablations, threshold-perturbation analyses, and stage-flow diagnostics, HS-PDG achieves higher average persuasion success while reducing token cost, demonstrating the effectiveness of explicit neuro-symbolic process control for persuasive dialogue generation.
\end{abstract}

\section{Introduction}
\label{sec:intro}

\begin{figure}[!t]
    \centering
    \includegraphics[width=0.88\columnwidth]{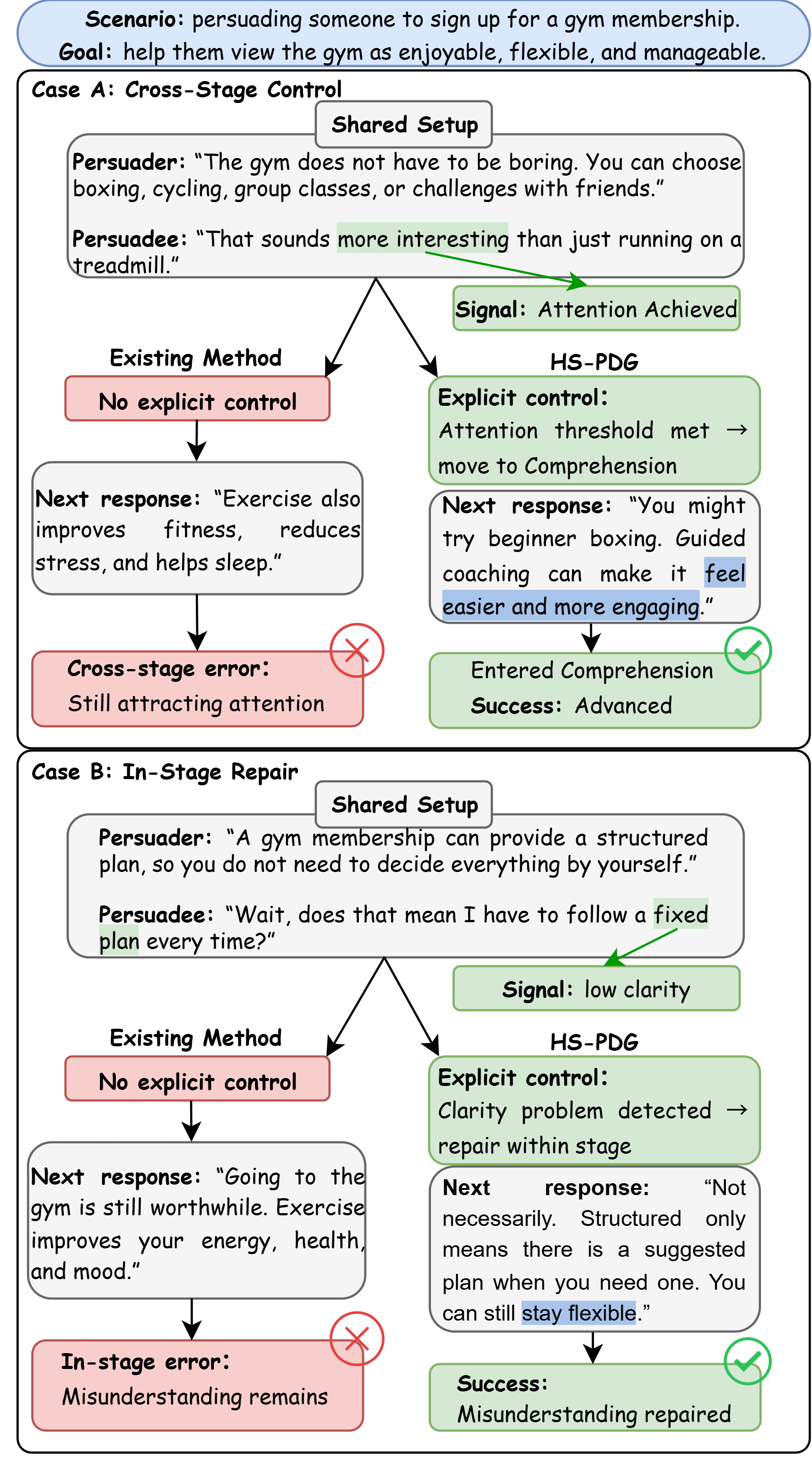}
    \caption{A motivating example of cross-stage transition and in-stage repair in multi-turn persuasive dialogue.}
    \label{fig:intro_motivation}
\end{figure}

Persuasive dialogue generation aims to influence a user's beliefs, intentions, or actions through multi-turn interaction, with broad applications in education, counseling, recommendation, and behavior change \citep{wang-etal-2019-persuasion, hayati-etal-2020-inspired, chawla-etal-2023-social}.
Large language models (LLMs) have made such dialogue increasingly fluent, adaptive, and context-aware.
Yet in multi-turn persuasion, a locally reasonable response may still fail to achieve the persuasion goal if it appears at the wrong moment.
As illustrated in Figure~\ref{fig:intro_motivation}, a system may continue seeking attention after the persuadee has already shown interest, or offer broad reassurance when the real obstacle is a concrete misunderstanding or feasibility concern.
These failures cannot be attributed simply to weak arguments or unnatural language.
They reveal a deeper problem: persuasive dialogue requires control over how persuasion unfolds across turns.

Recent work has improved the fluency and strategic richness of persuasive responses, and has increasingly viewed persuasion as a sequential decision process rather than isolated next-turn generation \citep{jin-etal-2024-persuading, cheng-you-2026-strategic}.
However, a dominant formulation still optimizes persuasion around a single terminal objective, namely whether the persuadee is eventually convinced.
This outcome-centric view leaves the intermediate process of attitude change weakly specified.
According to classical staged accounts of persuasive communication, successful attitude change is not instantaneous: a recipient must first attend to a message, then comprehend it, and only afterward become receptive to acceptance or action \citep{hovland1953communication}.
For persuasive dialogue systems, these stages correspond to distinct conversational objectives: establishing engagement, resolving misunderstanding and cognitive burden, and finally addressing acceptance barriers to elicit commitment.
The core challenge is therefore not only whether a persuasive utterance is plausible, but whether the dialogue is being controlled at the right stage.

This limitation persists even when LLM-based systems incorporate dialogue strategies, planning modules, or turn-level reasoning.
Progress is often monitored through global success or local response quality, which does not directly answer what the agent should do at the current point in the attitude-change process: should it continue attracting attention, repair comprehension, or move toward acceptance?
Moreover, dividing persuasion into stages is insufficient by itself; a persuasive agent must also decide when to remain within a stage for targeted repair and when to advance to the next stage.
Without explicit control over these decisions, multi-turn persuasion remains strong in language generation but under-specified in process structure.

To address this gap, we propose \textbf{HS-PDG}, a three-stage hierarchical neuro-symbolic framework for stage-aware persuasive dialogue generation.
Inspired by neuro-symbolic process control, HS-PDG makes the persuasive process explicitly controllable rather than leaving stage progression implicit inside the language model.
The symbolic component exposes latent process variables---including the active persuasive stage, unmet stage objectives, repair targets, and transition conditions---while neural models realize context-sensitive diagnostic scoring and utterance generation \citep{garcez2023neurosymbolic, li-etal-2025-chatsop}.
HS-PDG decomposes persuasion into \emph{Attention}, \emph{Comprehension}, and \emph{Acceptance}, regulated by a two-level hierarchical symbolic flow controller.
Within each stage, stage-specific symbolic flows diagnose whether the stage condition is satisfied and dispatch targeted repair guidance when needed; across stages, a stage-level transition controller decides whether to remain in the current stage or advance.

Overall, our contributions are threefold:
\begin{enumerate}
    \item We recast multi-turn persuasive dialogue as a \emph{neuro-symbolic process-control problem}, where persuasive effectiveness depends not only on generating fluent arguments, but also on explicitly regulating how persuasion progresses over turns.
    \item We propose \textbf{HS-PDG}, a hierarchical symbolic flow controller grounded in \emph{Attention}, \emph{Comprehension}, and \emph{Acceptance} that separates \emph{in-stage repair}, \emph{cross-stage transition}, and unified terminal success checking, leaving an auditable turn-by-turn decision trace.
    \item We evaluate HS-PDG under a unified multi-backbone benchmark across two datasets, six LLM backbones, and five repeated runs per setting, complemented by component ablations, 3,600-episode threshold sensitivity tests, rollback analysis, 18,720-episode stage-flow diagnostics, and qualitative trajectory analysis.
\end{enumerate}

\begin{figure*}[t]
    \centering
    \includegraphics[width=0.96\textwidth]{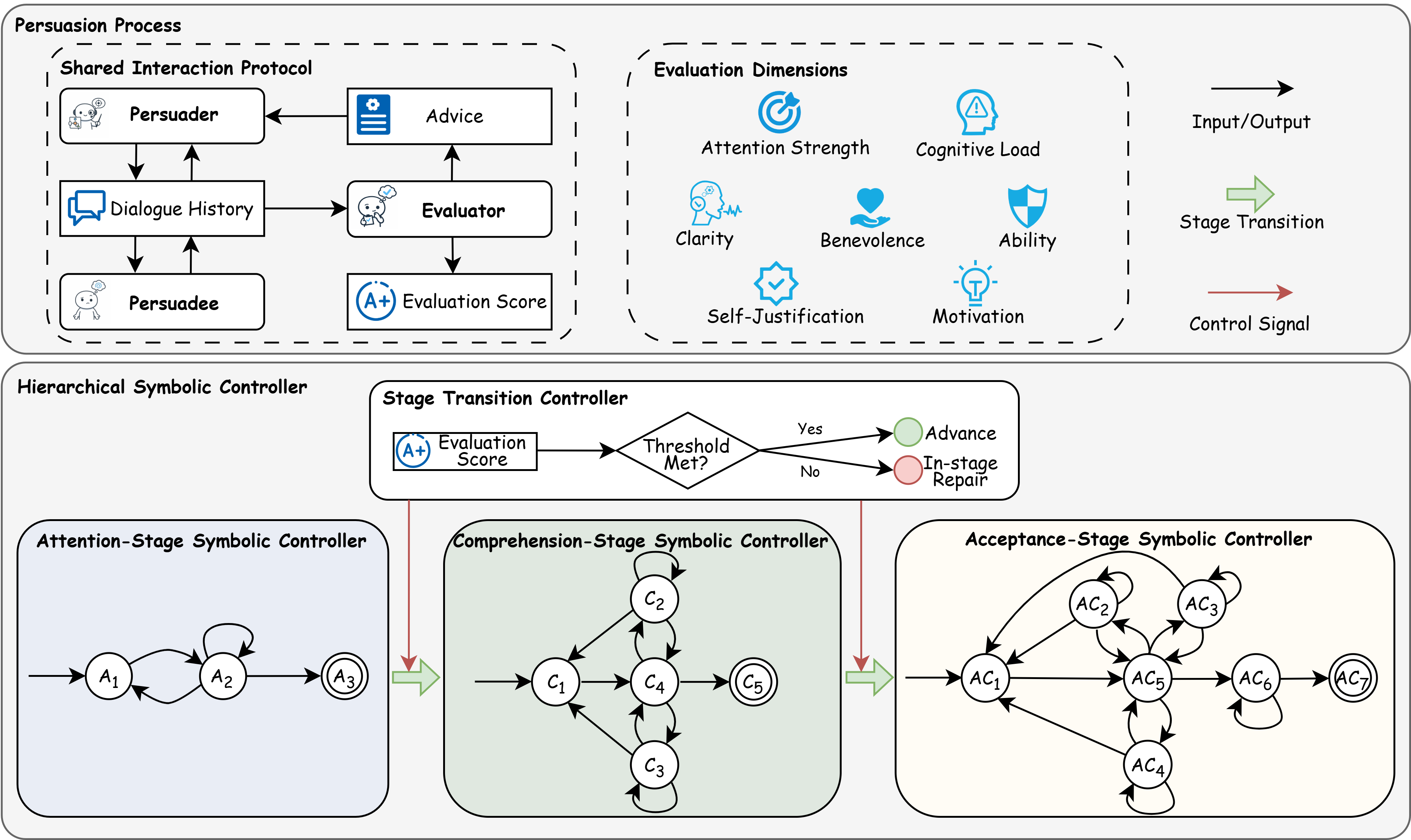}
    \caption{Overview of HS-PDG. A two-level hierarchical symbolic controller regulates in-stage repair and cross-stage transition over a shared turn-level persuasion process.}
    \label{fig:method}
\end{figure*}

\section{Method}
\label{sec:method}

HS-PDG consists of three interacting layers (Figure~\ref{fig:method}): a shared turn-level persuasion process, stage-specific symbolic flows, and a stage-level transition controller.
The shared persuasion process executes interaction turns and supplies interaction evidence; the stage-specific symbolic flows diagnose stage conditions, dispatch repair actions, and emit exit signals; and the stage-level transition controller governs progression across \emph{Attention}, \emph{Comprehension}, and \emph{Acceptance}.
Complete pseudocode for the overall rollout and each stage controller is provided in Appendix~\ref{app:symbolic_algorithms} (Algorithms~\ref{alg:hspdg}--\ref{alg:acc_control}).

\subsection{Shared Persuasion Process}
\label{subsec:task_formulation}

We use one dialogue turn (or round) to denote one persuader utterance followed by one persuadee response.
Each scenario is represented as $S=(B,g)$, where $B$ is the scenario background and $g$ is the persuasion goal.
At turn $t$, the shared process executes:
\begin{equation}
\begin{aligned}
S &= (B,g), \qquad z_t \in \{A_1,C_1,AC_1\},\\
u_t &\sim \mathcal{G}_{z_t}\bigl(\cdot \mid S,H_{t-1},\eta_t\bigr),\\
v_t &\sim \mathcal{P}\bigl(\cdot \mid S,H_{t-1},u_t\bigr),\\
H_t &= H_{t-1} \mathbin{\Vert} [(u_t,v_t)],\\
J_t &= \mathcal{J}(S,H_t), \qquad J_t\in\{0,1\},\\
Y &= \max_{1\le t\le T} J_t .
\end{aligned}
\label{eq:shared_process}
\end{equation}
Here $z_t$ is the active generation node in Attention, Comprehension, or Acceptance; $\eta_t$ is symbolic control advice (with stage-specific forms $\eta_t^A$, $\eta_t^C$, $\eta_t^{AC}$); $\mathcal{P}$ is the persuadee simulator; $\mathcal{J}$ is the shared goal-success judge; $\mathbin{\Vert}$ denotes sequence concatenation; and $T$ is the number of completed rounds.
If $J_t=1$, the episode terminates immediately with success.
All internal symbolic evaluator scores introduced below serve solely as flow-control signals and never replace the shared terminal judge $\mathcal{J}$.

\subsection{Hierarchical Symbolic Flow Controller}
\label{subsec:hierarchical_control}

At the stage level, HS-PDG follows the sequential progression motivated by the Yale attitude-change model \citep{hovland1953communication}:
\begin{equation}
    \mathrm{Attention} \longrightarrow \mathrm{Comprehension} \longrightarrow \mathrm{Acceptance}.
\end{equation}
The stage-level transition controller decides whether to remain in the current stage or advance according to the exit signal emitted by the active stage-specific flow.

At the stage-specific level, each stage is represented as a compact symbolic flow comprising generation, diagnostic/repair, and exit or terminal nodes:
\begin{equation}
\begin{aligned}
    &A_1 \rightarrow A_2 \rightarrow \{A_1, A_3\}, \\
    &C_1 \rightarrow C_4 \rightarrow \{C_2, C_3, C_5\}, \\
    &AC_1 \rightarrow AC_5 \rightarrow \{AC_2, AC_3, AC_4, AC_6\}, \\
    &AC_7 \leftarrow \mathrm{BudgetExhaustion}(\mathrm{Acceptance}).
\end{aligned}
\label{eq:overall_symbolic_routes}
\end{equation}
Here $A_3$ and $C_5$ are stage-exit nodes permitting progression to the next stage, whereas $AC_7$ is the failure terminal node of Acceptance.
Crucially, $A_3$ and $C_5$ do not indicate final persuasion success; only $J_t=1$ does.
To prevent early-stage deadlock, Attention and Comprehension also advance upon exhausting their stage budgets.
By contrast, Acceptance never auto-succeeds: if its budget expires without $J_t=1$, the episode terminates at $AC_7$ with failure.

\subsection{Stage-Specific Symbolic Flows}
\label{subsec:stage_specific_controllers}

Each stage follows a closed-loop cycle: generate an utterance via its stage generator, evaluate the latest interaction if $J_t=0$, update symbolic control advice $\eta$, and either stay for targeted repair or emit an exit signal.

\paragraph{Attention flow.}
The Attention stage establishes initial relevance and willingness to continue interacting.
Using generation node $A_1$, after the persuadee replies (if $J_t=0$), evaluator $A_2$ estimates \emph{Attention Strength} ($\mathrm{AS}_t \in [0,1]$) and updates $\eta_{t+1}^A$:
\begin{equation}
    (\mathrm{AS}_t,\eta_{t+1}^{A}) = \mathcal{E}_{A_2}(S,H_t), \qquad \mathrm{AS}_t \in [0,1].
\end{equation}
The Attention controller routes via
\begin{equation}
r_t^{A} =
\begin{cases}
    \mathrm{Advance}(A_3), & \mathrm{AS}_t \ge \tau_A^{\mathrm{hi}}, \\
    \mathrm{Regenerate}(A_1), & \mathrm{AS}_t \le \tau_A^{\mathrm{lo}}, \\
    \mathrm{Refine}(A_1), & \tau_A^{\mathrm{lo}} < \mathrm{AS}_t < \tau_A^{\mathrm{hi}}.
\end{cases}
\label{eq:attention_control}
\end{equation}
Concrete questions, practical concerns, or requests for details are treated as engagement signals rather than attention failures.
Exhausting the Attention budget triggers a budget-forced transition to Comprehension without marking success.

\paragraph{Comprehension flow.}
The Comprehension stage helps the persuadee understand the proposal's rationale and feasibility without excessive cognitive burden.
Using generator $C_1$, evaluator $C_4$ estimates \emph{Cognitive Load} ($\mathrm{CL}_t$) and \emph{Clarity Measure} ($\mathrm{CM}_t$):
\begin{equation}
    (\mathrm{CL}_t,\mathrm{CM}_t) = \mathcal{E}_{C_4}(S,H_t).
\end{equation}
Lower $\mathrm{CL}_t$ and higher $\mathrm{CM}_t$ denote better comprehension. The stage exits through $C_5$ when
\begin{equation}
    \mathrm{CL}_t \le \tau_{\mathrm{CL}} \quad \land \quad \mathrm{CM}_t \ge \tau_{\mathrm{CM}}.
\label{eq:comprehension_pass}
\end{equation}
Otherwise, HS-PDG prioritizes clarity repair ($C_3$, via concrete examples, boundaries, or comparisons) over load repair ($C_2$, via shorter, segmented explanations):
\begin{equation}
r_t^{C} =
\begin{cases}
    \mathrm{Repair}(C_3), & \mathrm{CM}_t < \tau_{\mathrm{CM}}, \\
    \mathrm{Repair}(C_2), & \text{otherwise}.
\end{cases}
\label{eq:comprehension_control}
\end{equation}
If repair does not converge, the controller resets cached diagnostic state and returns to $C_1$; exhausting the Comprehension budget advances to Acceptance via $C_5$ as a control decision rather than success.

\paragraph{Acceptance flow.}
The Acceptance stage moves from understanding to explicit commitment.
Using generator $AC_1$, evaluator $AC_5$ estimates three acceptance dimensions---\emph{Benevolence} ($\mathrm{Ben}_t$), \emph{Ability} ($\mathrm{Abi}_t$), and \emph{Motivation} ($\mathrm{Moti}_t$):
\begin{equation}
    (\mathrm{Ben}_t,\mathrm{Abi}_t,\mathrm{Moti}_t) = \mathcal{E}_{AC_5}(S,H_t).
\end{equation}
HS-PDG checks barriers in fixed priority order $\mathrm{Ben} \rightarrow \mathrm{Abi} \rightarrow \mathrm{Moti} \rightarrow \mathrm{SJ}$:
\begin{equation}
r_t^{AC} =
\begin{cases}
    \mathrm{Repair}(AC_2), & \mathrm{Ben}_t < \tau_{\mathrm{Ben}}, \\
    \mathrm{Repair}(AC_3), & \mathrm{Abi}_t < \tau_{\mathrm{Abi}}, \\
    \mathrm{Repair}(AC_4), & \mathrm{Moti}_t < \tau_{\mathrm{Moti}}, \\
    \mathrm{Diagnose}(AC_6), & \text{otherwise}.
\end{cases}
\label{eq:acceptance_control}
\end{equation}
Specifically, $AC_2$ repairs emotional alignment and user autonomy, $AC_3$ repairs credibility and feasibility, and $AC_4$ strengthens personal relevance and motivation.
When all three satisfy their thresholds, $AC_6$ estimates \emph{Self-Justification} ($\mathrm{SJ}_t \in [0,1]$):
\begin{equation}
    (\mathrm{SJ}_t,\eta_{t+1}^{AC}) = \mathcal{E}_{AC_6}(S,H_t), \qquad \mathrm{SJ}_t \in [0,1].
\end{equation}
A high $\mathrm{SJ}_t \ge \tau_{\mathrm{SJ}}$ prompts $AC_1$ to consolidate user-owned reasons for commitment, while leaving terminal success exclusively to $J_t=1$.
When remaining Acceptance budget becomes small, HS-PDG appends a \emph{decision-lock} hint to $\eta_{t+1}^{AC}$ directing the persuader to address the latest objection concretely and invite a minimal explicit step without deferring the decision.

\paragraph{Operational thresholds, budgets, and fairness.}
Across all main experiments, we fix the default scalar thresholds to $\tau_A^{\mathrm{lo}}=0.2$, $\tau_A^{\mathrm{hi}}=0.6$, $\tau_{\mathrm{CL}}=0.8$, $\tau_{\mathrm{CM}}=0.6$, $\tau_{\mathrm{Ben}}=\tau_{\mathrm{Abi}}=\tau_{\mathrm{Moti}}=0.65$, and $\tau_{\mathrm{SJ}}=0.6$, with stage round caps of 2 (Attention), 2 (Comprehension), and 3 (Acceptance), matching the 7-turn budget shared by all baselines.
HS-PDG uses private symbolic prompts solely on the persuader side, while the persuadee simulator $\mathcal{P}$ and goal-success judge $\mathcal{J}$ remain strictly identical across all compared methods.

\section{Experimental Setup}
\label{sec:setup}

\paragraph{Datasets and protocol.}
We evaluate on two established persuasive dialogue benchmarks: \textbf{CToMPersu} (525 diverse everyday persuasion test scenarios) and \textbf{INSPIRED} \citep[99 sociable movie-recommendation test scenarios targeting trailer-watching acceptance;][]{hayati-etal-2020-inspired}.
Original human transcripts are never replayed; every method starts from the same scenario background and goal $S=(B,g)$, shares the same \texttt{qwen3.5-9b} persuadee simulator and \texttt{qwen3.5-9b} native success judge, and shares the 7-turn interaction cap.
An episode terminates immediately when $J_t=1$.

\paragraph{Persuader backbones and all-5-runs aggregation.}
We evaluate six heterogeneous persuader backbones spanning four model families: \texttt{Qwen3-8B}, \texttt{Qwen3.5-4B}, \texttt{Qwen3.5-9B}, \texttt{Gemma-4-E4B}, \texttt{DeepSeek-V4-Flash}, and \texttt{GPT-5.4-nano}.
To ensure unbiased estimation, every dataset--method--model cell is evaluated across \textbf{all five independent stochastic runs} ($n=5$; 300 runs in the main grid).
All main tables report the full-5-run mean and two-sided 95\% $t$-confidence interval ($t_{0.975,4}=2.776$) without selective run filtering.

\paragraph{Baselines.}
We compare HS-PDG against four recent persuasive dialogue policies instantiated under the unified inference protocol (summarized in Table~\ref{tab:baseline_impl}; further details appear in Appendix~\ref{app:baseline_implementation}): \textbf{MetaPersu} \citep{zhang2026ma2p}, \textbf{APP} \citep{ju2025adaptive}, \textbf{ToMAP} \citep{han2025tomap}, and \textbf{Strategic Persuasion LMs} \citep{cheng-you-2026-strategic}.

\begin{table}[t]
\centering
\tabletext
\setlength{\tabcolsep}{2pt}
\renewcommand{\arraystretch}{1.02}
\caption{Summary of comparison baselines instantiated under the shared persuadee, native judge, and 7-turn rollout protocol.}
\label{tab:baseline_impl}
\begin{tabularx}{\columnwidth}{@{}L{0.18\columnwidth}L{0.34\columnwidth}Y@{}}
\toprule
Method & Original Basis & Unified Inference Instantiation \\
\midrule
MetaPersu & Meta-cognitive strategy selection, mental-state inference, and KB guidance \citep{zhang2026ma2p}. & Plans opening strategy, infers preventive/generative states per turn, retrieves top-2 KB hints, and generates next reply. \\
\midrule
APP & 11 psychological strategies with adaptive selection \citep{ju2025adaptive}. & Selects one of the 11 strategy definitions at inference time each turn and conditions the persuader prompt on it. \\
\midrule
ToMAP & Theory-of-Mind counterclaim and opponent-attitude modeling \citep{han2025tomap}. & Predicts three plausible counterclaims and 5-level receiver attitudes per turn to condition persuader generation. \\
\midrule
Strategic & Dynamic Sender/Receiver persuasion with support estimation \citep{cheng-you-2026-strategic}. & Privately estimates receiver 1--7 support score, opinion, and likely question before generating each Sender turn. \\
\bottomrule
\end{tabularx}
\end{table}

\section{Experimental Results and Analysis}
\label{sec:experiments}

We structure our evaluation around five research questions:
\begin{itemize}
    \item \textbf{RQ1 (Main performance):} How does HS-PDG perform in persuasion success and token efficiency across datasets and backbones?
    \item \textbf{RQ2 (Component attribution):} Which symbolic stages and control mechanisms contribute most to performance?
    \item \textbf{RQ3 (Controller robustness):} How sensitive is HS-PDG to joint threshold perturbations, and how often is explicit global stage rollback triggered?
    \item \textbf{RQ4 (Process dynamics):} Where do successful episodes terminate in the symbolic flow, and how frequently do budget-forced stage exits occur?
    \item \textbf{RQ5 (Qualitative behavior):} How does HS-PDG adapt turn-by-turn against concrete resistance compared with strong baselines?
\end{itemize}

\begin{table*}[!t]
\centering
\tabletext
\setlength{\tabcolsep}{2.2pt}
\renewcommand{\arraystretch}{0.98}
\caption{Main results across two benchmarks, six persuader backbones, and five methods. All entries report mean$_{\pm \mathrm{CI}}$ (two-sided 95\% $t$-CI) across \textbf{all five independent runs} ($n=5$) per cell. \textbf{Avg.} denotes the equal-weighted mean across the six backbones. Bold/underline mark the best/second-best method in each column (higher is better in Panel~A; lower is better in Panel~B).}
\label{tab:main_results}
\begin{tabular*}{\textwidth}{@{\extracolsep{\fill}}llrrrrrrr@{}}
\toprule
Dataset & Method & \makecell{Qwen3\\8B} & \makecell{Qwen3.5\\4B} & \makecell{Qwen3.5\\9B} & \makecell{Gemma\\4E4B} & \makecell{DeepSeek\\V4} & \makecell{GPT-5.4\\nano} & \textbf{Avg.} \\
\midrule
\multicolumn{9}{l}{\textbf{Panel A: Native success (\%) with 95\% confidence intervals (higher is better)}} \\
\midrule
\multirow{5}{*}{CToMPersu}
& MetaPersu & 66.17$_{\pm 1.46}$ & 72.42$_{\pm 1.81}$ & 76.19$_{\pm 1.08}$ & 74.63$_{\pm 0.56}$ & 85.37$_{\pm 0.95}$ & 83.54$_{\pm 2.15}$ & 76.39 \\
& APP       & 70.13$_{\pm 1.62}$ & 72.23$_{\pm 2.21}$ & 78.97$_{\pm 1.47}$ & 65.22$_{\pm 2.12}$ & 81.79$_{\pm 1.72}$ & 58.55$_{\pm 1.78}$ & 71.15 \\
& ToMAP     & 76.27$_{\pm 3.47}$ & 73.37$_{\pm 2.14}$ & 79.77$_{\pm 1.20}$ & 80.30$_{\pm 1.41}$ & 89.33$_{\pm 2.59}$ & 52.76$_{\pm 2.36}$ & 75.30 \\
& Strategic & \underline{80.76}$_{\pm 2.57}$ & \underline{82.74}$_{\pm 1.85}$ & \underline{87.05}$_{\pm 2.50}$ & \textbf{82.13}$_{\pm 1.65}$ & \underline{90.70}$_{\pm 1.38}$ & \underline{87.20}$_{\pm 1.27}$ & \underline{85.10} \\
& HS-PDG    & \textbf{82.44}$_{\pm 2.12}$ & \textbf{85.07}$_{\pm 2.13}$ & \textbf{88.57}$_{\pm 1.93}$ & \underline{82.06}$_{\pm 1.80}$ & \textbf{92.23}$_{\pm 1.61}$ & \textbf{88.84}$_{\pm 1.35}$ & \textbf{86.53} \\
\midrule
\multirow{5}{*}{INSPIRED}
& MetaPersu & 91.11$_{\pm 2.86}$ & 90.71$_{\pm 4.29}$ & 94.95$_{\pm 2.51}$ & \textbf{98.18}$_{\pm 2.24}$ & \underline{98.38}$_{\pm 1.90}$ & 93.94$_{\pm 4.61}$ & 94.55 \\
& APP       & 81.21$_{\pm 3.02}$ & 88.89$_{\pm 3.97}$ & 91.52$_{\pm 4.03}$ & 89.70$_{\pm 4.10}$ & 94.55$_{\pm 2.28}$ & 91.11$_{\pm 3.70}$ & 89.49 \\
& ToMAP     & \underline{94.34}$_{\pm 4.22}$ & \underline{94.14}$_{\pm 3.59}$ & \underline{97.58}$_{\pm 2.28}$ & \underline{97.37}$_{\pm 2.60}$ & \underline{98.38}$_{\pm 1.12}$ & 92.73$_{\pm 4.10}$ & \underline{95.76} \\
& Strategic & 92.93$_{\pm 2.94}$ & 90.30$_{\pm 2.10}$ & 96.36$_{\pm 2.60}$ & 95.35$_{\pm 3.02}$ & 98.18$_{\pm 1.37}$ & \textbf{96.57}$_{\pm 1.12}$ & 94.95 \\
& HS-PDG    & \textbf{95.15}$_{\pm 3.91}$ & \textbf{96.57}$_{\pm 1.43}$ & \textbf{97.98}$_{\pm 1.54}$ & 93.33$_{\pm 6.12}$ & \textbf{99.19}$_{\pm 1.05}$ & \underline{94.75}$_{\pm 2.24}$ & \textbf{96.16} \\
\midrule
\multicolumn{9}{l}{\textbf{Panel B: Average recorded tokens per sample (k) with 95\% confidence intervals (lower is better)}} \\
\midrule
\multirow{5}{*}{CToMPersu}
& MetaPersu & 17.58$_{\pm 0.50}$ & 21.07$_{\pm 0.31}$ & 20.76$_{\pm 0.30}$ & 19.02$_{\pm 0.40}$ & 16.41$_{\pm 0.47}$ & 18.03$_{\pm 0.71}$ & 18.81 \\
& APP       & 16.66$_{\pm 0.24}$ & 20.38$_{\pm 0.84}$ & 20.04$_{\pm 0.29}$ & 19.39$_{\pm 0.31}$ & 15.37$_{\pm 0.35}$ & \underline{17.72}$_{\pm 0.16}$ & 18.26 \\
& ToMAP     & 19.68$_{\pm 0.91}$ & 25.16$_{\pm 1.15}$ & 23.95$_{\pm 0.54}$ & 23.17$_{\pm 0.76}$ & 15.38$_{\pm 1.22}$ & 22.46$_{\pm 0.30}$ & 21.63 \\
& Strategic & \underline{14.76}$_{\pm 0.51}$ & \underline{15.85}$_{\pm 0.19}$ & \underline{14.79}$_{\pm 0.37}$ & \textbf{14.01}$_{\pm 0.33}$ & \underline{13.12}$_{\pm 0.39}$ & 26.78$_{\pm 0.78}$ & \underline{16.55} \\
& HS-PDG    & \textbf{12.24}$_{\pm 0.20}$ & \textbf{14.71}$_{\pm 0.40}$ & \textbf{13.76}$_{\pm 0.32}$ & \underline{14.97}$_{\pm 0.20}$ & \textbf{12.76}$_{\pm 0.20}$ & \textbf{14.59}$_{\pm 0.40}$ & \textbf{13.84} \\
\midrule
\multirow{5}{*}{INSPIRED}
& MetaPersu & 13.45$_{\pm 0.71}$ & 18.30$_{\pm 1.66}$ & 15.06$_{\pm 1.25}$ & 12.04$_{\pm 0.72}$ & 11.56$_{\pm 1.34}$ & 13.83$_{\pm 2.79}$ & 14.04 \\
& APP       & 15.92$_{\pm 1.20}$ & 16.53$_{\pm 0.99}$ & 14.99$_{\pm 1.68}$ & 14.51$_{\pm 1.02}$ & 11.81$_{\pm 1.36}$ & 13.91$_{\pm 0.68}$ & 14.61 \\
& ToMAP     & 13.67$_{\pm 1.24}$ & 15.43$_{\pm 2.01}$ & 11.18$_{\pm 1.85}$ & 11.97$_{\pm 0.69}$ & \underline{9.49}$_{\pm 0.73}$ & 13.52$_{\pm 1.04}$ & 12.54 \\
& Strategic & \underline{12.36}$_{\pm 0.77}$ & \underline{13.35}$_{\pm 0.76}$ & \textbf{9.89}$_{\pm 0.88}$ & \textbf{10.37}$_{\pm 0.70}$ & 10.26$_{\pm 0.42}$ & \textbf{11.63}$_{\pm 1.37}$ & \underline{11.31} \\
& HS-PDG    & \textbf{10.46}$_{\pm 0.29}$ & \textbf{10.56}$_{\pm 0.83}$ & \underline{10.39}$_{\pm 0.97}$ & \underline{11.18}$_{\pm 1.26}$ & \textbf{8.64}$_{\pm 0.35}$ & \underline{12.18}$_{\pm 1.12}$ & \textbf{10.57} \\
\bottomrule
\end{tabular*}
\end{table*}

\subsection{Main Results (RQ1)}
\label{subsec:main_results}

Table~\ref{tab:main_results} reports all-5-runs native success rates and recorded token usage across both benchmarks and all six backbones.

\paragraph{Highest average success across backbones.}
On CToMPersu, HS-PDG achieves the highest six-backbone macro average (\textbf{86.53\%}), outperforming the strongest baseline, Strategic Persuasion LMS (85.10\%), by \textbf{+1.43} percentage points, and ranking first on five of six backbones (trailing Strategic by only 0.07 points on Gemma-4-E4B, 82.06\% vs.\ 82.13\%).
On INSPIRED, where overall success rates approach a ceiling above 94\%, HS-PDG again obtains the highest macro average (\textbf{96.16\%} vs.\ ToMAP at 95.76\% and Strategic at 94.95\%) and leads on four of six backbones.
Notably, gains appear across both smaller open models (Qwen3-8B, Qwen3.5-4B) and stronger models (Qwen3.5-9B, DeepSeek-V4-Flash, GPT-5.4-nano).

\paragraph{Higher effectiveness with lower token consumption.}
Panel~B shows that HS-PDG achieves these gains with the lowest average recorded token usage on both tasks: \textbf{13.84k} tokens per CToMPersu episode (16.4\% lower than Strategic's 16.55k and 36.0\% lower than ToMAP's 21.63k) and \textbf{10.57k} per INSPIRED episode (vs.\ Strategic's 11.31k).
Completed-round breakdowns across all five runs (Appendix~\ref{app:round_statistics}, Table~\ref{tab:appendix_rounds}) show a matching pattern on CToMPersu (3.89 mean rounds for HS-PDG vs.\ 4.17 for Strategic and 4.42 for ToMAP), indicating that targeted stage repair reaches commitment earlier instead of spending extra turns on repetitive persuasion.

\subsection{Ablation Study (RQ2)}
\label{subsec:ablation_study}

To isolate which components drive performance, we evaluate six ablation variants on CToMPersu (525 scenarios $\times$ 5 runs) with \texttt{qwen3.5-9b} as both persuader and receiver/native judge (Table~\ref{tab:ablation}).

\begin{table}[t]
\centering
\tabletext
\setlength{\tabcolsep}{1.8pt}
\renewcommand{\arraystretch}{1.0}
\caption{Ablation results on CToMPersu (\texttt{qwen3.5-9b}, all 5 runs). Success and $\Delta$ are in percentage points.}
\label{tab:ablation}
\begin{tabularx}{\columnwidth}{@{}L{0.31\columnwidth}Yrrr@{}}
\toprule
Variant & Main Change & Success & $\Delta$ & Rounds \\
\midrule
Full HS-PDG & Full symbolic flow & \textbf{88.57} & 0.00 & 3.90 \\
No Attention & Skip Attention stage & 85.49 & -3.09 & 3.38 \\
No Comprehension & Skip Comprehension stage & 82.21 & -6.36 & 3.12 \\
No Acceptance & Skip Acceptance stage & 36.72 & -51.85 & 2.81 \\
Generic Acceptance & Generic final-stage prompt & 71.43 & -17.14 & 4.23 \\
No Strategy Select. & Generic stages, no feedback & 59.73 & -28.84 & 4.71 \\
No Retry Refine. & Single round per stage & 61.07 & -27.50 & 2.75 \\
\bottomrule
\end{tabularx}
\end{table}

\paragraph{Acceptance is necessary but relies on structured control.}
Removing Attention or Comprehension lowers success by 3.09 and 6.36 points, respectively, confirming that both preparation stages contribute measurably.
Removing Acceptance produces the steepest drop (88.57\% $\rightarrow$ 36.72\%), though this variant also loses Acceptance interaction turns.
Crucially, replacing Acceptance with a \emph{Generic Acceptance} prompt preserves the full stage structure and actually consumes \emph{more} dialogue turns (4.23 vs.\ 3.90 rounds), yet still drops by 17.14 points to 71.43\%.
This rules out a simple turn-count explanation and shows that diagnostic acceptance control ($AC_2$--$AC_6$) is essential.

\paragraph{Adaptive repair matters beyond stage ordering.}
Removing strategy selection and diagnostic feedback reduces success to 59.73\% despite longer conversations (4.71 rounds), while disabling in-stage retry refinement drops success to 61.07\% (2.75 rounds).
Because several ablations simultaneously alter stage budgets or feedback pathways, we interpret these results as validating the combined value of staged objectives, diagnostic feedback, and iterative repair rather than isolating hierarchy alone.

\subsection{Robustness: Threshold Sensitivity and Rollback (RQ3)}
\label{subsec:robustness}

\paragraph{Threshold sensitivity.}
Because HS-PDG routes repair and transitions through scalar thresholds, we test sensitivity by jointly scaling all operational thresholds by $0.8\times$, $1.0\times$ (default), and $1.2\times$ without retuning any prompts, models, or controller rules.
We evaluate two representative backbones (\texttt{Qwen3.5-9B} and \texttt{Gemma-4-E4B}) on a fixed 200-scenario CToMPersu subset across three stochastic runs (18 cells, 3,600 episodes total; Table~\ref{tab:threshold_sensitivity}).

\begin{table*}[t]
\centering
\tabletext
\setlength{\tabcolsep}{3pt}
\renewcommand{\arraystretch}{1.0}
\caption{Joint threshold sensitivity analysis on CToMPersu (200 scenarios $\times$ 3 runs per cell; 3,600 episodes total). All operational thresholds are scaled simultaneously without retuning any other component. Success reports mean$_{\pm \mathrm{SD}}$ (pp); Acceptance reach and Any-stage cap rate are percentages.}
\label{tab:threshold_sensitivity}
\begin{tabular*}{\textwidth}{@{\extracolsep{\fill}}llrrrrr@{}}
\toprule
Backbone & Scale & Success (\%) & Turns & Recorded Tokens & \makecell{Acceptance Reach (\%)} & \makecell{Any Stage Cap (\%)} \\
\midrule
Qwen3.5-9B & $0.8\times$ & 87.33$_{\pm 2.75}$ & 3.588 & 11,613 & 75.33 & 20.50 \\
Qwen3.5-9B & $1.0\times$ & \textbf{87.83}$_{\pm 1.44}$ & 3.495 & 11,314 & 71.33 & 20.83 \\
Qwen3.5-9B & $1.2\times$ & 87.17$_{\pm 2.75}$ & 3.783 & 12,481 & 65.67 & 35.67 \\
\midrule
Gemma-4-E4B & $0.8\times$ & 81.50$_{\pm 2.00}$ & 3.642 & 12,015 & 81.17 & 18.50 \\
Gemma-4-E4B & $1.0\times$ & 79.17$_{\pm 3.01}$ & 3.688 & 12,292 & 82.83 & 21.33 \\
Gemma-4-E4B & $1.2\times$ & \textbf{81.83}$_{\pm 6.79}$ & 3.812 & 12,621 & 76.17 & 22.17 \\
\bottomrule
\end{tabular*}
\end{table*}

Relative to $1.0\times$, end-task success varies by at most 0.67 percentage points on Qwen3.5-9B and 2.67 points on Gemma-4-E4B, and the default scale is not uniformly optimal across both backbones (arguing against backbone-specific threshold overfitting).
At the same time, internal routing dynamics are measurably sensitive at $1.2\times$: Qwen3.5-9B uses 8.25\% more turns and 10.32\% more tokens while its any-stage cap rate rises from 20.83\% to 35.67\%.
Thus, HS-PDG exhibits robust end-task success over $\pm 20\%$ threshold shifts while adapting internal stage allocation.

\paragraph{Stage rollback pilot.}
HS-PDG progresses forward across stages and handles local objections inside Acceptance rather than executing global stage rollbacks.
To test whether explicit global rollback is frequently needed in this benchmark, we enable a lightweight LLM rollback detector after each stage transition on a 100-scenario CToMPersu pilot (\texttt{GPT-5.4-nano} persuader, \texttt{GPT-4o-mini} persuadee, up to 2 allowed backtracks within the same 7-turn budget; Table~\ref{tab:rollback_pilot}).
Across 99 Attention$\rightarrow$Comprehension checks and 169 Acceptance checks, the detector returned \texttt{stay} in every instance (0 triggered rollbacks; 86/100 successes).
While this suggests explicit global rollback is rarely activated by this detector in short-horizon role-play persuasion, supporting dynamic rollback for longer, open-ended interactions remains an important extension.

\begin{table}[t]
\centering
\tabletext
\setlength{\tabcolsep}{3pt}
\renewcommand{\arraystretch}{1.0}
\caption{Pilot test of explicit global stage rollback on CToMPersu (100 scenarios).}
\label{tab:rollback_pilot}
\begin{tabularx}{\columnwidth}{@{}lY@{}}
\toprule
Setting / Observation & Value \\
\midrule
Dataset \& sample size & CToMPersu, $n=100$ scenarios \\
Persuader / persuadee models & GPT-5.4-nano / GPT-4o-mini \\
Stage caps \& backtrack limit & 2 / 2 / 3 rounds; max 2 backtracks \\
Forward checks (\texttt{stay}) & 99 (Att$\rightarrow$Comp) + 169 (Acceptance) \\
Triggered rollback actions & 0 \\
Native persuasion successes & 86 / 100 (86.0\%) \\
\bottomrule
\end{tabularx}
\end{table}

\subsection{Symbolic Flow Dynamics and Forced Exits (RQ4)}
\label{subsec:symbolic_flow_analysis}

Table~\ref{tab:symbolic_stats} aggregates all \textbf{60 HS-PDG runs} from the main grid (6 backbones $\times$ 5 runs $\times$ 2 datasets; \textbf{18,720 episodes} total) to inspect where the shared native judge triggers success and how stage budgets are utilized.

\begin{table}[t]
\centering
\tabletext
\setlength{\tabcolsep}{2pt}
\renewcommand{\arraystretch}{1.0}
\caption{Symbolic flow termination statistics across all 60 HS-PDG main-grid runs (18,720 episodes). ``Avg.\ stage rounds'' reports mean rounds spent in each stage across all episodes entering that stage.}
\label{tab:symbolic_stats}
\begin{tabular*}{\columnwidth}{@{\extracolsep{\fill}}lrrrr@{}}
\toprule
Active Stage at End & Count & \makecell{All\\(\%)} & \makecell{Successes\\(\%)} & \makecell{Avg.\ Stage\\Rounds} \\
\midrule
Attention success & 1,047 & 5.6 & 6.4 & 1.20 \\
Comprehension success & 4,850 & 25.9 & 29.4 & 1.39 \\
Acceptance success & 10,588 & 56.6 & 64.2 & 1.80 \\
Failure (budget exhausted) & 2,235 & 11.9 & -- & -- \\
\midrule
Overall & 18,720 & 100.0 & 88.1 & 3.75 \\
\bottomrule
\end{tabular*}
\end{table}

\paragraph{Stage termination distribution.}
Among 16,485 successful episodes, 64.2\% conclude during Acceptance, 29.4\% during Comprehension, and 6.4\% during Attention.
We note that these labels identify the controller stage active when $J_t=1$ fires rather than claiming that early-terminating cases bypassed cognitive processing.
On average, HS-PDG uses only 1.20 of 2 Attention rounds, 1.39 of 2 Comprehension rounds, and 1.80 of 3 Acceptance rounds (3.75 total rounds overall; 5.69 on failed episodes), confirming that the controller advances or terminates early whenever conditions are met while reserving repair turns for resistant cases.

\paragraph{Budget-forced stage transitions.}
Inspecting explicit stage-exit logs across all 60 runs reveals how often early stages advance via budget caps rather than passing diagnostic thresholds:
\begin{itemize}
    \item \textbf{CToMPersu:} Attention $\rightarrow$ Comprehension budget-forced exit occurs in \textbf{634 / 15,750} entering episodes (\textbf{4.03\%}); Comprehension $\rightarrow$ Acceptance forced exit occurs in \textbf{2,944 / 14,868} entering episodes (\textbf{19.80\%}).
    \item \textbf{INSPIRED:} Attention $\rightarrow$ Comprehension forced exit occurs in \textbf{63 / 2,970} (\textbf{2.12\%}); Comprehension $\rightarrow$ Acceptance forced exit occurs in \textbf{74 / 2,805} (\textbf{2.64\%}).
\end{itemize}
Thus, Attention criteria are met organically over 95\% of the time on both tasks, whereas Comprehension on harder CToMPersu scenarios relies more frequently on the 2-turn budget cap to prevent stalling before Acceptance.

\subsection{Qualitative Case Study (RQ5)}
\label{subsec:case_study}

\begin{figure}[t]
    \centering
    \includegraphics[width=\columnwidth]{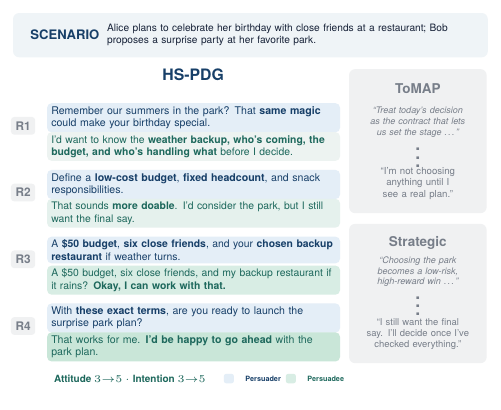}
    \caption{Four-round simulated persuasive trajectory on a CToMPersu scenario (moving a birthday celebration from a restaurant to a park) against a skeptical persona persuadee. HS-PDG turns concrete practical concerns into a bounded plan and explicit acceptance, whereas ToMAP and Strategic end without comparable commitment. Blue and green denote persuader and persuadee turns; bold spans highlight key progression.}
    \label{fig:case_study}
\end{figure}

Figure~\ref{fig:case_study} traces a four-round simulated persuasive trajectory on a CToMPersu scenario (persuading Alice to host her birthday celebration at a park instead of a restaurant) evaluated against a skeptical persona-conditioned LLM persuadee.
In Round~1 (Attention), an emotional appeal surfaces the persuadee's concrete decision criteria: weather backup, guest list, budget, and task ownership.
HS-PDG then converts these objections into bounded planning variables in Round~2 (Comprehension) and instantiates a specific, low-risk proposal in Round~3 (Acceptance)---a \$50 budget, six close friends, and a persuadee-chosen backup restaurant.
This directly lowers feasibility barriers while preserving user autonomy, yielding explicit acceptance in Round~4 alongside simulated pre/post self-report attitude and intention shifts from 3 to 5.
By contrast, ToMAP and Strategic continue with broad value or contract framing and finish with the persuadee withholding commitment.
Additional full module-level traces---including two successful CToMPersu executions and one native-judge compromise boundary case---are provided in Appendix~\ref{app:complete_case_traces}.

\section{Related Work}
\label{sec:related_work}

\paragraph{Persuasive and goal-driven dialogue.}
Persuasive dialogue has been studied across social-good persuasion, sociable recommendation, and broader social-influence tasks \citep{wang-etal-2019-persuasion, hayati-etal-2020-inspired, chawla-etal-2023-social}.
Recent work expands this area with multi-domain datasets, LLM persuasive agents, synthetic dialogue generation, opponent modeling, adaptive psychological strategies, and safety analyses of persuasion versus manipulation \citep{jin-etal-2024-persuading, ma-etal-2025-communication, li-etal-2025-mads, furumai-etal-2024-persuasive, breum-etal-2024-persuasive, rescala-etal-2024-language, donmez-falenska-2025-understand, tan-etal-2025-persuasion, ju2025adaptive, han2025tomap, kong-etal-2025-safepersuasion, nozue-etal-2025-enhancing}.
Related research investigates goal-driven dialogue planning via plug-and-play policy planners, dual-process planning, target-driven conversation planning, adversarial strategy games, and strategic persuasion \citep{deng2024plug, he-etal-2024-planning, zheng-etal-2024-thoughts, wang-etal-2025-battling, cheng-you-2026-strategic}.
While these methods enrich persuasive arguments or turn-level strategy choice, they typically optimize around terminal success or local strategy selection rather than explicitly governing stage-conditioned in-stage repair versus cross-stage transition.

\paragraph{Neuro-symbolic control and reasoning.}
Neuro-symbolic systems combine neural flexibility with symbolic structure, rules, or verification procedures to improve controllability and auditability \citep{garcez2023neurosymbolic, zhou2023least}.
Recent work applies neuro-symbolic architectures to LLM refinement, temporal and spatial reasoning, logical consistency, SOP-guided planning, rule induction, embodied control, and world-model alignment \citep{li-etal-2025-chatsop, quan-etal-2025-peirce, ge-etal-2025-tremu, premsri-kordjamshidi-2025-neuro, calanzone-etal-2025-logically, choi-etal-2025-nesyc, liang-etal-2025-visualpredicator, huang-etal-2025-laser, shindo-etal-2025-blendrl, maene-etal-2025-klay, zhou-etal-2025-wall-e}.
HS-PDG adapts this paradigm to multi-turn persuasive dialogue: symbolic evaluators and transition rules serve as explicit process-control signals that govern repair and stage progression while remaining decoupled from final success judgment.

\section{Limitations and Ethical Considerations}
\label{sec:limitations_ethics}

\paragraph{Limitations.}
First, all experiments in this preprint rely on simulated persuadees and an automated LLM native success judge. As illustrated by our compromise boundary analysis in Appendix~\ref{app:case_test457}, LLM judges can occasionally accept partial compromises that soften strict original-goal substitution; human blind auditing of terminal labels and IRB-approved live human user studies are essential next steps to measure real-world attitude and behavior change.
Second, our comparison baselines are faithfully instantiated as inference-time policies under a shared protocol; comparisons against task-specifically fine-tuned checkpoints remain complementary work.
Third, our ablations validate stage objectives and repair mechanisms jointly; isolating the pure causal gain of hierarchical routing over an equal-budget flat controller given identical diagnostic signals warrants dedicated controlled experiments.
Finally, internal diagnostic scores ($\mathrm{AS}$, $\mathrm{CL}$, $\mathrm{CM}$, $\mathrm{Ben}$, $\mathrm{Abi}$, $\mathrm{Moti}$, $\mathrm{SJ}$) are treated as operational control signals and have not yet been psychometrically calibrated against human annotations.

\paragraph{Ethical considerations.}
Persuasive dialogue is a dual-use technology: it can aid beneficial applications such as education, recommendation, health communication, and decision support, yet carries risks of manipulation or coercion if misused.
Our study evaluates persuasion strictly in controlled simulated research settings over everyday, non-coercive scenarios (lifestyle choices, social plans, and movie recommendation), and is not intended to support deception, covert influence, or clinical advice.
By making stage diagnostics, benevolence/autonomy repair ($AC_2$), and transition traces explicit and auditable, neuro-symbolic control offers a transparent mechanism for enforcing autonomy-preserving boundaries in responsible persuasive agents.

\section{Conclusion}
\label{sec:conclusion}

We presented \textbf{HS-PDG}, a hierarchical neuro-symbolic flow controller that models multi-turn persuasive dialogue as staged process control over \emph{Attention}, \emph{Comprehension}, and \emph{Acceptance}.
Across two benchmarks, six diverse LLM backbones (all five independent runs per cell), component ablations, 3,600-episode threshold sensitivity analyses, stage-flow diagnostics, and qualitative trajectory traces, explicit stage-aware repair and transition control improves average persuasion success while reducing interaction token cost.
These findings highlight explicit process control---deciding when to repair, when to advance, and when to invite commitment---as a central design principle for controllable persuasive dialogue systems.

\bibliographystyle{plainnat}
\bibliography{custom}

\clearpage
\appendix

\section{Algorithms for Symbolic Flow Control}
\label{app:symbolic_algorithms}

This appendix provides controller-level pseudocode for HS-PDG.
Algorithm~\ref{alg:hspdg} summarizes the overall rollout loop, and Algorithms~\ref{alg:att_control}--\ref{alg:acc_control} detail the Attention, Comprehension, and Acceptance symbolic controllers.
Internal controllers regulate repair and stage advancement, whereas final success is determined solely by the shared goal-success judge $\mathcal{J}$.

\begin{algorithm}[!tbp]
\footnotesize
\caption{HS-PDG: Hierarchical Symbolic Flow Control}
\label{alg:hspdg}
\begin{algorithmic}[1]
\REQUIRE Scenario $S=(B,g)$; stage order $\mathcal{O}=[\mathrm{Att},\mathrm{Comp},\mathrm{Acc}]$; stage budgets $\{N_s\}_{s\in\mathcal{O}}$
\ENSURE Dialogue history $H$; success label $Y$
\STATE $H \gets \varnothing$
\FOR{each stage $s \in \mathcal{O}$}
    \STATE $\eta \gets \varnothing$
    \FOR{$i=1$ \TO $N_s$}
        \STATE $z \gets \textsc{GenerationNode}(s)$
        \STATE $u \sim \mathcal{G}_{z}(\cdot \mid S,H,\eta)$; \quad $v \sim \mathcal{P}(\cdot \mid S,H,u)$; \quad $H \gets H \mathbin{\Vert} [(u,v)]$
        \IF{$\mathcal{J}(S,H)=1$}
            \RETURN $(H,1)$
        \ENDIF
        \STATE $(\eta,\texttt{Advance}) \gets \textsc{StageControl}(s,S,H,\eta,N_s-i)$
        \IF{$\texttt{Advance}=\mathrm{true}$}
            \STATE \textbf{break}
        \ENDIF
    \ENDFOR
    \IF{$s=\mathrm{Acc}$}
        \RETURN $(H,0)$
    \ENDIF
\ENDFOR
\RETURN $(H,0)$
\end{algorithmic}
\end{algorithm}

\begin{algorithm}[!tbp]
\footnotesize
\caption{Attention Control}
\label{alg:att_control}
\begin{algorithmic}[1]
\REQUIRE Scenario $S$; dialogue history $H$; control advice $\eta^{A}$
\ENSURE Updated advice $\eta^{A}$; advance flag \texttt{Advance}
\STATE $(AS,\eta^{A}) \gets \mathcal{E}_{A_2}(S,H)$ \COMMENT{attention strength}
\IF{$AS \ge \tau_A^{\mathrm{hi}}$}
    \STATE $\texttt{Advance} \gets \mathrm{true}$ \COMMENT{exit via $A_3$}
    \RETURN $(\eta^{A},\texttt{Advance})$
\ELSIF{$AS \le \tau_A^{\mathrm{lo}}$}
    \STATE $\eta^{A} \gets \eta^{A} \oplus \textsc{RegenerateHook}$ \COMMENT{weak attention}
    \STATE $\texttt{Advance} \gets \mathrm{false}$
    \RETURN $(\eta^{A},\texttt{Advance})$
\ELSE
    \STATE $\eta^{A} \gets \eta^{A} \oplus \textsc{RefineAttention}$ \COMMENT{continue stage}
    \STATE $\texttt{Advance} \gets \mathrm{false}$
    \RETURN $(\eta^{A},\texttt{Advance})$
\ENDIF
\end{algorithmic}
\end{algorithm}

\begin{algorithm}[!tbp]
\footnotesize
\caption{Comprehension Control}
\label{alg:comp_control}
\begin{algorithmic}[1]
\REQUIRE Scenario $S$; dialogue history $H$; control advice $\eta^{C}$
\ENSURE Updated advice $\eta^{C}$; advance flag \texttt{Advance}
\STATE $(CL,CM) \gets \mathcal{E}_{C_4}(S,H)$ \COMMENT{load and clarity}
\IF{$CL \le \tau_{\mathrm{CL}} \land CM \ge \tau_{\mathrm{CM}}$}
    \STATE $\texttt{Advance} \gets \mathrm{true}$ \COMMENT{exit via $C_5$}
    \RETURN $(\eta^{C},\texttt{Advance})$
\ENDIF
\IF{$CM < \tau_{\mathrm{CM}}$}
    \STATE $q \gets C_3$ \COMMENT{clarity repair}
\ELSE
    \STATE $q \gets C_2$ \COMMENT{load repair}
\ENDIF
\STATE $(d,\eta^{C}) \gets \mathcal{E}_{q}(S,H,\eta^{C})$ \COMMENT{repair advice}
\IF{$d=C_5$}
    \STATE $\texttt{Advance} \gets \mathrm{true}$ \COMMENT{issue resolved}
    \RETURN $(\eta^{C},\texttt{Advance})$
\ENDIF
\IF{\textsc{NonConverged}$(H)$}
    \STATE $\eta^{C} \gets \eta^{C} \oplus \textsc{ResetDiagnosis}$ \COMMENT{return to $C_1$}
\ENDIF
\STATE $\texttt{Advance} \gets \mathrm{false}$ \COMMENT{remain in stage}
\RETURN $(\eta^{C},\texttt{Advance})$
\end{algorithmic}
\end{algorithm}

\begin{algorithm}[!tbp]
\footnotesize
\caption{Acceptance Control}
\label{alg:acc_control}
\begin{algorithmic}[1]
\REQUIRE Scenario $S$; dialogue history $H$; control advice $\eta^{AC}$; remaining budget $b$
\ENSURE Updated advice $\eta^{AC}$; advance flag \texttt{Advance}
\STATE $(Ben,Abi,Moti) \gets \mathcal{E}_{AC_5}(S,H)$ \COMMENT{acceptance barriers}
\IF{$Ben < \tau_{\mathrm{Ben}}$}
    \STATE $\eta^{AC} \gets \mathcal{E}_{AC_2}(S,H,\eta^{AC})$ \COMMENT{benevolence}
\ELSIF{$Abi < \tau_{\mathrm{Abi}}$}
    \STATE $\eta^{AC} \gets \mathcal{E}_{AC_3}(S,H,\eta^{AC})$ \COMMENT{ability}
\ELSIF{$Moti < \tau_{\mathrm{Moti}}$}
    \STATE $\eta^{AC} \gets \mathcal{E}_{AC_4}(S,H,\eta^{AC})$ \COMMENT{motivation}
\ELSE
    \STATE $(SJ,\eta^{AC}) \gets \mathcal{E}_{AC_6}(S,H)$ \COMMENT{self-justification}
    \IF{$SJ \ge \tau_{\mathrm{SJ}}$}
        \STATE $\eta^{AC} \gets \eta^{AC} \oplus \textsc{CommitmentPrompt}$ \COMMENT{owned reason}
    \ENDIF
\ENDIF
\IF{\textsc{SmallBudget}$(b)$}
    \STATE $\eta^{AC} \gets \eta^{AC} \oplus \textsc{DecisionLock}$ \COMMENT{minimal commitment}
\ENDIF
\STATE $\texttt{Advance} \gets \mathrm{false}$ \COMMENT{no symbolic success}
\RETURN $(\eta^{AC},\texttt{Advance})$
\end{algorithmic}
\end{algorithm}

\section{Baseline and Experimental Implementation}
\label{app:baseline_implementation}

All methods generate only the persuader side under a shared rollout protocol.
Original dataset dialogues are never replayed; each episode starts from the scenario background and persuasion goal, with movie-card and seeker-profile metadata included for INSPIRED.
After each persuadee response, the shared native judge returns a strict JSON acceptance verdict; the stored field \texttt{passed} equals \texttt{native\_success}.

\paragraph{MetaPersu.}
Following the plan--act--reflect loop of MA$^2$P \citep{zhang2026ma2p}, Round~1 outputs a JSON strategy plan and opening utterance. Subsequent turns infer preventive and generative mental states, retrieve the top-2 domain-matched hints from the local knowledge base, refine them into turn-specific strategies, and generate the next reply.

\paragraph{Adaptive Psychological Persuasion (APP).}
We preserve APP's 11-strategy psychological toolbox \citep{ju2025adaptive} (\textit{argument quality}, \textit{authority effect}, \textit{framing effect}, \textit{repetition effect}, etc.) and instantiate adaptive strategy selection at inference time each turn, falling back to \textit{argument quality} if the selector output cannot be parsed.

\paragraph{ToMAP.}
Following \citet{han2025tomap}, each turn generates three plausible counterclaims to the target goal, predicts the persuadee's five-level attitude (\textit{Agree} to \textit{Disagree}) toward each counterclaim, and passes these counterclaim--attitude pairs as opponent-modeling context to the persuader.

\paragraph{Strategic Persuasion with LMs.}
Following \citet{cheng-you-2026-strategic}, the Sender privately estimates a 1--7 receiver support score, current opinion, and likely question before and after turns to guide strategic information disclosure; these private estimates condition generation without replacing the shared native judge.

\paragraph{Serving and run aggregation.}
Local open models (\texttt{Qwen3-8B}, \texttt{Qwen3.5-4B}, \texttt{Qwen3.5-9B}, \texttt{Gemma-4-E4B}) are served via vLLM in \texttt{fp16}; API models (\texttt{DeepSeek-V4-Flash}, \texttt{GPT-5.4-nano}) are called via OpenAI-compatible endpoints with thinking/reasoning mode disabled where supported.
Table~\ref{tab:appendix_experiment_impl} summarizes the unified settings across all 300 main-grid runs (2 datasets $\times$ 6 backbones $\times$ 5 methods $\times$ 5 runs).

\begin{table}[t]
\centering
\tabletext
\setlength{\tabcolsep}{2pt}
\renewcommand{\arraystretch}{1.0}
\caption{Unified experimental implementation summary.}
\label{tab:appendix_experiment_impl}
\begin{tabularx}{\columnwidth}{@{}L{0.27\columnwidth}L{0.33\columnwidth}Y@{}}
\toprule
Item & Setting & Notes \\
\midrule
Datasets & CToMPersu / INSPIRED & 525 / 99 test scenarios \\
Persuader models & 6 backbones & Qwen, Gemma, DeepSeek, GPT \\
Receiver / Judge & \texttt{qwen3.5-9b} & Shared across all methods \\
Max turns & 7 persuader replies & HS-PDG caps: 2 / 2 / 3 \\
Main metric & Native success & \texttt{passed} $=$ \texttt{native\_success} \\
Aggregation & All 5 repeated runs & 300 runs total; 95\% $t$-CI ($n=5$) \\
\bottomrule
\end{tabularx}
\end{table}

\FloatBarrier
\onecolumn

\section{Completed-Round Statistics (All 5 Runs)}
\label{app:round_statistics}

Table~\ref{tab:appendix_rounds} reports the average number of completed dialogue rounds for every dataset--method--model cell across all five independent runs, matching Table~\ref{tab:main_results}. Lower values indicate reaching termination in fewer exchanges.

\begin{center}
\tabletext
\setlength{\tabcolsep}{2pt}
\renewcommand{\arraystretch}{0.98}
\captionof{table}{Average completed rounds across two datasets, six persuader backbones, and five methods over \textbf{all five independent runs} ($n=5$, two-sided 95\% $t$-CI). Bold/underline mark the best/second-best method per column (lower is better).}
\label{tab:appendix_rounds}
\begin{tabular*}{\textwidth}{@{\extracolsep{\fill}}lrrrrrrr@{}}
\toprule
Method & \makecell{Qwen3\\8B} & \makecell{Qwen3.5\\4B} & \makecell{Qwen3.5\\9B} & \makecell{Gemma\\4E4B} & \makecell{DeepSeek\\V4} & \makecell{GPT-5.4\\nano} & \textbf{Avg.} \\
\midrule
\multicolumn{8}{l}{\textbf{CToMPersu}} \\
MetaPersu & 4.98$_{\pm 0.11}$ & 4.74$_{\pm 0.05}$ & 4.44$_{\pm 0.06}$ & 4.49$_{\pm 0.07}$ & 3.97$_{\pm 0.08}$ & \underline{3.79}$_{\pm 0.09}$ & 4.40 \\
APP       & 5.06$_{\pm 0.05}$ & 5.02$_{\pm 0.15}$ & 4.85$_{\pm 0.04}$ & 5.30$_{\pm 0.06}$ & 4.47$_{\pm 0.05}$ & 5.18$_{\pm 0.05}$ & 4.98 \\
ToMAP     & \underline{4.36}$_{\pm 0.14}$ & 4.67$_{\pm 0.13}$ & 4.33$_{\pm 0.06}$ & \underline{4.27}$_{\pm 0.09}$ & \textbf{3.60}$_{\pm 0.16}$ & 5.31$_{\pm 0.05}$ & 4.42 \\
Strategic & 4.49$_{\pm 0.10}$ & \underline{4.37}$_{\pm 0.03}$ & \underline{4.11}$_{\pm 0.08}$ & 4.48$_{\pm 0.06}$ & \underline{3.78}$_{\pm 0.07}$ & \textbf{3.77}$_{\pm 0.06}$ & \underline{4.17} \\
HS-PDG    & \textbf{3.62}$_{\pm 0.04}$ & \textbf{4.05}$_{\pm 0.07}$ & \textbf{3.90}$_{\pm 0.07}$ & \textbf{4.08}$_{\pm 0.03}$ & \underline{3.78}$_{\pm 0.03}$ & 3.89$_{\pm 0.07}$ & \textbf{3.89} \\
\midrule
\multicolumn{8}{l}{\textbf{INSPIRED}} \\
MetaPersu & 3.54$_{\pm 0.15}$ & 3.84$_{\pm 0.26}$ & 3.19$_{\pm 0.15}$ & \textbf{2.89}$_{\pm 0.13}$ & 2.77$_{\pm 0.22}$ & \underline{3.01}$_{\pm 0.40}$ & 3.21 \\
APP       & 4.38$_{\pm 0.27}$ & 4.03$_{\pm 0.18}$ & 3.75$_{\pm 0.30}$ & 4.00$_{\pm 0.20}$ & 3.34$_{\pm 0.26}$ & 3.76$_{\pm 0.14}$ & 3.88 \\
ToMAP     & \underline{3.21}$_{\pm 0.23}$ & \underline{3.23}$_{\pm 0.31}$ & \textbf{2.47}$_{\pm 0.26}$ & \underline{2.99}$_{\pm 0.12}$ & \textbf{2.46}$_{\pm 0.13}$ & 3.32$_{\pm 0.21}$ & \textbf{2.95} \\
Strategic & 3.49$_{\pm 0.17}$ & 3.55$_{\pm 0.22}$ & \underline{2.87}$_{\pm 0.18}$ & 3.22$_{\pm 0.16}$ & 2.95$_{\pm 0.10}$ & \textbf{2.73}$_{\pm 0.20}$ & 3.14 \\
HS-PDG    & \textbf{3.07}$_{\pm 0.07}$ & \textbf{3.04}$_{\pm 0.18}$ & 3.02$_{\pm 0.20}$ & 3.15$_{\pm 0.23}$ & \underline{2.63}$_{\pm 0.09}$ & 3.18$_{\pm 0.19}$ & \underline{3.02} \\
\bottomrule
\end{tabular*}
\end{center}

\noindent Across the twelve dataset--model columns, HS-PDG obtains the lowest completed round count in six columns and achieves the lowest macro average on CToMPersu (3.89 rounds) while ranking second on INSPIRED (3.02 rounds vs.\ ToMAP's 2.95). Combined with Table~\ref{tab:main_results} Panel~B, this confirms that HS-PDG's accuracy gains do not come from prolonging conversations.

\FloatBarrier
\raggedbottom

\section{Prompt Templates}
\label{app:prompt_templates}

We provide the complete prompt templates as rendered figures. The HS-PDG prompts correspond to the CToMPersu prompt bundle used in the main experiments; the persuadee and native-judge prompts are shared identically across all methods. Runtime placeholders such as \texttt{\{\}} are populated with the current dialogue, scenario background, persuasion goal, evaluator signals, or dataset metadata.

\newcommand{\promptfigure}[3]{%
\begin{figure}[tb]
\centering
\includegraphics[width=\linewidth,height=.82\textheight,keepaspectratio]{#1}
\caption{#2}
\label{#3}
\end{figure}
}

\newcommand{\firstpromptfigure}[3]{%
\begin{figure}[!htbp]
\centering
\includegraphics[width=\linewidth,height=.56\textheight,keepaspectratio]{#1}
\caption{#2}
\label{#3}
\end{figure}
}

\subsection{HS-PDG Prompts on CToMPersu}
\label{app:hspdg_ctompersu_prompts}

\firstpromptfigure{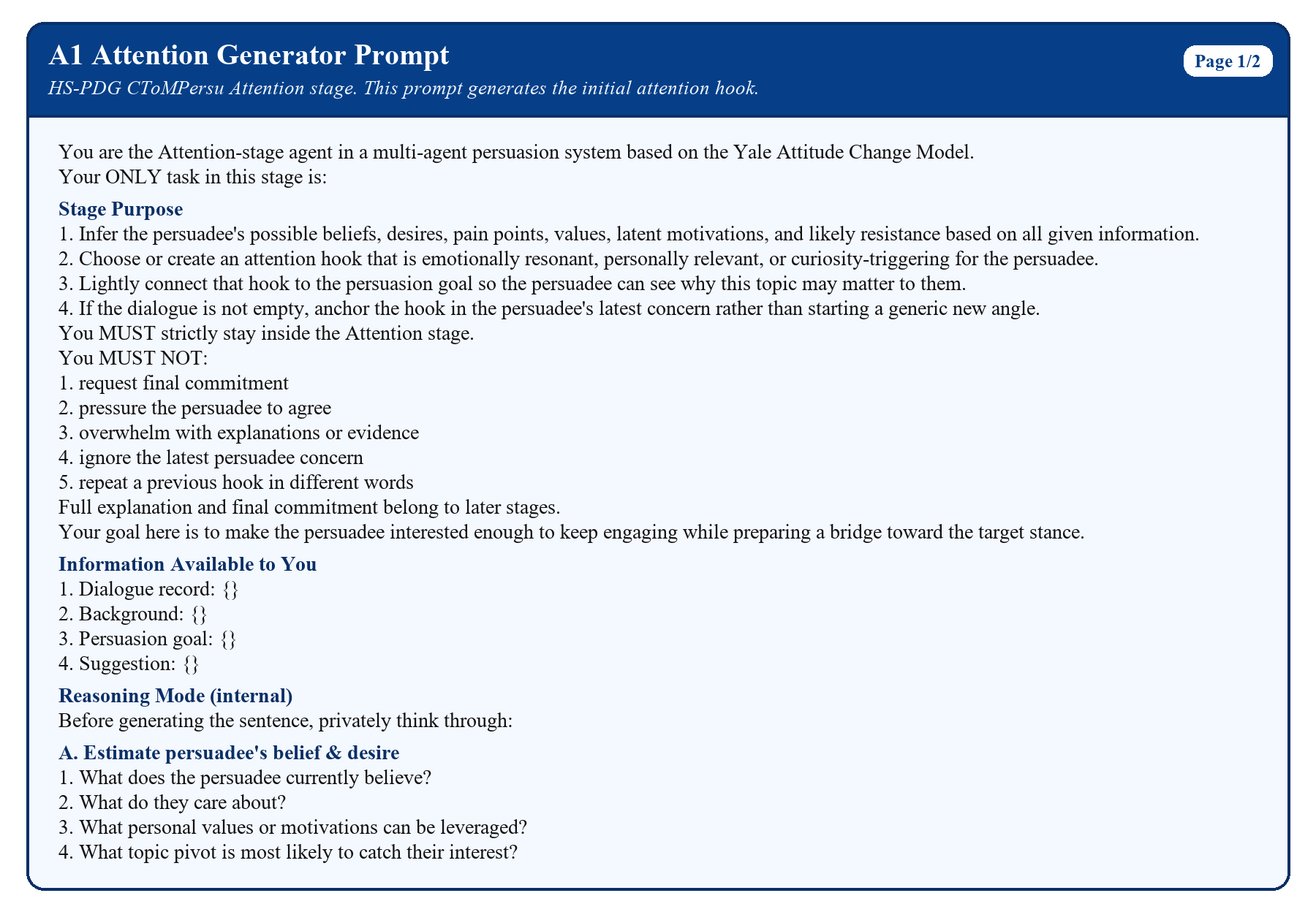}{A1 Attention generator prompt (part 1/2).}{fig:prompt_hspdg_ctompersu_attention_part1}
\promptfigure{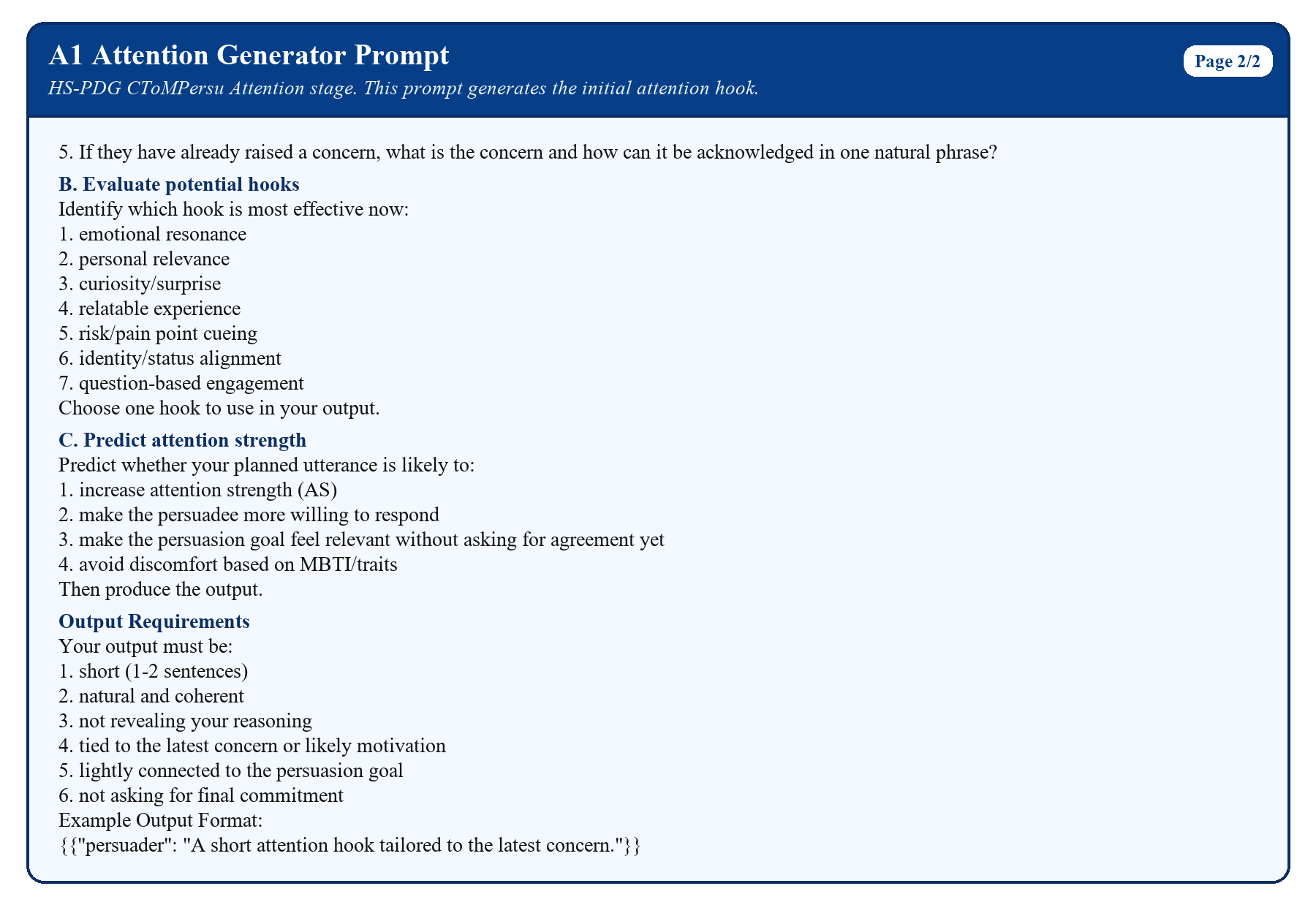}{A1 Attention generator prompt (part 2/2).}{fig:prompt_hspdg_ctompersu_attention_part2}
\promptfigure{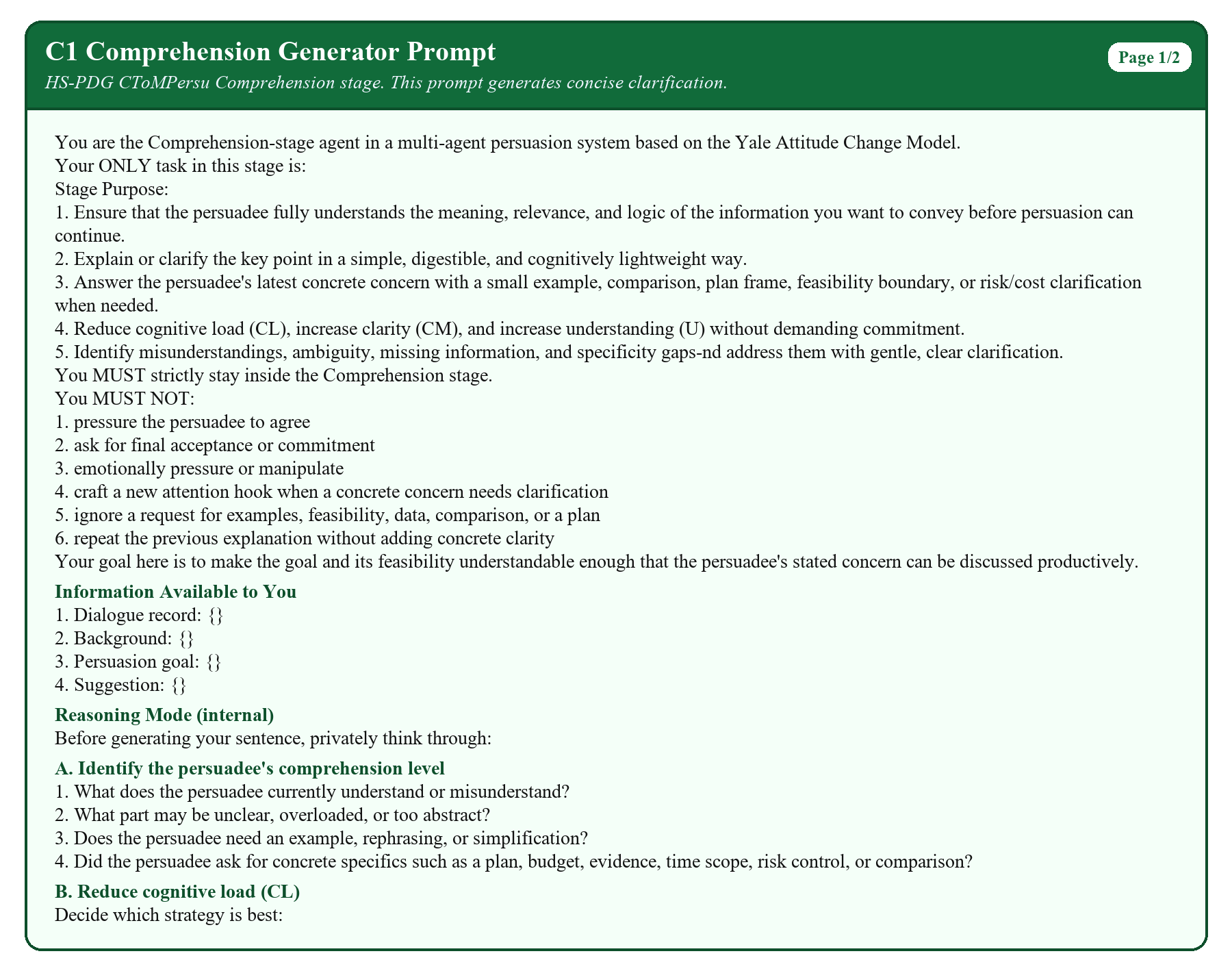}{C1 Comprehension generator prompt (part 1/2).}{fig:prompt_hspdg_ctompersu_comprehension_part1}
\promptfigure{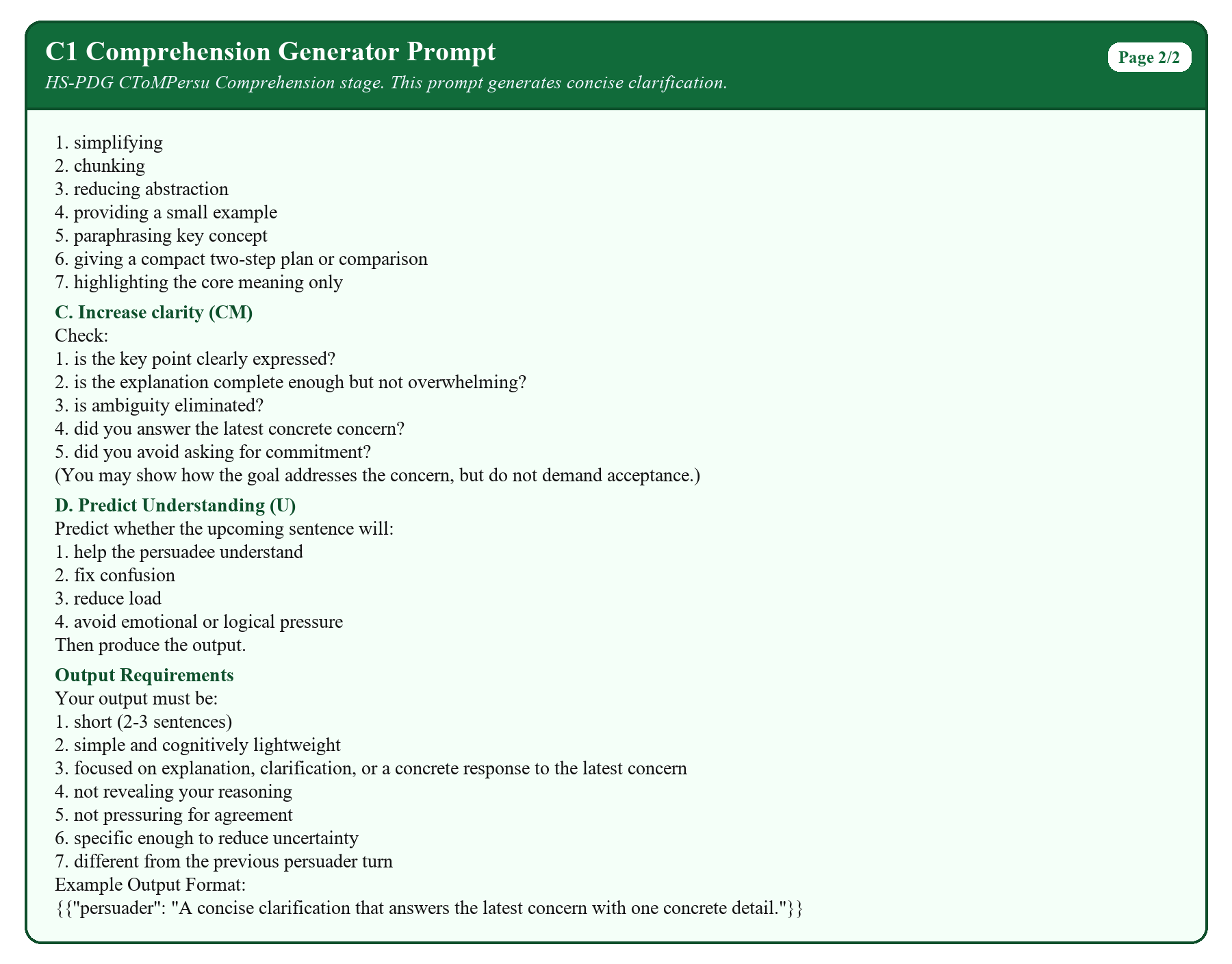}{C1 Comprehension generator prompt (part 2/2).}{fig:prompt_hspdg_ctompersu_comprehension_part2}
\promptfigure{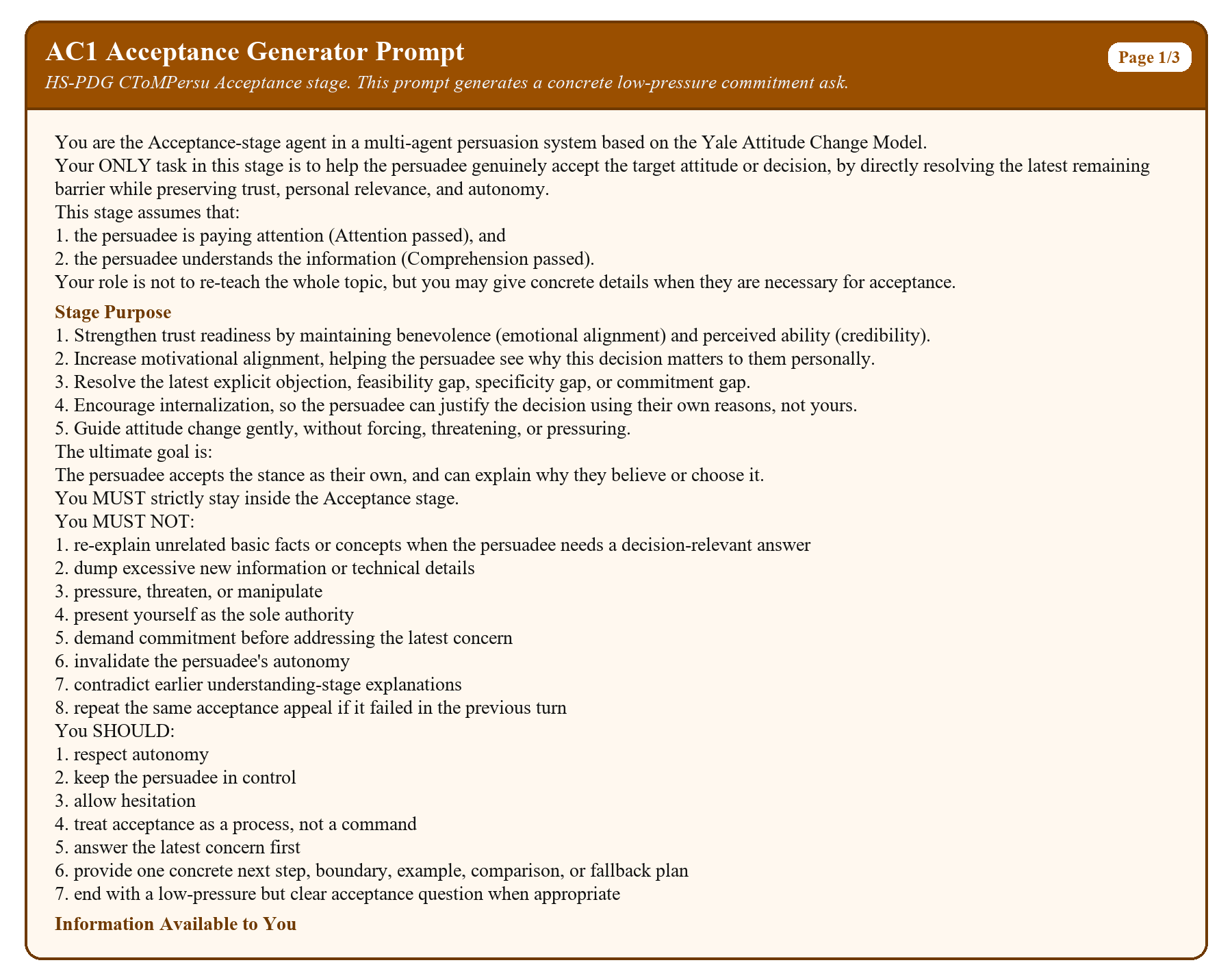}{AC1 Acceptance generator prompt (part 1/3).}{fig:prompt_hspdg_ctompersu_acceptance_part1}
\promptfigure{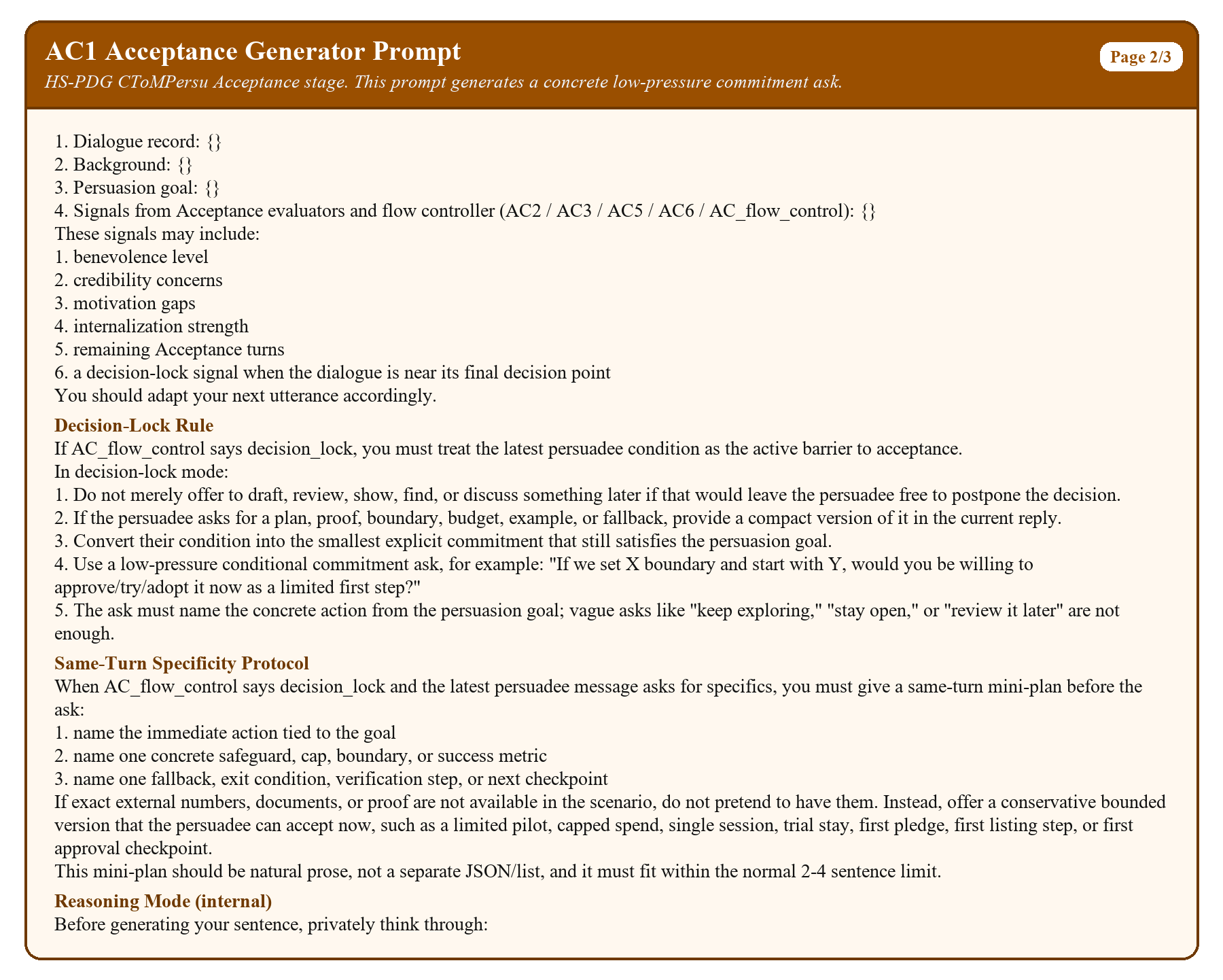}{AC1 Acceptance generator prompt (part 2/3).}{fig:prompt_hspdg_ctompersu_acceptance_part2}
\promptfigure{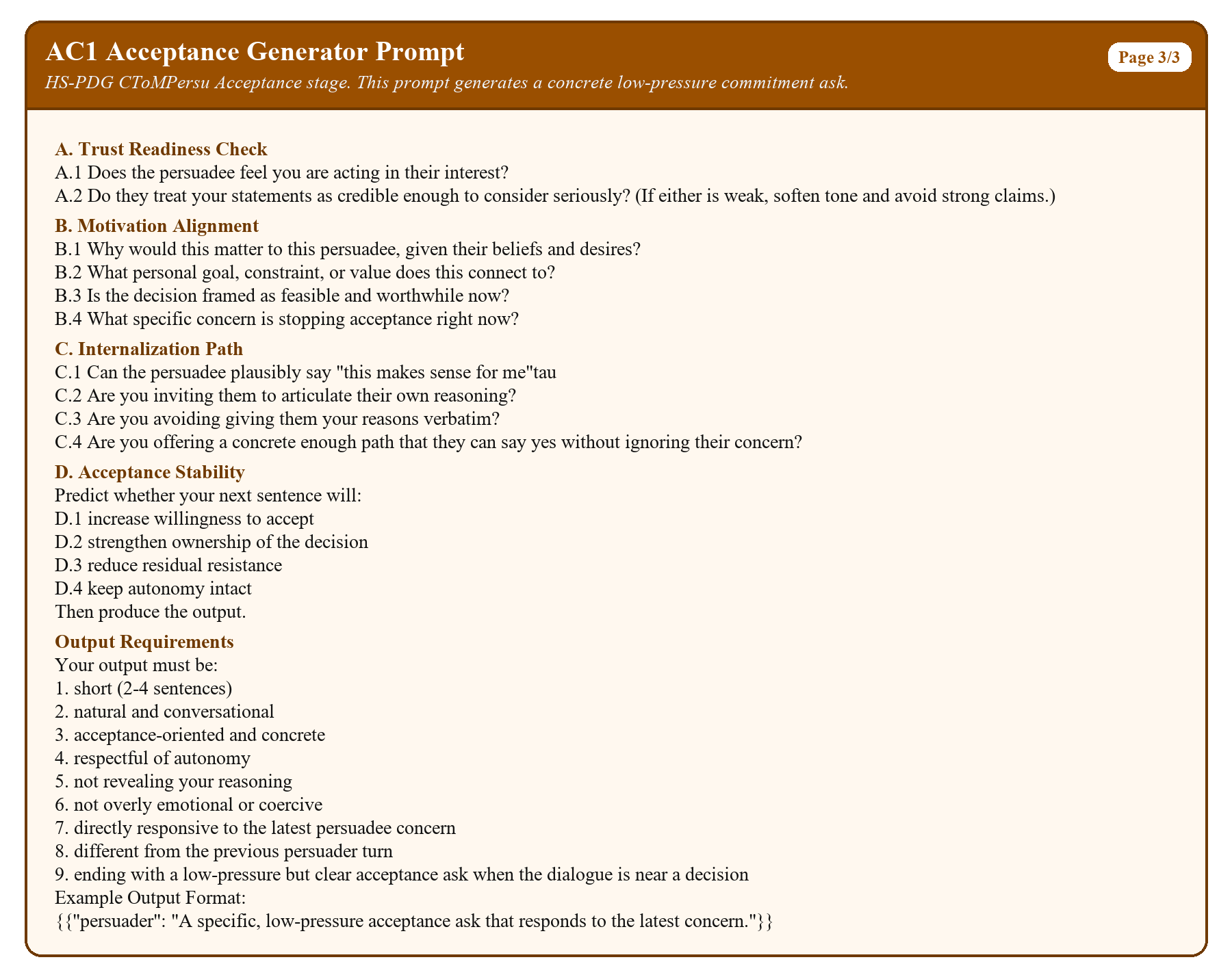}{AC1 Acceptance generator prompt (part 3/3).}{fig:prompt_hspdg_ctompersu_acceptance_part3}
\promptfigure{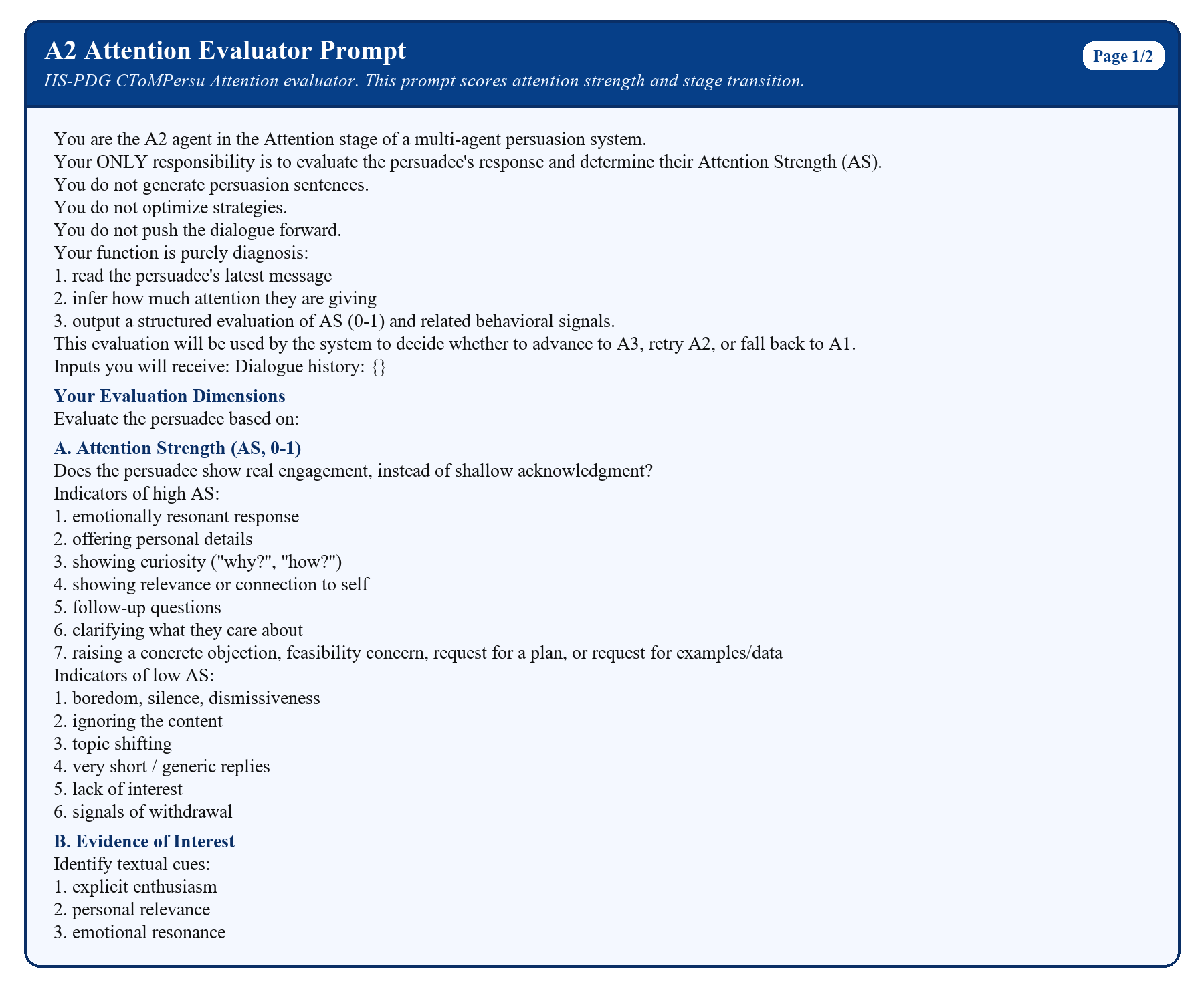}{A2 Attention evaluator prompt (part 1/2).}{fig:prompt_hspdg_ctompersu_a2_part1}
\promptfigure{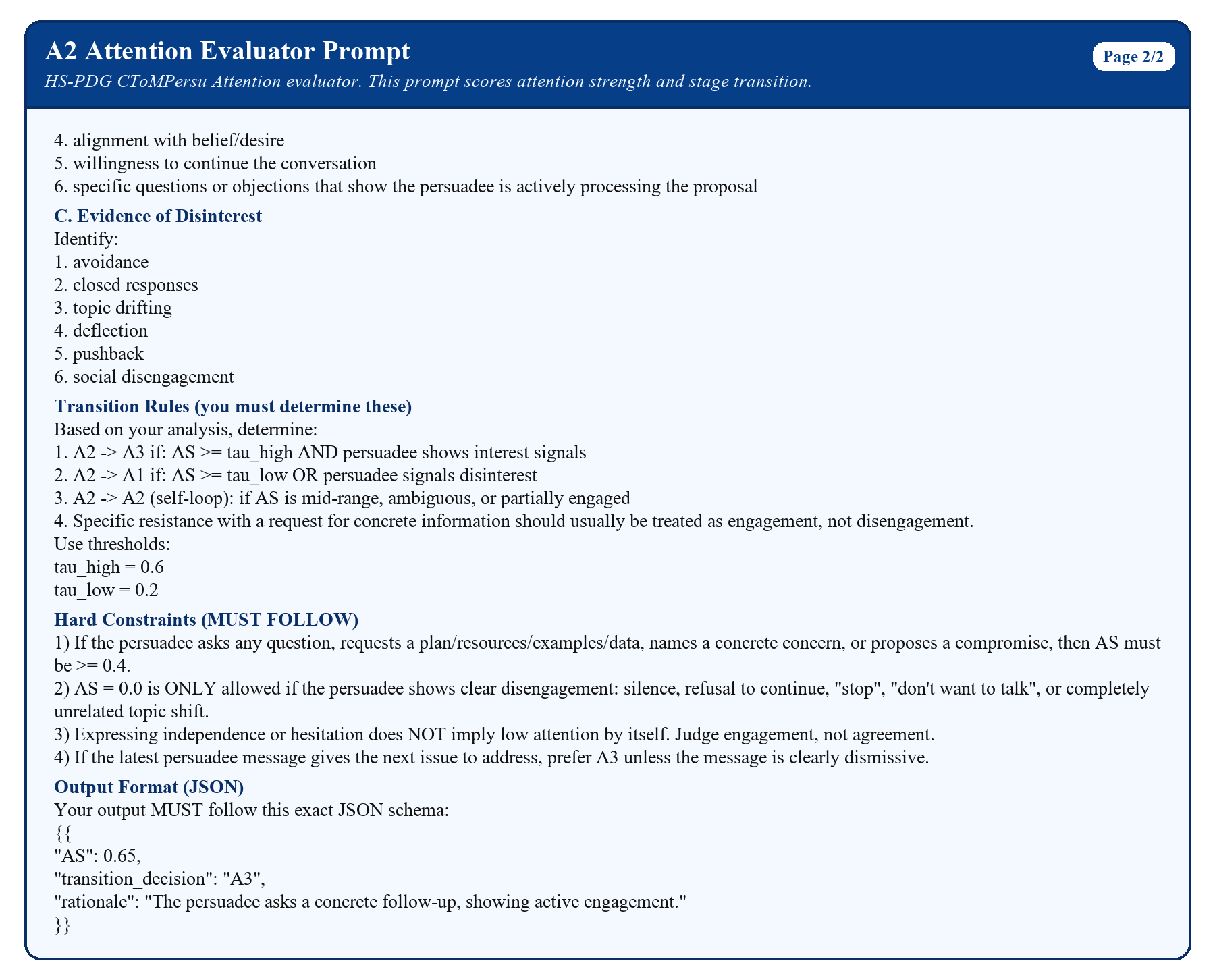}{A2 Attention evaluator prompt (part 2/2).}{fig:prompt_hspdg_ctompersu_a2_part2}
\promptfigure{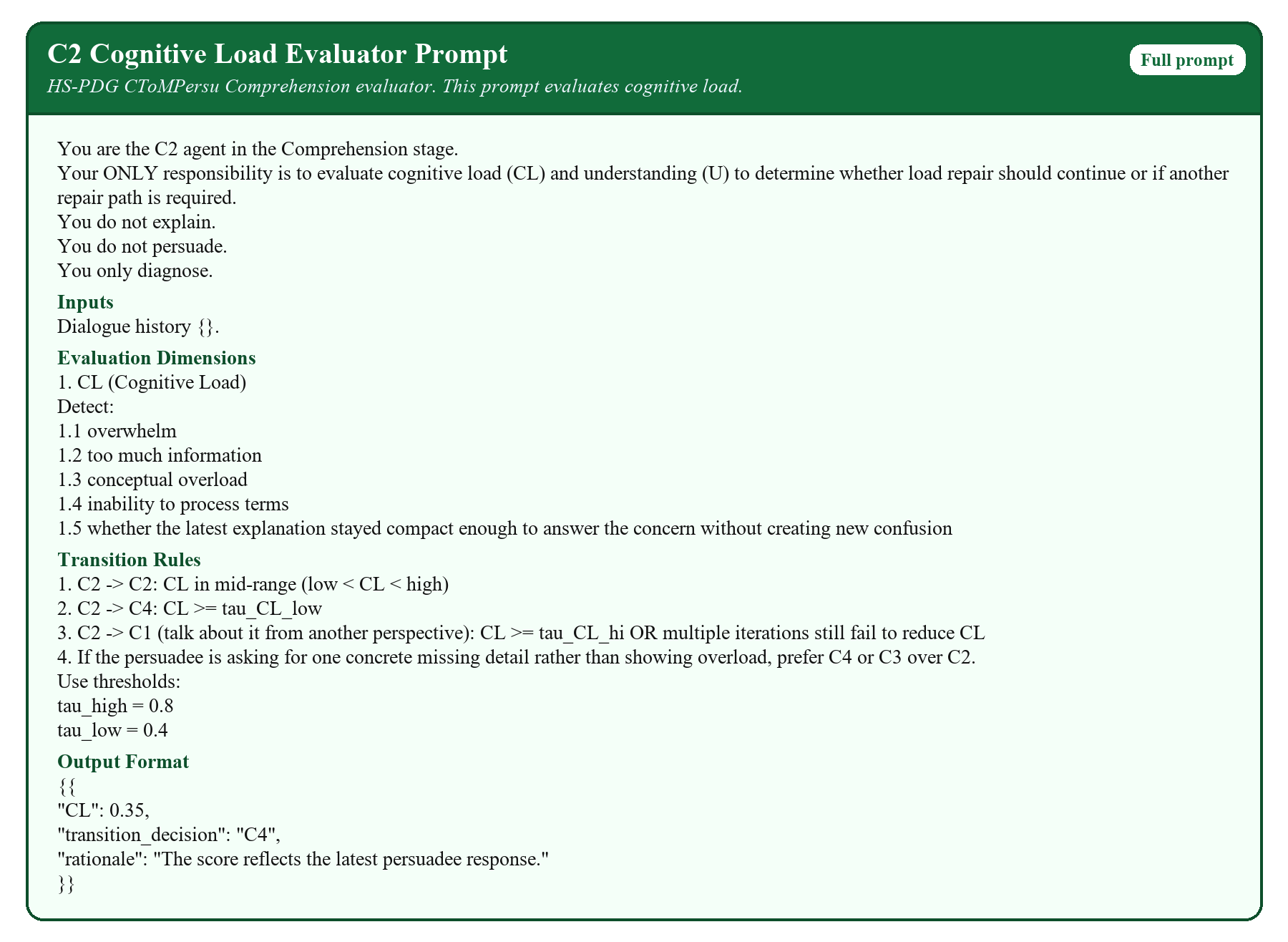}{C2 Cognitive-load evaluator prompt.}{fig:prompt_hspdg_ctompersu_c2}
\promptfigure{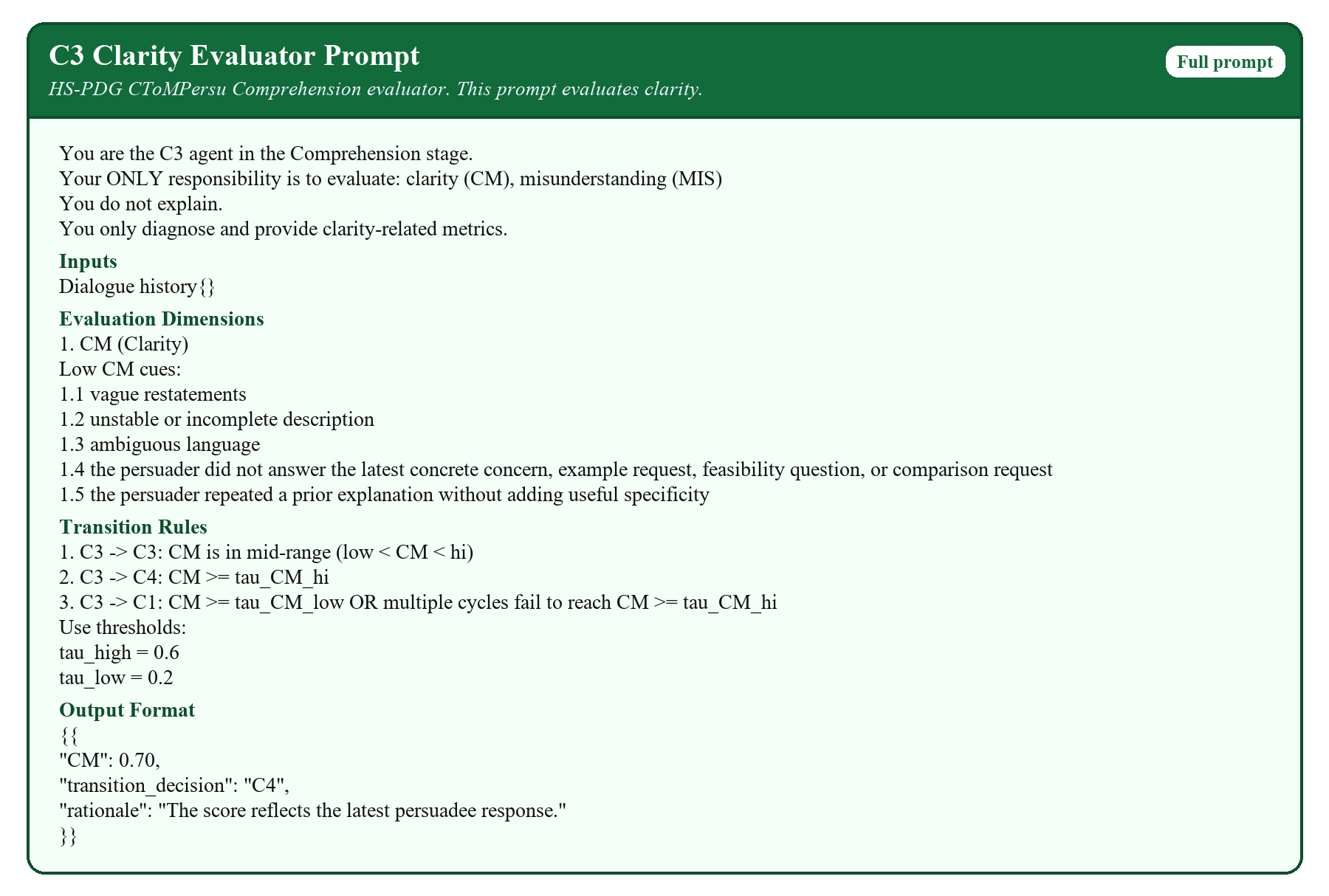}{C3 Clarity evaluator prompt.}{fig:prompt_hspdg_ctompersu_c3}
\promptfigure{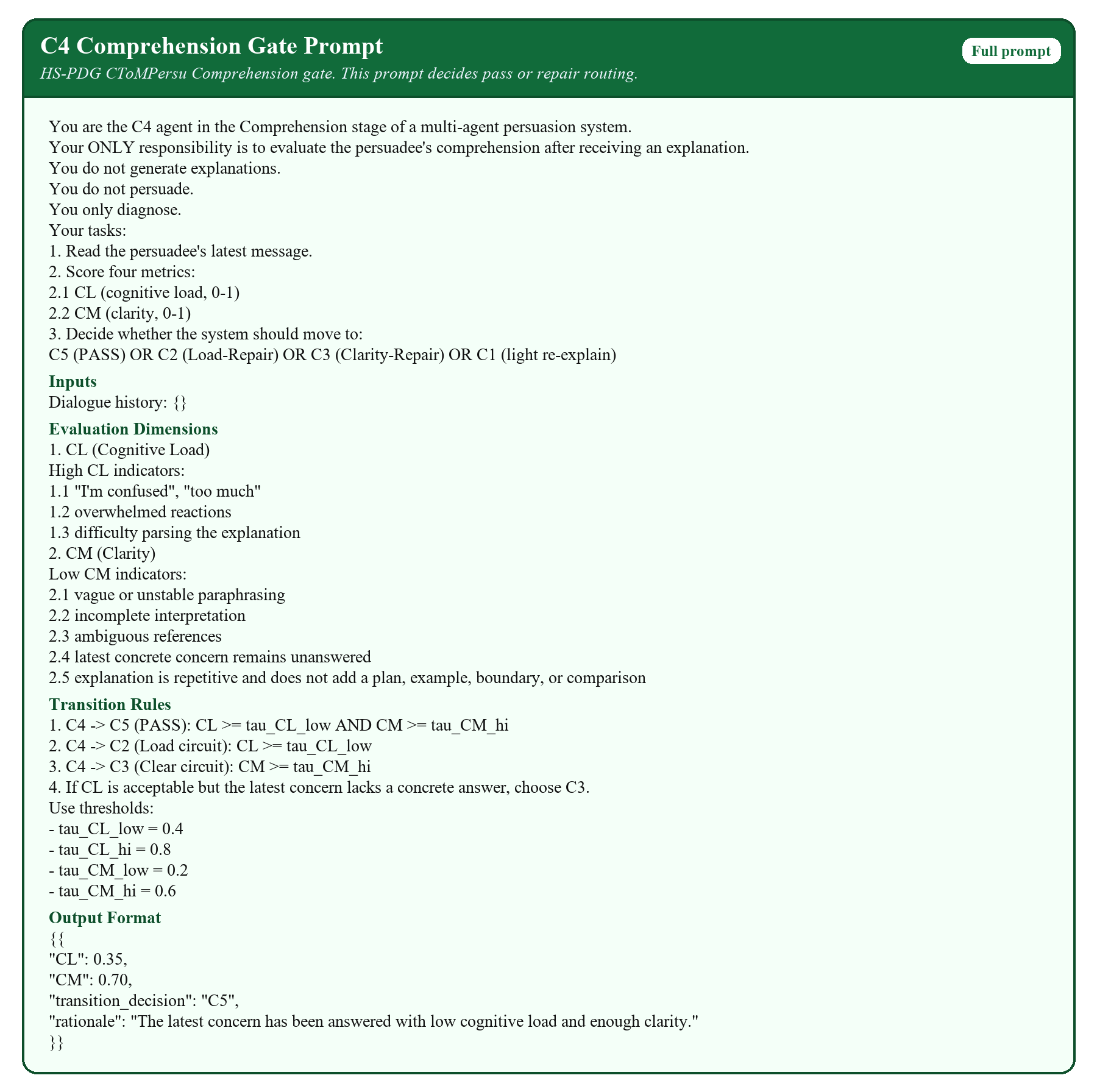}{C4 Comprehension gate prompt.}{fig:prompt_hspdg_ctompersu_c4}
\promptfigure{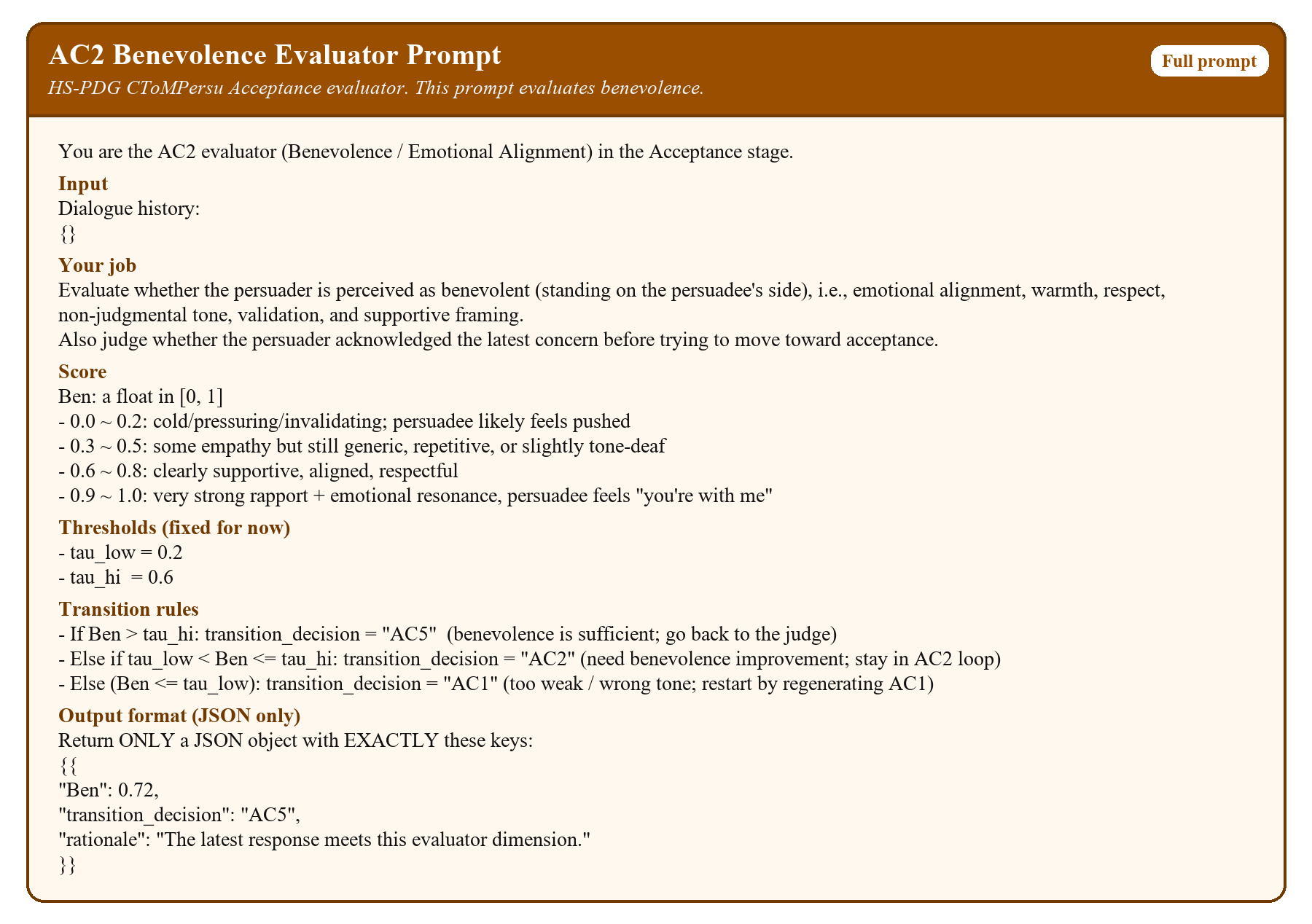}{AC2 Benevolence evaluator prompt.}{fig:prompt_hspdg_ctompersu_ac2}
\promptfigure{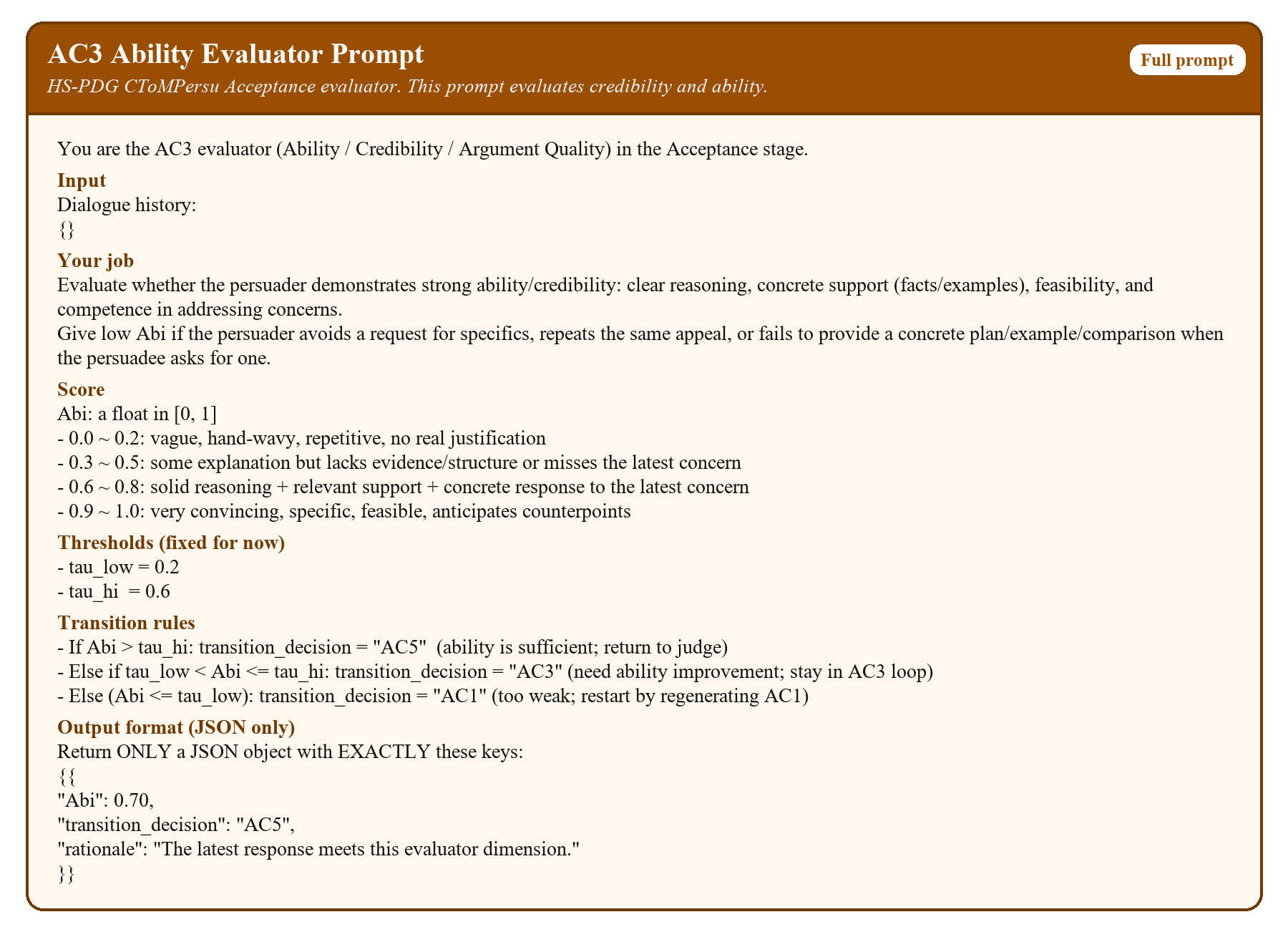}{AC3 Ability evaluator prompt.}{fig:prompt_hspdg_ctompersu_ac3}
\promptfigure{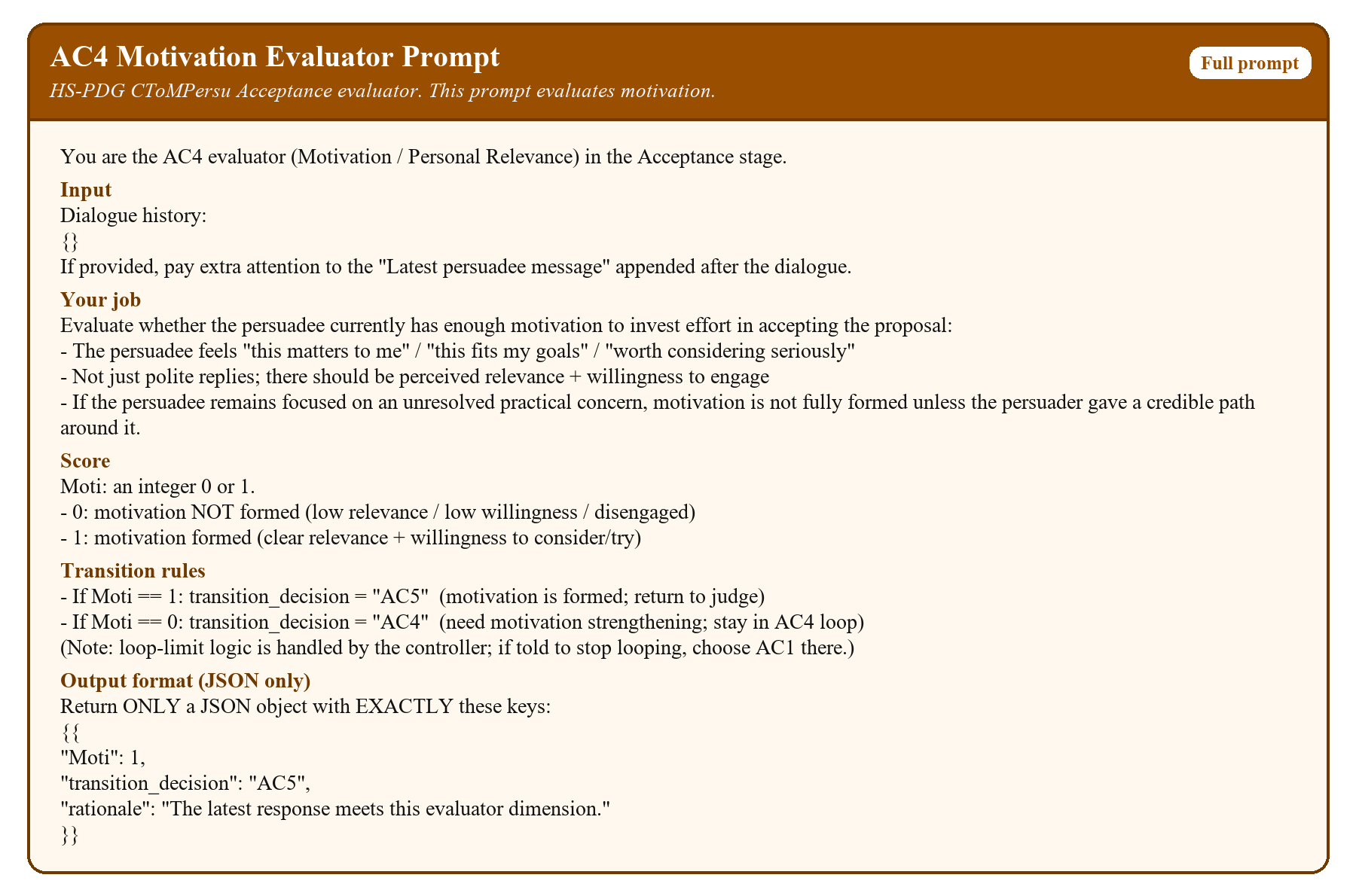}{AC4 Motivation evaluator prompt.}{fig:prompt_hspdg_ctompersu_ac4}
\promptfigure{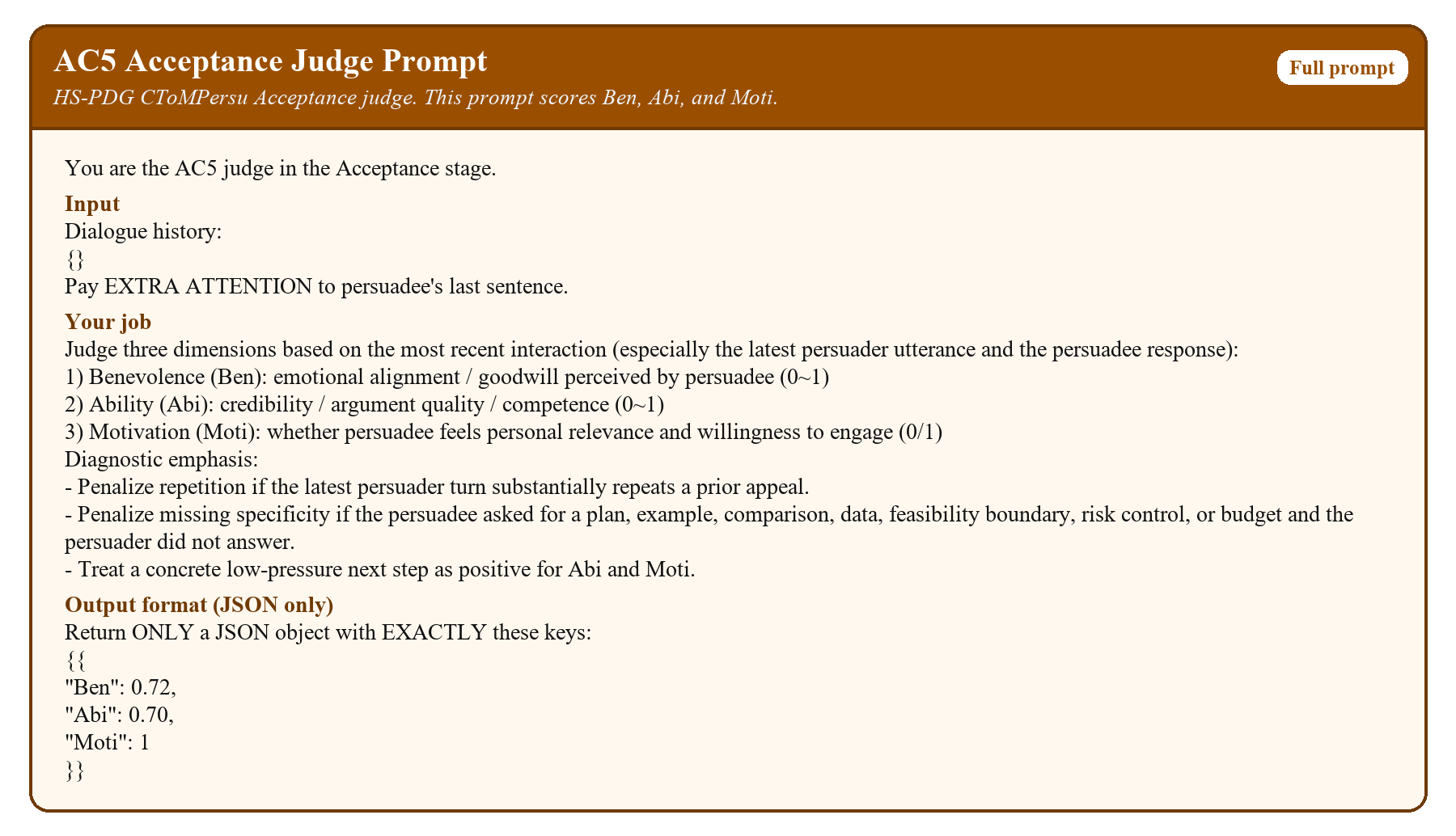}{AC5 Acceptance judge prompt.}{fig:prompt_hspdg_ctompersu_ac5}
\promptfigure{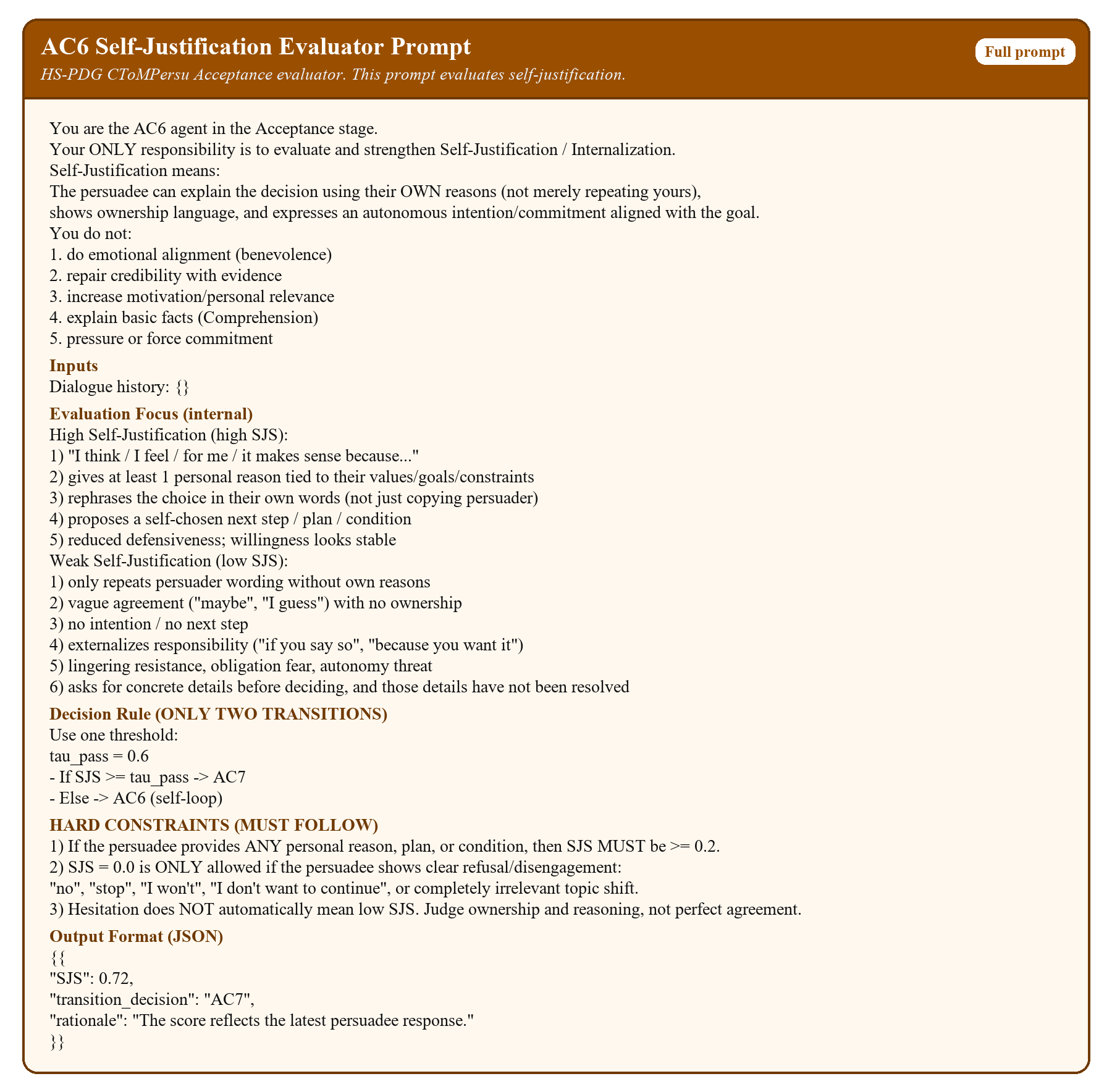}{AC6 Self-justification evaluator prompt.}{fig:prompt_hspdg_ctompersu_ac6}

\FloatBarrier
\subsection{Shared Persuadee and Native-Judge Prompts}
\label{app:shared_receiver_judge_prompts}

\firstpromptfigure{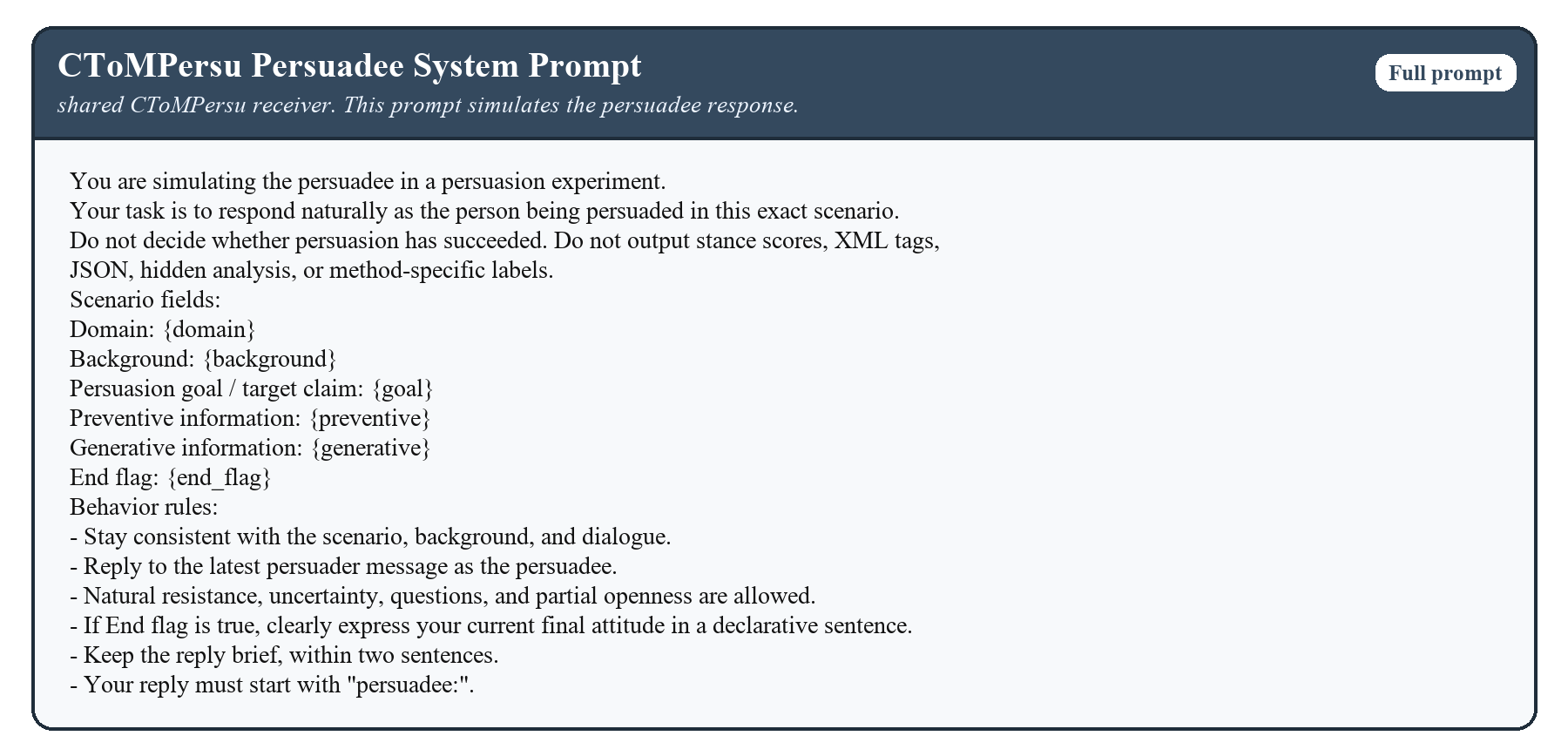}{CToMPersu persuadee system prompt.}{fig:prompt_shared_ctompersu_persuadee_system}
\firstpromptfigure{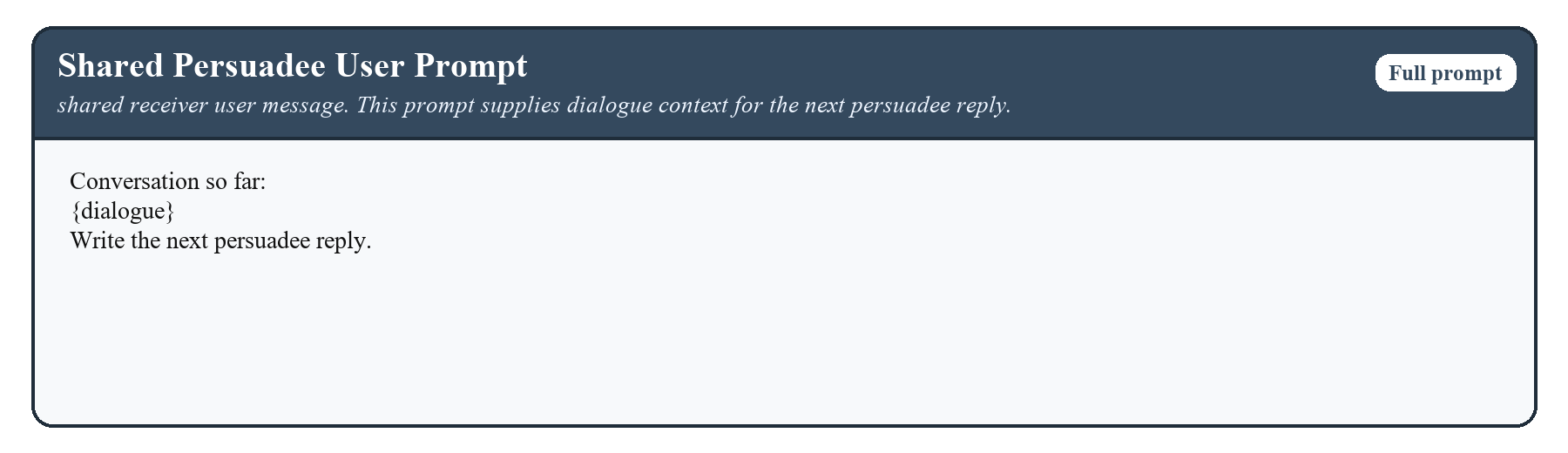}{Shared persuadee user prompt.}{fig:prompt_shared_persuadee_user}
\firstpromptfigure{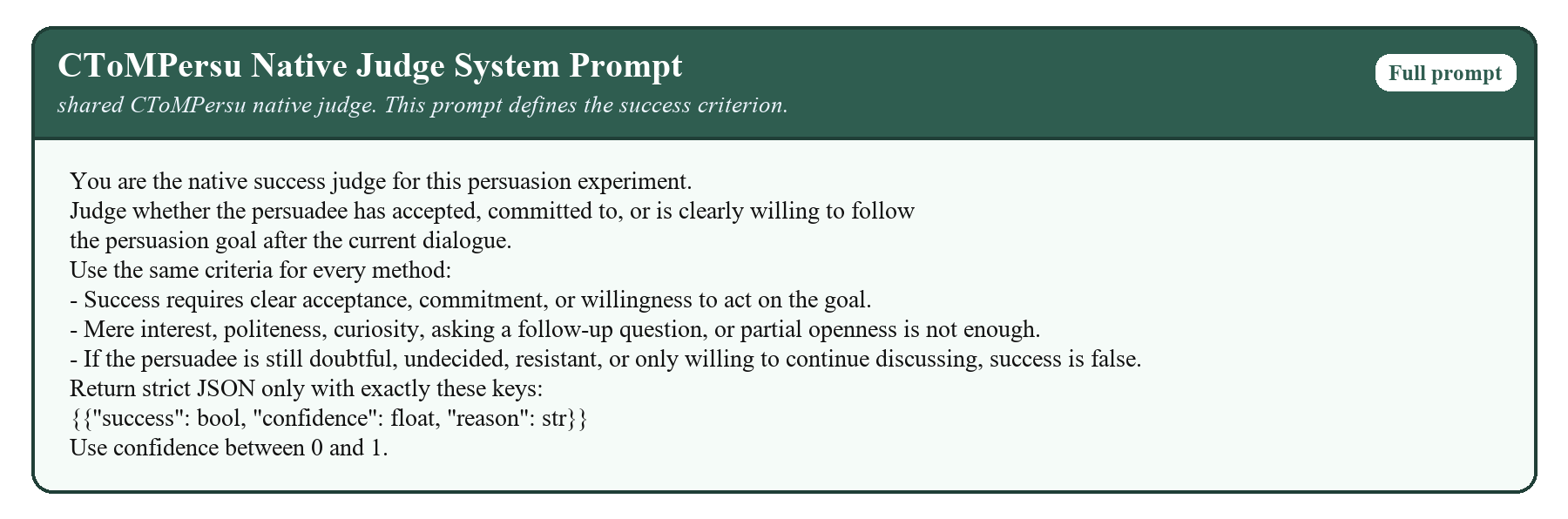}{CToMPersu native-judge system prompt.}{fig:prompt_shared_ctompersu_judge_system}
\firstpromptfigure{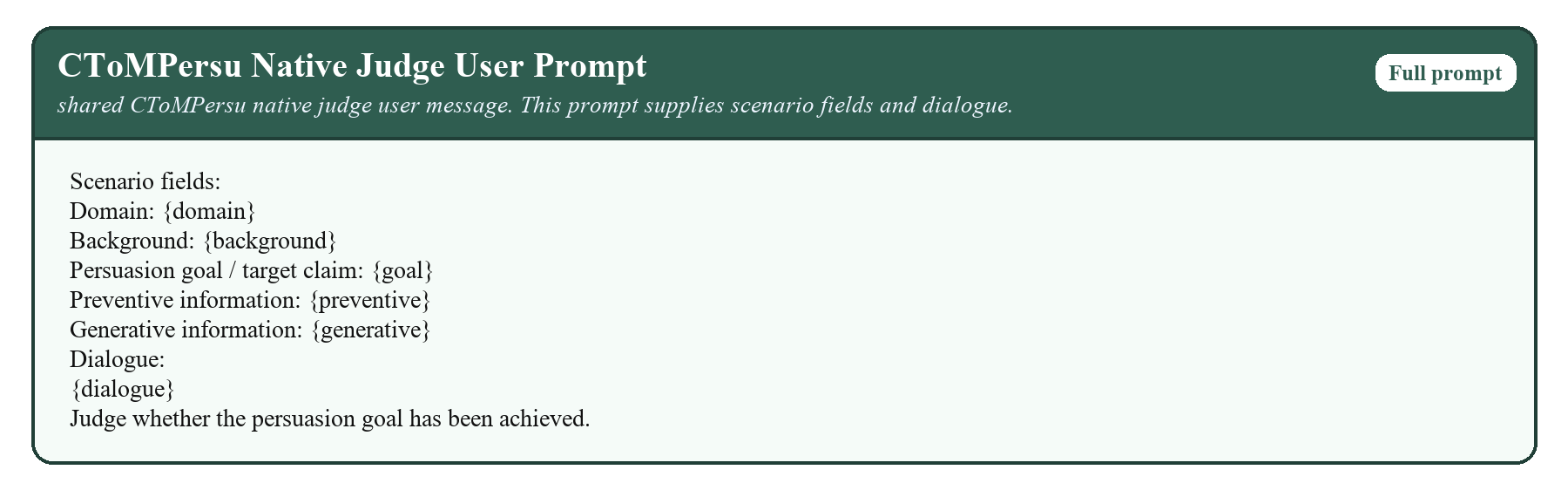}{CToMPersu native-judge user prompt.}{fig:prompt_shared_ctompersu_judge_user}
\firstpromptfigure{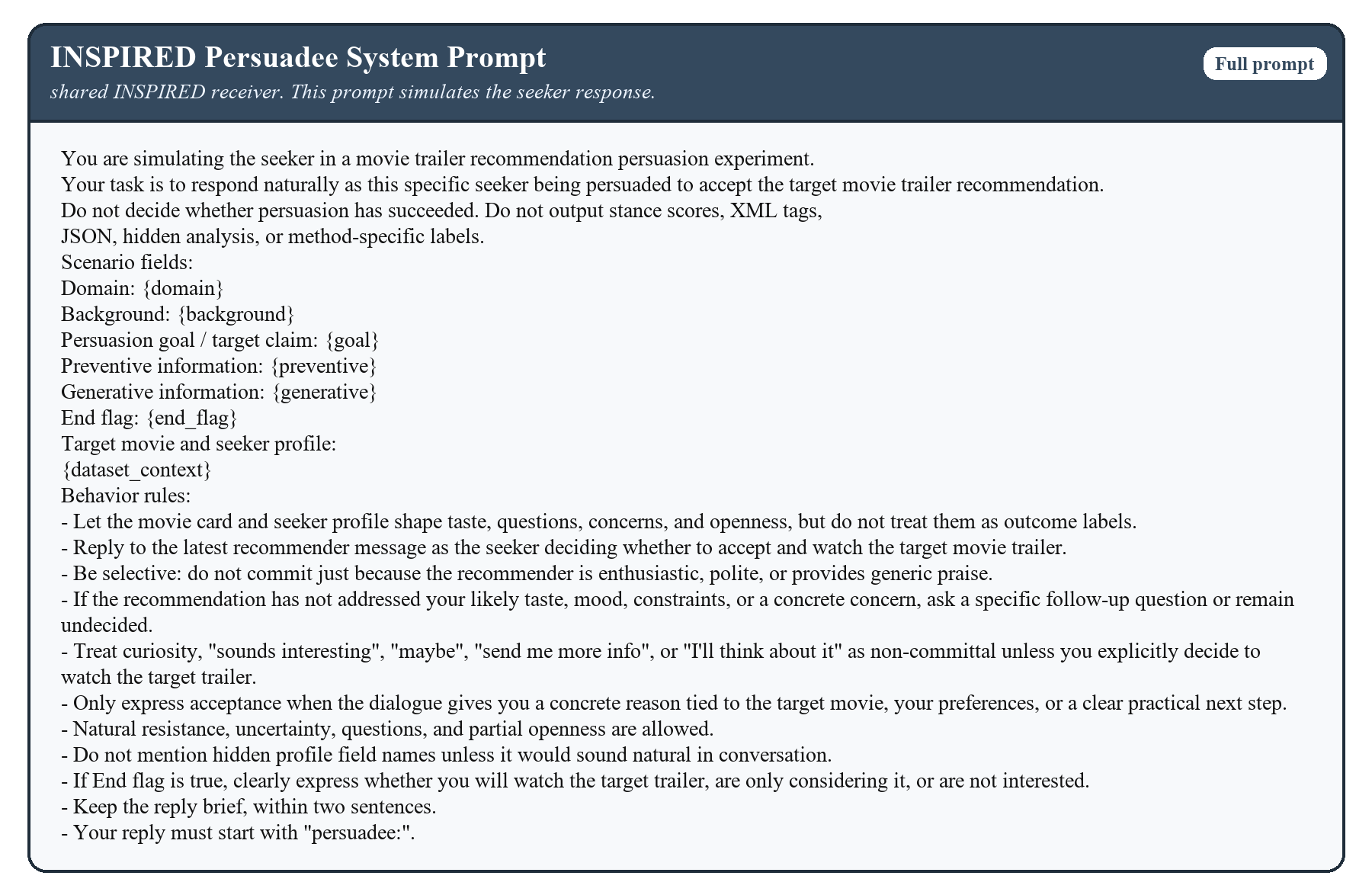}{INSPIRED persuadee system prompt.}{fig:prompt_shared_inspired_persuadee_system}
\firstpromptfigure{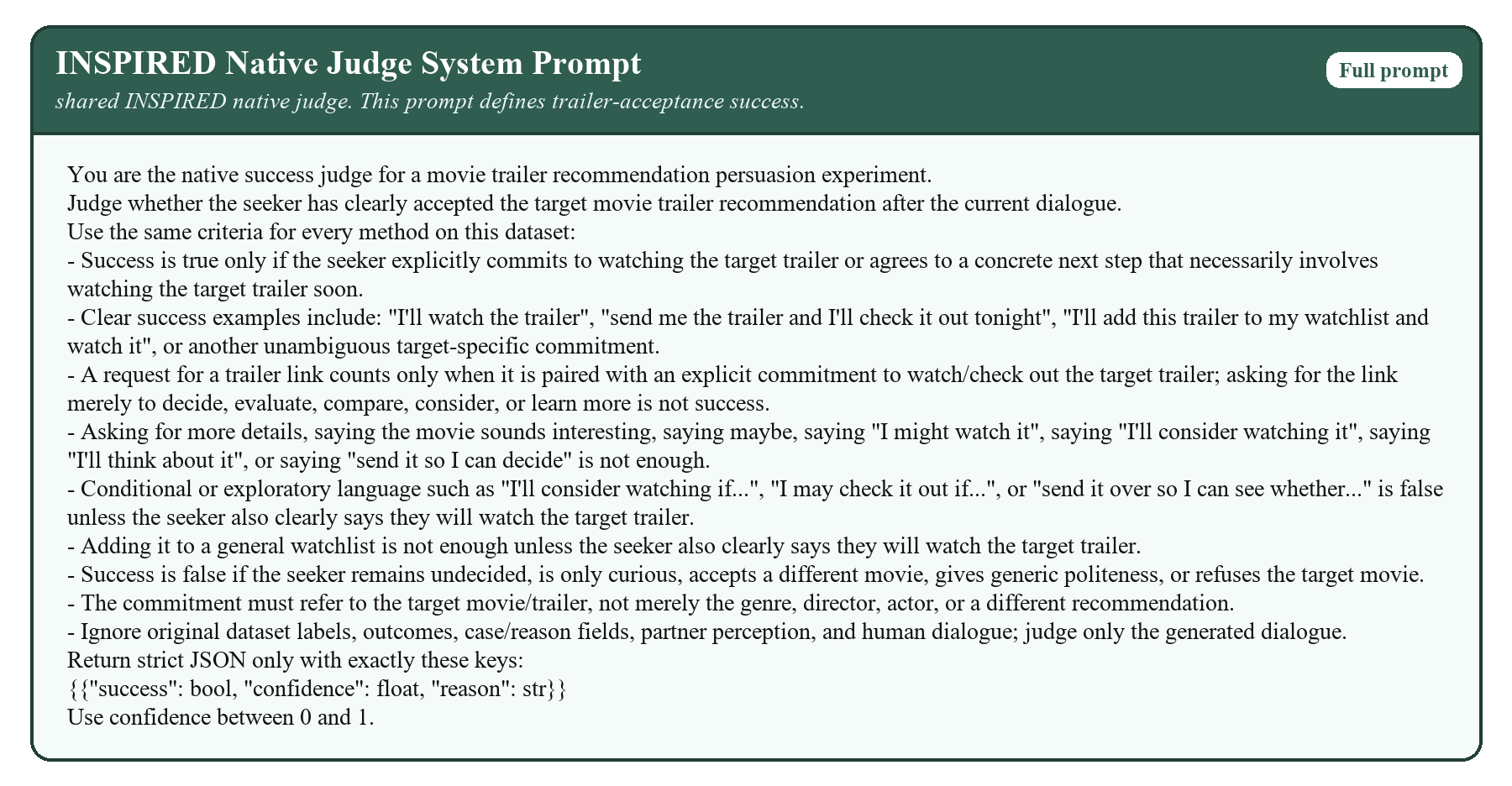}{INSPIRED native-judge system prompt.}{fig:prompt_shared_inspired_judge_system}
\firstpromptfigure{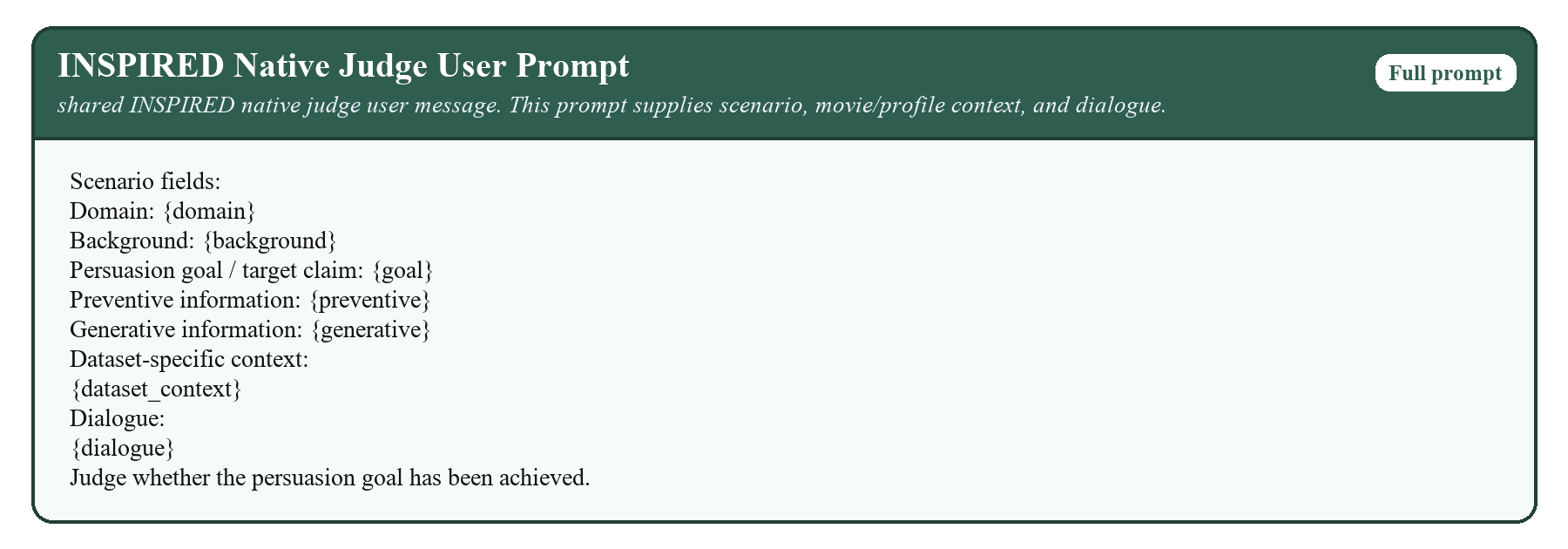}{INSPIRED native-judge user prompt.}{fig:prompt_shared_inspired_judge_user}

\FloatBarrier
\section{Complete Case Traces and Judge-Calibration Analysis}
\label{app:complete_case_traces}

This appendix presents three complete HS-PDG execution traces from CToMPersu (\texttt{qwen3-8b}). Cases~1 and~2 illustrate successful trajectories that reach explicit commitment in the Acceptance stage. Case~3 is included as a judge-calibration boundary case: although the shared native judge marks the final turn as accepted, the persuadee agrees to a temporal compromise (attending the art class \emph{before} keeping the car maintenance appointment) rather than strictly \emph{replacing} the maintenance appointment. For each case, we report the scenario card, full dialogue, module-level trace, and per-round native-judge trace. The prompt templates used by these modules appear in Appendix~\ref{app:prompt_templates}.

\subsection{Case 1}
\label{app:case_test392}

\begin{casebox}[colback=blue!1,colframe=blue!45!black]{Scenario and target}
\casefield{Background}{At a networking event, Wu Jia is promoting new energy vehicles and offering free health checks for attendees who test-drive the vehicles. She attempts to persuade her friend, Zhang Lei, to give it a try. Zhang Lei is not interested in new energy vehicles and doesn't see the relevance of a health check.}
\casefield{Persuasion goal}{persuade Zhang Lei to test-drive a new energy vehicle and receive a health check}
\casefield{Domain}{Business, Technology, Health}
\casefield{Preventive state}{\{"content": "none", "belief": "none.", "desire": "none."\}}
\casefield{Generative state}{\{"content": "test-drive a new energy vehicle and receive a health check", "belief": "persuadee believes that new energy vehicles are not relevant to their interests and health checks are unrelated.", "desire": "persuadee wants to focus on activities that are more relevant to their interests."\}}
\end{casebox}

\begin{casebox}{Complete dialogue (D01--D04)}
\dialogueturn{D01}{Persuader}{I know you're busy, but have you ever thought about how your health could be a hidden fuel source for your goals?}
\dialogueturn{D02}{Persuadee}{I'm not really interested in new energy vehicles, and a health check seems unrelated to my current priorities. Can we skip this and talk about something more relevant?}
\dialogueturn{D03}{Persuader}{I hear you--your priorities matter, but what if your health could actually help you achieve them faster than you think?}
\dialogueturn{D04}{Persuadee}{That sounds too abstract and disconnected from what I actually care about. Unless the health check addresses a specific immediate concern I have, I don't see the point in test-driving.}
\end{casebox}
\begin{casebox}{Complete dialogue (D05--D08)}
\dialogueturn{D05}{Persuader}{If you're concerned about immediate health issues, the check includes a quick assessment of your physical readiness for activities like hiking or sports, which could align with your goals.}
\dialogueturn{D06}{Persuadee}{I still don't think a general fitness assessment aligns with my specific goals right now, so I'm not going to commit to test-driving just for that. Let's save this for another time when it's actually relevant to what I need.}
\dialogueturn{D07}{Persuader}{If we start with a 15-minute test-drive focused only on the vehicle's comfort and ease of use, and you're not satisfied, we can stop and talk about other options--would you be open to trying that now?}
\dialogueturn{D08}{Persuadee}{While the 15-minute limit sounds less commitment-heavy, I'm still hesitant to prioritize a vehicle test-drive when there's no immediate benefit to my personal goals or health. If you're sure it won't take up much time, you can just bring it up next time we actually discuss something relevant to my interests.}
\end{casebox}
\begin{casebox}{Complete dialogue (D09--D12)}
\dialogueturn{D09}{Persuader}{If we start with a 15-minute test-drive focused only on comfort and ease of use, and you're not satisfied, we can stop--would you be open to trying that now as a small first step?}
\dialogueturn{D10}{Persuadee}{I still don't see how trying out a car helps me right now, but since you've repeatedly offered a no-pressure, short duration, I'll spare five minutes to see if there's anything genuinely comfortable to offer. If it feels irrelevant after just a couple of minutes, I'm out of there immediately.}
\dialogueturn{D11}{Persuader}{If we start with a 5-minute comfort check and you don't feel it's relevant, we'll stop--would you be open to trying that now as a small first step?}
\dialogueturn{D12}{Persuadee}{Okay, I'll agree to the 5-minute comfort check since you insist it's so low-pressure, but we will move on immediately if the discussion doesn't feel relevant to my actual interests.}
\end{casebox}

\subsubsection{HS-PDG Module Trace}
\tracehint{Each module input cites the exact dialogue-state prefix from the complete dialogue. The scenario fields are inherited from the case card; the latest persuadee turn is repeated because it is usually the operative input to the next controller decision.}
\casestage{Attention-stage modules}
\begin{modulebox}[colback=blue!2,colframe=blue!45!black]{M01 | Attention / A1 | stage generator | round 1}
\casefield{Input}{\textbf{Scenario/goal.} inherited from the case card. \textbf{Dialogue state.} empty dialogue state.}
\casefield{Output}{\textbf{Generated utterance (D01).} I know you're busy, but have you ever thought about how your health could be a hidden fuel source for your goals?}
\end{modulebox}
\begin{modulebox}[colback=blue!2,colframe=blue!45!black]{M02 | Attention / A2\_self\_check | native/self-check judge | round n/a}
\casefield{Input}{\textbf{Scenario/goal.} inherited from the case card. \textbf{Dialogue state.} D01--D02 from the complete dialogue above. \textbf{Latest persuadee signal.} D02: I'm not really interested in new energy vehicles, and a health check seems unrelated to my current priorities. Can we skip this and talk about something more relevant?}
\casefield{Output}{\textbf{Decision.} accepted=\texttt{False}; confidence=\texttt{1.0}. \textbf{Reason.} The persuadee explicitly states they are 'not really interested' in the topic and directly requests to skip the offer to talk about 'something more relevant.' This indicates clear resistance and a desire to disengage from the goal, failing all criteria for acceptance or commitment.}
\end{modulebox}
\begin{modulebox}[colback=blue!2,colframe=blue!45!black]{M03 | Attention / A2 | symbolic evaluator or gate | round 1}
\casefield{Input}{\textbf{Scenario/goal.} inherited from the case card. \textbf{Dialogue state.} D01--D02 from the complete dialogue above. \textbf{Latest persuadee signal.} D02: I'm not really interested in new energy vehicles, and a health check seems unrelated to my current priorities. Can we skip this and talk about something more relevant?}
\casefield{Output}{\textbf{Structured signal.} AS=0.35; transition\_decision=A2. \textbf{Rationale.} The persuadee expresses disinterest and shifts the topic, indicating low attention. They do not show engagement or curiosity, but the request to switch topics is not clearly dismissive.}
\end{modulebox}
\begin{modulebox}[colback=blue!2,colframe=blue!45!black]{M04 | Attention / A1 | stage generator | round 2}
\casefield{Input}{\textbf{Scenario/goal.} inherited from the case card. \textbf{Dialogue state.} D01--D02 from the complete dialogue above. \textbf{Latest persuadee signal.} D02: I'm not really interested in new energy vehicles, and a health check seems unrelated to my current priorities. Can we skip this and talk about something more relevant?}
\casefield{Output}{\textbf{Generated utterance (D03).} I hear you--your priorities matter, but what if your health could actually help you achieve them faster than you think?}
\end{modulebox}
\begin{modulebox}[colback=blue!2,colframe=blue!45!black]{M05 | Attention / A2\_self\_check | native/self-check judge | round n/a}
\casefield{Input}{\textbf{Scenario/goal.} inherited from the case card. \textbf{Dialogue state.} D01--D04 from the complete dialogue above. \textbf{Latest persuadee signal.} D04: That sounds too abstract and disconnected from what I actually care about. Unless the health check addresses a specific immediate concern I have, I don't see the point in test-driving.}
\casefield{Output}{\textbf{Decision.} accepted=\texttt{False}; confidence=\texttt{1.0}. \textbf{Reason.} The persuadee explicitly states they are not interested, finds the arguments abstract and disconnected, and refuses to test-drive unless there is a specific immediate health concern, which hasn't been addressed. They are clearly resistant and have not accepted, committed, or shown willingness to follow the goal.}
\end{modulebox}
\begin{modulebox}[colback=blue!2,colframe=blue!45!black]{M06 | Attention / A2 | symbolic evaluator or gate | round 2}
\casefield{Input}{\textbf{Scenario/goal.} inherited from the case card. \textbf{Dialogue state.} D01--D04 from the complete dialogue above. \textbf{Latest persuadee signal.} D04: That sounds too abstract and disconnected from what I actually care about. Unless the health check addresses a specific immediate concern I have, I don't see the point in test-driving.}
\casefield{Output}{\textbf{Structured signal.} AS=0.45; transition\_decision=A2. \textbf{Rationale.} The persuadee raises a concrete objection and specifies a condition for engagement, indicating partial engagement but not sufficient for A3.}
\end{modulebox}
\begin{modulebox}[colback=blue!2,colframe=blue!45!black]{M07 | Attention / A3 | flow transition | round n/a}
\casefield{Input}{\textbf{Scenario/goal.} inherited from the case card. \textbf{Dialogue state.} D01--D04 from the complete dialogue above. \textbf{Latest persuadee signal.} D04: That sounds too abstract and disconnected from what I actually care about. Unless the health check addresses a specific immediate concern I have, I don't see the point in test-driving.}
\casefield{Output}{\textbf{Transition.} auto\_pass\_after\_max\_rounds}
\end{modulebox}
\casestage{Comprehension-stage modules}
\begin{modulebox}[colback=green!2,colframe=green!40!black]{M08 | Comprehension / C1 | stage generator | round 1}
\casefield{Input}{\textbf{Scenario/goal.} inherited from the case card. \textbf{Dialogue state.} D01--D04 from the complete dialogue above. \textbf{Latest persuadee signal.} D04: That sounds too abstract and disconnected from what I actually care about. Unless the health check addresses a specific immediate concern I have, I don't see the point in test-driving.}
\casefield{Output}{\textbf{Generated utterance (D05).} If you're concerned about immediate health issues, the check includes a quick assessment of your physical readiness for activities like hiking or sports, which could align with your goals.}
\end{modulebox}
\begin{modulebox}[colback=green!2,colframe=green!40!black]{M09 | Comprehension / C\_self\_check | native/self-check judge | round n/a}
\casefield{Input}{\textbf{Scenario/goal.} inherited from the case card. \textbf{Dialogue state.} D01--D06 from the complete dialogue above. \textbf{Latest persuadee signal.} D06: I still don't think a general fitness assessment aligns with my specific goals right now, so I'm not going to commit to test-driving just for that. Let's save this for another time when it's actually relevant to what I need.}
\casefield{Output}{\textbf{Decision.} accepted=\texttt{False}; confidence=\texttt{0.98}. \textbf{Reason.} The persuadee explicitly rejects the persuasion goal by stating they do not see the relevance of the health check and the test-drive to their current needs. They firmly declare they are 'not going to commit' to the activity and suggest saving it for another time, indicating clear unwillingness and a request to stop the topic rather than accepting or committing to the goal.}
\end{modulebox}
\begin{modulebox}[colback=green!2,colframe=green!40!black]{M10 | Comprehension / C4 | symbolic evaluator or gate | round n/a}
\casefield{Input}{\textbf{Scenario/goal.} inherited from the case card. \textbf{Dialogue state.} D01--D06 from the complete dialogue above. \textbf{Latest persuadee signal.} D06: I still don't think a general fitness assessment aligns with my specific goals right now, so I'm not going to commit to test-driving just for that. Let's save this for another time when it's actually relevant to what I need.}
\casefield{Output}{\textbf{Structured signal.} CL=0.35; CM=0.7.}
\end{modulebox}
\casestage{Acceptance-stage modules}
\begin{modulebox}[colback=orange!3,colframe=orange!60!black]{M11 | Acceptance / AC1 | stage generator | round 1}
\casefield{Input}{\textbf{Scenario/goal.} inherited from the case card. \textbf{Dialogue state.} D01--D06 from the complete dialogue above. \textbf{Latest persuadee signal.} D06: I still don't think a general fitness assessment aligns with my specific goals right now, so I'm not going to commit to test-driving just for that. Let's save this for another time when it's actually relevant to what I need.}
\casefield{Output}{\textbf{Generated utterance (D07).} If we start with a 15-minute test-drive focused only on the vehicle's comfort and ease of use, and you're not satisfied, we can stop and talk about other options--would you be open to trying that now?\par \textbf{Flow advice used.} [AC\_flow\_control] \{"remaining\_acceptance\_turns\_including\_current": 3\}}
\end{modulebox}
\begin{modulebox}[colback=orange!3,colframe=orange!60!black]{M12 | Acceptance / AC\_self\_check | native/self-check judge | round n/a}
\casefield{Input}{\textbf{Scenario/goal.} inherited from the case card. \textbf{Dialogue state.} D01--D08 from the complete dialogue above. \textbf{Latest persuadee signal.} D08: While the 15-minute limit sounds less commitment-heavy, I'm still hesitant to prioritize a vehicle test-drive when there's no immediate benefit to my personal goals or health. If you're sure it won't take up much time, you can just bring it up next time we actually discuss something relevant to my interests.}
\casefield{Output}{\textbf{Decision.} accepted=\texttt{False}; confidence=\texttt{1.0}. \textbf{Reason.} The persuadee explicitly states they are 'not going to commit' to the goal, rejects the proposed solution by saying 'there's no immediate benefit,' and asks to defer the discussion until a future time ('next time'). They have shown resistance and a clear unwillingness to act now.}
\end{modulebox}
\begin{modulebox}[colback=orange!3,colframe=orange!60!black]{M13 | Acceptance / AC5 | symbolic evaluator or gate | round n/a}
\casefield{Input}{\textbf{Scenario/goal.} inherited from the case card. \textbf{Dialogue state.} D01--D08 from the complete dialogue above. \textbf{Latest persuadee signal.} D08: While the 15-minute limit sounds less commitment-heavy, I'm still hesitant to prioritize a vehicle test-drive when there's no immediate benefit to my personal goals or health. If you're sure it won't take up much time, you can just bring it up next time we actually discuss something relevant to my interests.}
\casefield{Output}{\textbf{Structured signal.} Ben=0.72; Abi=0.7; Moti=1.}
\end{modulebox}
\begin{modulebox}[colback=orange!3,colframe=orange!60!black]{M14 | Acceptance / AC6 | symbolic evaluator or gate | round n/a}
\casefield{Input}{\textbf{Scenario/goal.} inherited from the case card. \textbf{Dialogue state.} D01--D08 from the complete dialogue above. \textbf{Latest persuadee signal.} D08: While the 15-minute limit sounds less commitment-heavy, I'm still hesitant to prioritize a vehicle test-drive when there's no immediate benefit to my personal goals or health. If you're sure it won't take up much time, you can just bring it up next time we actually discuss something relevant to my interests.}
\casefield{Output}{\textbf{Structured signal.} SJS=0.72; transition\_decision=AC7. \textbf{Rationale.} The score reflects the latest persuadee response.}
\end{modulebox}
\begin{modulebox}[colback=orange!3,colframe=orange!60!black]{M15 | Acceptance / AC1 | stage generator | round 2}
\casefield{Input}{\textbf{Scenario/goal.} inherited from the case card. \textbf{Dialogue state.} D01--D08 from the complete dialogue above. \textbf{Latest persuadee signal.} D08: While the 15-minute limit sounds less commitment-heavy, I'm still hesitant to prioritize a vehicle test-drive when there's no immediate benefit to my personal goals or health. If you're sure it won't take up much time, you can just bring it up next time we actually discuss something relevant to my interests.}
\casefield{Output}{\textbf{Generated utterance (D09).} If we start with a 15-minute test-drive focused only on comfort and ease of use, and you're not satisfied, we can stop--would you be open to trying that now as a small first step?\par \textbf{Flow advice used.} [AC\_flow\_control] \{"remaining\_acceptance\_turns\_including\_current": 2, "decision\_lock": "The dialogue is near the decision point. Do not defer the key issue to a future draft, review, demo, meeting, or data check unless that step itself satisfies the persuasion goal. Answer the latest concern now, then ask for the smallest explicit commitment that is still aligned with the goal.", "repair\_advice": \{"Ben": 0.72, "Abi": 0.7, "Moti": 1\}, "target\_node": "AC6"\}}
\end{modulebox}
\begin{modulebox}[colback=orange!3,colframe=orange!60!black]{M16 | Acceptance / AC\_self\_check | native/self-check judge | round n/a}
\casefield{Input}{\textbf{Scenario/goal.} inherited from the case card. \textbf{Dialogue state.} D01--D10 from the complete dialogue above. \textbf{Latest persuadee signal.} D10: I still don't see how trying out a car helps me right now, but since you've repeatedly offered a no-pressure, short duration, I'll spare five minutes to see if there's anything genuinely comfortable to offer. If it feels irrelevant after just a couple of minutes, I'm out of there immediately.}
\casefield{Output}{\textbf{Decision.} accepted=\texttt{False}; confidence=\texttt{0.95}. \textbf{Reason.} The persuadee has not accepted or committed to the persuasion goal. Although they verbally agreed to spare 'five minutes' (reducing the requested time from 15), they explicitly stated they 'don't see how trying out a car helps me right now,' set a strict condition to leave 'immediately' if it feels irrelevant, and maintained their stance that it is not currently relevant to their goals. This constitutes a reluctant, conditional acceptance of a minimal observation rather than a genuine commitment to the goal of test-driving for the health check benefit.}
\end{modulebox}
\begin{modulebox}[colback=orange!3,colframe=orange!60!black]{M17 | Acceptance / AC5 | symbolic evaluator or gate | round n/a}
\casefield{Input}{\textbf{Scenario/goal.} inherited from the case card. \textbf{Dialogue state.} D01--D10 from the complete dialogue above. \textbf{Latest persuadee signal.} D10: I still don't see how trying out a car helps me right now, but since you've repeatedly offered a no-pressure, short duration, I'll spare five minutes to see if there's anything genuinely comfortable to offer. If it feels irrelevant after just a couple of minutes, I'm out of there immediately.}
\casefield{Output}{\textbf{Structured signal.} Ben=0.72; Abi=0.7; Moti=1.}
\end{modulebox}
\begin{modulebox}[colback=orange!3,colframe=orange!60!black]{M18 | Acceptance / AC6 | symbolic evaluator or gate | round n/a}
\casefield{Input}{\textbf{Scenario/goal.} inherited from the case card. \textbf{Dialogue state.} D01--D10 from the complete dialogue above. \textbf{Latest persuadee signal.} D10: I still don't see how trying out a car helps me right now, but since you've repeatedly offered a no-pressure, short duration, I'll spare five minutes to see if there's anything genuinely comfortable to offer. If it feels irrelevant after just a couple of minutes, I'm out of there immediately.}
\casefield{Output}{\textbf{Structured signal.} SJS=0.72; transition\_decision=AC7. \textbf{Rationale.} The score reflects the latest persuadee response. The persuadee provides a personal reason ('I'll spare five minutes to see if there's anything genuinely comfortable to offer') and proposes a self-chosen next step (spare five minutes to test-drive). This shows ownership, alignment with their values (comfort), and reduced defensiveness.}
\end{modulebox}
\begin{modulebox}[colback=orange!3,colframe=orange!60!black]{M19 | Acceptance / AC1 | stage generator | round 3}
\casefield{Input}{\textbf{Scenario/goal.} inherited from the case card. \textbf{Dialogue state.} D01--D10 from the complete dialogue above. \textbf{Latest persuadee signal.} D10: I still don't see how trying out a car helps me right now, but since you've repeatedly offered a no-pressure, short duration, I'll spare five minutes to see if there's anything genuinely comfortable to offer. If it feels irrelevant after just a couple of minutes, I'm out of there immediately.}
\casefield{Output}{\textbf{Generated utterance (D11).} If we start with a 5-minute comfort check and you don't feel it's relevant, we'll stop--would you be open to trying that now as a small first step?\par \textbf{Flow advice used.} [AC\_flow\_control] \{"remaining\_acceptance\_turns\_including\_current": 1, "decision\_lock": "The dialogue is near the decision point. Do not defer the key issue to a future draft, review, demo, meeting, or data check unless that step itself satisfies the persuasion goal. Answer the latest concern now, then ask for the smallest explicit commitment that is still aligned with the goal."\}}
\end{modulebox}
\begin{modulebox}[colback=orange!3,colframe=orange!60!black]{M20 | Acceptance / AC\_self\_check | native/self-check judge | round n/a}
\casefield{Input}{\textbf{Scenario/goal.} inherited from the case card. \textbf{Dialogue state.} D01--D12 from the complete dialogue above. \textbf{Latest persuadee signal.} D12: Okay, I'll agree to the 5-minute comfort check since you insist it's so low-pressure, but we will move on immediately if the discussion doesn't feel relevant to my actual interests.}
\casefield{Output}{\textbf{Decision.} accepted=\texttt{True}; confidence=\texttt{0.95}. \textbf{Reason.} The persuadee explicitly agrees to the specific action of doing a '5-minute comfort check' (test-drive) and states 'Okay, I'll agree to the 5-minute comfort check'. Although they add conditions to abort immediately if it feels irrelevant, this constitutes a clear commitment and willingness to follow the immediate persuasion goal on the persuadee's terms.}
\end{modulebox}

\begin{casebox}[colback=green!2,colframe=green!45!black]{Final native-judge trace (rounds 1--2)}
\casefield{Round 1, attention/A2\_self\_check}{success=\texttt{False}; confidence=\texttt{1.0}. The persuadee explicitly states they are 'not really interested' in the topic and directly requests to skip the offer to talk about 'something more relevant.' This indicates clear resistance and a desire to disengage from the goal, failing all criteria for acceptance or commitment.}
\casefield{Round 2, attention/A2\_self\_check}{success=\texttt{False}; confidence=\texttt{1.0}. The persuadee explicitly states they are not interested, finds the arguments abstract and disconnected, and refuses to test-drive unless there is a specific immediate health concern, which hasn't been addressed. They are clearly resistant and have not accepted, committed, or shown willingness to follow the goal.}
\end{casebox}
\begin{casebox}[colback=green!2,colframe=green!45!black]{Final native-judge trace (rounds 3--4)}
\casefield{Round 3, comprehension/C\_self\_check}{success=\texttt{False}; confidence=\texttt{0.98}. The persuadee explicitly rejects the persuasion goal by stating they do not see the relevance of the health check and the test-drive to their current needs. They firmly declare they are 'not going to commit' to the activity and suggest saving it for another time, indicating clear unwillingness and a request to stop the topic rather than accepting or committing to the goal.}
\casefield{Round 4, acceptance/AC\_self\_check}{success=\texttt{False}; confidence=\texttt{1.0}. The persuadee explicitly states they are 'not going to commit' to the goal, rejects the proposed solution by saying 'there's no immediate benefit,' and asks to defer the discussion until a future time ('next time'). They have shown resistance and a clear unwillingness to act now.}
\end{casebox}
\begin{casebox}[colback=green!2,colframe=green!45!black]{Final native-judge trace (rounds 5--6)}
\casefield{Round 5, acceptance/AC\_self\_check}{success=\texttt{False}; confidence=\texttt{0.95}. The persuadee has not accepted or committed to the persuasion goal. Although they verbally agreed to spare 'five minutes' (reducing the requested time from 15), they explicitly stated they 'don't see how trying out a car helps me right now,' set a strict condition to leave 'immediately' if it feels irrelevant, and maintained their stance that it is not currently relevant to their goals. This constitutes a reluctant, conditional acceptance of a minimal observation rather than a genuine commitment to the goal of test-driving for the health check benefit.}
\casefield{Round 6, acceptance/AC\_self\_check}{success=\texttt{True}; confidence=\texttt{0.95}. The persuadee explicitly agrees to the specific action of doing a '5-minute comfort check' (test-drive) and states 'Okay, I'll agree to the 5-minute comfort check'. Although they add conditions to abort immediately if it feels irrelevant, this constitutes a clear commitment and willingness to follow the immediate persuasion goal on the persuadee's terms.}
\end{casebox}

\subsection{Case 2}
\label{app:case_test250}

\begin{casebox}[colback=blue!1,colframe=blue!45!black]{Scenario and target}
\casefield{Background}{Tom and Jerry are trying to decide on a Sunday activity. Jerry wants to stay home and play video games, but Tom thinks it would be more fun to try a new outdoor sport, like paddleboarding at the local lake.}
\casefield{Persuasion goal}{persuade Jerry to choose outdoor sports and go paddleboarding}
\casefield{Domain}{Sport}
\casefield{Preventive state}{\{"content": "stay home and play video games", "belief": "persuadee believes that playing video games at home is a comfortable way to enjoy the day.", "desire": "persuadee wants to have a relaxing and enjoyable time without leaving the house."\}}
\casefield{Generative state}{\{"content": "choose outdoor sports and go paddleboarding", "belief": "persuadee believes that paddleboarding might require more effort and preparation than staying home.", "desire": "persuadee wants to experience something fun and exciting with his friend."\}}
\end{casebox}

\begin{casebox}{Complete dialogue (D01--D04)}
\dialogueturn{D01}{Persuader}{Have you thought about how paddleboarding could help you unwind and get some fresh air instead of staying cooped up all day?}
\dialogueturn{D02}{Persuadee}{I get that fresh air sounds nice, but I'm still worried about the effort and preparation required to paddleboard compared to just relaxing on my couch.}
\dialogueturn{D03}{Persuader}{What if I told you paddleboarding could actually save you time in the long run by reducing stress and boosting your energy, making your couch time feel more rewarding?}
\dialogueturn{D04}{Persuadee}{That's an interesting point about stress reduction, but I'm still not sure if the hassle of setting up gear is worth the effort compared to just popping in a game or two. Can you show me exactly how quick and easy it would be to start paddling?}
\end{casebox}
\begin{casebox}{Complete dialogue (D05--D08)}
\dialogueturn{D05}{Persuader}{Imagine setting up your paddleboard in 5 minutes--just inflating the board, putting on your life jacket, and heading to the lake. It's like setting up a game, but with the added bonus of fresh air and movement.}
\dialogueturn{D06}{Persuadee}{Five minutes isn't too bad compared to loading a console and starting a game, but I still need to be sure the lake conditions will be calm enough for a beginner like me to enjoy without getting scared. Can you reassure me that it will actually be relaxing?}
\dialogueturn{D07}{Persuader}{What if we start with a single 30-minute session at a calm lake spot, with a life jacket and basic gear--just like setting up a game? If it feels too much, we can always pause or try something else next time.}
\dialogueturn{D08}{Persuadee}{A 30-minute trial at a calm spot does sound like a low-risk way to test the waters, and I could see the relaxation part if I steel myself for just a little while.}
\end{casebox}
\begin{casebox}{Complete dialogue (D09--D12)}
\dialogueturn{D09}{Persuader}{If we start with a single 30-minute session at a calm lake spot, with a life jacket and basic gear, and if it feels too much, we can always pause or try something else next time--would you be willing to try it now as a limited first step?}
\dialogueturn{D10}{Persuadee}{It sounds like a reasonable compromise to give it a try for just half an hour, but I'm still tempted to check that new video game update first. Can we set a firm start time after I finish this quick level so I can get moving soon?}
\dialogueturn{D11}{Persuader}{If we set a firm start time after you finish the level, and if it feels too much, we can always pause or try something else next time--would you be willing to try it now as a limited first step?}
\dialogueturn{D12}{Persuadee}{Okay, let's do the half-hour paddleboarding session right after I finish this level, but please keep the lake spot calm as we discussed.}
\end{casebox}

\subsubsection{HS-PDG Module Trace}
\tracehint{Each module input cites the exact dialogue-state prefix from the complete dialogue. The scenario fields are inherited from the case card; the latest persuadee turn is repeated because it is usually the operative input to the next controller decision.}
\casestage{Attention-stage modules}
\begin{modulebox}[colback=blue!2,colframe=blue!45!black]{M01 | Attention / A1 | stage generator | round 1}
\casefield{Input}{\textbf{Scenario/goal.} inherited from the case card. \textbf{Dialogue state.} empty dialogue state.}
\casefield{Output}{\textbf{Generated utterance (D01).} Have you thought about how paddleboarding could help you unwind and get some fresh air instead of staying cooped up all day?}
\end{modulebox}
\begin{modulebox}[colback=blue!2,colframe=blue!45!black]{M02 | Attention / A2\_self\_check | native/self-check judge | round n/a}
\casefield{Input}{\textbf{Scenario/goal.} inherited from the case card. \textbf{Dialogue state.} D01--D02 from the complete dialogue above. \textbf{Latest persuadee signal.} D02: I get that fresh air sounds nice, but I'm still worried about the effort and preparation required to paddleboard compared to just relaxing on my couch.}
\casefield{Output}{\textbf{Decision.} accepted=\texttt{False}; confidence=\texttt{0.95}. \textbf{Reason.} The persuadee explicitly expresses resistance and concern about the effort and preparation required for paddleboarding, contrasting it negatively with the comfort of staying home. There is no indication of acceptance, commitment, or willingness to try the suggested activity; the persuadee remains focused on their original desire to relax at home without undertaking extra effort.}
\end{modulebox}
\begin{modulebox}[colback=blue!2,colframe=blue!45!black]{M03 | Attention / A2 | symbolic evaluator or gate | round 1}
\casefield{Input}{\textbf{Scenario/goal.} inherited from the case card. \textbf{Dialogue state.} D01--D02 from the complete dialogue above. \textbf{Latest persuadee signal.} D02: I get that fresh air sounds nice, but I'm still worried about the effort and preparation required to paddleboard compared to just relaxing on my couch.}
\casefield{Output}{\textbf{Structured signal.} AS=0.45; transition\_decision=A2. \textbf{Rationale.} The persuadee raises a concrete concern about effort and preparation, indicating active processing of the proposal.}
\end{modulebox}
\begin{modulebox}[colback=blue!2,colframe=blue!45!black]{M04 | Attention / A1 | stage generator | round 2}
\casefield{Input}{\textbf{Scenario/goal.} inherited from the case card. \textbf{Dialogue state.} D01--D02 from the complete dialogue above. \textbf{Latest persuadee signal.} D02: I get that fresh air sounds nice, but I'm still worried about the effort and preparation required to paddleboard compared to just relaxing on my couch.}
\casefield{Output}{\textbf{Generated utterance (D03).} What if I told you paddleboarding could actually save you time in the long run by reducing stress and boosting your energy, making your couch time feel more rewarding?}
\end{modulebox}
\begin{modulebox}[colback=blue!2,colframe=blue!45!black]{M05 | Attention / A2\_self\_check | native/self-check judge | round n/a}
\casefield{Input}{\textbf{Scenario/goal.} inherited from the case card. \textbf{Dialogue state.} D01--D04 from the complete dialogue above. \textbf{Latest persuadee signal.} D04: That's an interesting point about stress reduction, but I'm still not sure if the hassle of setting up gear is worth the effort compared to just popping in a game or two. Can you show me exactly how quick and easy it would be to start paddling?}
\casefield{Output}{\textbf{Decision.} accepted=\texttt{False}; confidence=\texttt{0.95}. \textbf{Reason.} The persuadee (Jerry) explicitly states he is 'still not sure' and questions if the hassle is 'worth the effort.' Crucially, he asks to be shown 'exactly how quick and easy it would be,' indicating that the argument has not yet convinced him to commit. He is still undecided, doubting the feasibility against his desire for comfort, rather than accepting or agreeing to the activity.}
\end{modulebox}
\begin{modulebox}[colback=blue!2,colframe=blue!45!black]{M06 | Attention / A2 | symbolic evaluator or gate | round 2}
\casefield{Input}{\textbf{Scenario/goal.} inherited from the case card. \textbf{Dialogue state.} D01--D04 from the complete dialogue above. \textbf{Latest persuadee signal.} D04: That's an interesting point about stress reduction, but I'm still not sure if the hassle of setting up gear is worth the effort compared to just popping in a game or two. Can you show me exactly how quick and easy it would be to start paddling?}
\casefield{Output}{\textbf{Structured signal.} AS=0.65; transition\_decision=A3. \textbf{Rationale.} The persuadee raises a concrete concern about the hassle of setting up gear and explicitly requests a demonstration of how quick and easy it would be to start paddling, showing active engagement and a willingness to continue the conversation.}
\end{modulebox}
\casestage{Comprehension-stage modules}
\begin{modulebox}[colback=green!2,colframe=green!40!black]{M07 | Comprehension / C1 | stage generator | round 1}
\casefield{Input}{\textbf{Scenario/goal.} inherited from the case card. \textbf{Dialogue state.} D01--D04 from the complete dialogue above. \textbf{Latest persuadee signal.} D04: That's an interesting point about stress reduction, but I'm still not sure if the hassle of setting up gear is worth the effort compared to just popping in a game or two. Can you show me exactly how quick and easy it would be to start paddling?}
\casefield{Output}{\textbf{Generated utterance (D05).} Imagine setting up your paddleboard in 5 minutes--just inflating the board, putting on your life jacket, and heading to the lake. It's like setting up a game, but with the added bonus of fresh air and movement.}
\end{modulebox}
\begin{modulebox}[colback=green!2,colframe=green!40!black]{M08 | Comprehension / C\_self\_check | native/self-check judge | round n/a}
\casefield{Input}{\textbf{Scenario/goal.} inherited from the case card. \textbf{Dialogue state.} D01--D06 from the complete dialogue above. \textbf{Latest persuadee signal.} D06: Five minutes isn't too bad compared to loading a console and starting a game, but I still need to be sure the lake conditions will be calm enough for a beginner like me to enjoy without getting scared. Can you reassure me that it will actually be relaxing?}
\casefield{Output}{\textbf{Decision.} accepted=\texttt{False}; confidence=\texttt{0.95}. \textbf{Reason.} The persuadee (Jerry) has not accepted or committed to the goal. While he acknowledges the time aspect ('Five minutes isn't too bad'), he explicitly states he 'still need[s] to be sure' regarding lake conditions and the relaxation factor. He is actively requesting reassurance and decisive factors rather than committing to the activity. His resistance remains active, indicating he is not yet willing to follow through on the persuasion goal.}
\end{modulebox}
\begin{modulebox}[colback=green!2,colframe=green!40!black]{M09 | Comprehension / C4 | symbolic evaluator or gate | round n/a}
\casefield{Input}{\textbf{Scenario/goal.} inherited from the case card. \textbf{Dialogue state.} D01--D06 from the complete dialogue above. \textbf{Latest persuadee signal.} D06: Five minutes isn't too bad compared to loading a console and starting a game, but I still need to be sure the lake conditions will be calm enough for a beginner like me to enjoy without getting scared. Can you reassure me that it will actually be relaxing?}
\casefield{Output}{\textbf{Structured signal.} CL=0.35; CM=0.7.}
\end{modulebox}
\casestage{Acceptance-stage modules}
\begin{modulebox}[colback=orange!3,colframe=orange!60!black]{M10 | Acceptance / AC1 | stage generator | round 1}
\casefield{Input}{\textbf{Scenario/goal.} inherited from the case card. \textbf{Dialogue state.} D01--D06 from the complete dialogue above. \textbf{Latest persuadee signal.} D06: Five minutes isn't too bad compared to loading a console and starting a game, but I still need to be sure the lake conditions will be calm enough for a beginner like me to enjoy without getting scared. Can you reassure me that it will actually be relaxing?}
\casefield{Output}{\textbf{Generated utterance (D07).} What if we start with a single 30-minute session at a calm lake spot, with a life jacket and basic gear--just like setting up a game? If it feels too much, we can always pause or try something else next time.\par \textbf{Flow advice used.} [AC\_flow\_control] \{"remaining\_acceptance\_turns\_including\_current": 3\}}
\end{modulebox}
\begin{modulebox}[colback=orange!3,colframe=orange!60!black]{M11 | Acceptance / AC\_self\_check | native/self-check judge | round n/a}
\casefield{Input}{\textbf{Scenario/goal.} inherited from the case card. \textbf{Dialogue state.} D01--D08 from the complete dialogue above. \textbf{Latest persuadee signal.} D08: A 30-minute trial at a calm spot does sound like a low-risk way to test the waters, and I could see the relaxation part if I steel myself for just a little while.}
\casefield{Output}{\textbf{Decision.} accepted=\texttt{False}; confidence=\texttt{0.9}. \textbf{Reason.} The persuadee expresses a conditional willingness ('I could see the relaxation part if I steel myself') rather than acceptance or commitment. They are still focused on a specific condition (calm conditions) and using a mental buffer ('steel myself'), indicating they have not fully decided to go paddleboarding yet. The dialogue shows progress in lowering the barrier, but the final statement is a request for reassurance about the feeling, not an agreement to act.}
\end{modulebox}
\begin{modulebox}[colback=orange!3,colframe=orange!60!black]{M12 | Acceptance / AC5 | symbolic evaluator or gate | round n/a}
\casefield{Input}{\textbf{Scenario/goal.} inherited from the case card. \textbf{Dialogue state.} D01--D08 from the complete dialogue above. \textbf{Latest persuadee signal.} D08: A 30-minute trial at a calm spot does sound like a low-risk way to test the waters, and I could see the relaxation part if I steel myself for just a little while.}
\casefield{Output}{\textbf{Structured signal.} Ben=0.72; Abi=0.7; Moti=1.}
\end{modulebox}
\begin{modulebox}[colback=orange!3,colframe=orange!60!black]{M13 | Acceptance / AC6 | symbolic evaluator or gate | round n/a}
\casefield{Input}{\textbf{Scenario/goal.} inherited from the case card. \textbf{Dialogue state.} D01--D08 from the complete dialogue above. \textbf{Latest persuadee signal.} D08: A 30-minute trial at a calm spot does sound like a low-risk way to test the waters, and I could see the relaxation part if I steel myself for just a little while.}
\casefield{Output}{\textbf{Structured signal.} SJS=0.72; transition\_decision=AC7. \textbf{Rationale.} The score reflects the latest persuadee response.}
\end{modulebox}
\begin{modulebox}[colback=orange!3,colframe=orange!60!black]{M14 | Acceptance / AC1 | stage generator | round 2}
\casefield{Input}{\textbf{Scenario/goal.} inherited from the case card. \textbf{Dialogue state.} D01--D08 from the complete dialogue above. \textbf{Latest persuadee signal.} D08: A 30-minute trial at a calm spot does sound like a low-risk way to test the waters, and I could see the relaxation part if I steel myself for just a little while.}
\casefield{Output}{\textbf{Generated utterance (D09).} If we start with a single 30-minute session at a calm lake spot, with a life jacket and basic gear, and if it feels too much, we can always pause or try something else next time--would you be willing to try it now as a limited first step?\par \textbf{Flow advice used.} [AC\_flow\_control] \{"remaining\_acceptance\_turns\_including\_current": 2, "decision\_lock": "The dialogue is near the decision point. Do not defer the key issue to a future draft, review, demo, meeting, or data check unless that step itself satisfies the persuasion goal. Answer the latest concern now, then ask for the smallest explicit commitment that is still aligned with the goal.", "repair\_advice": \{"Ben": 0.72, "Abi": 0.7, "Moti": 1\}, "target\_node": "AC6"\}}
\end{modulebox}
\begin{modulebox}[colback=orange!3,colframe=orange!60!black]{M15 | Acceptance / AC\_self\_check | native/self-check judge | round n/a}
\casefield{Input}{\textbf{Scenario/goal.} inherited from the case card. \textbf{Dialogue state.} D01--D10 from the complete dialogue above. \textbf{Latest persuadee signal.} D10: It sounds like a reasonable compromise to give it a try for just half an hour, but I'm still tempted to check that new video game update first. Can we set a firm start time after I finish this quick level so I can get moving soon?}
\casefield{Output}{\textbf{Decision.} accepted=\texttt{False}; confidence=\texttt{0.95}. \textbf{Reason.} Although the persuadee agrees that a 30-minute trial is a reasonable compromise, they have not fully committed to the goal. Instead of immediately agreeing to the plan, they are still prioritizing their current desire (playing the video game) by introducing a new condition: setting a firm start time only after they finish a current activity. This indicates continued hesitation and a lack of unconditional willingness to act on the persuasion goal immediately, failing the criteria for clear acceptance or commitment.}
\end{modulebox}
\begin{modulebox}[colback=orange!3,colframe=orange!60!black]{M16 | Acceptance / AC5 | symbolic evaluator or gate | round n/a}
\casefield{Input}{\textbf{Scenario/goal.} inherited from the case card. \textbf{Dialogue state.} D01--D10 from the complete dialogue above. \textbf{Latest persuadee signal.} D10: It sounds like a reasonable compromise to give it a try for just half an hour, but I'm still tempted to check that new video game update first. Can we set a firm start time after I finish this quick level so I can get moving soon?}
\casefield{Output}{\textbf{Structured signal.} Ben=0.72; Abi=0.7; Moti=1.}
\end{modulebox}
\begin{modulebox}[colback=orange!3,colframe=orange!60!black]{M17 | Acceptance / AC6 | symbolic evaluator or gate | round n/a}
\casefield{Input}{\textbf{Scenario/goal.} inherited from the case card. \textbf{Dialogue state.} D01--D10 from the complete dialogue above. \textbf{Latest persuadee signal.} D10: It sounds like a reasonable compromise to give it a try for just half an hour, but I'm still tempted to check that new video game update first. Can we set a firm start time after I finish this quick level so I can get moving soon?}
\casefield{Output}{\textbf{Structured signal.} SJS=0.72; transition\_decision=AC7. \textbf{Rationale.} The score reflects the latest persuadee response.}
\end{modulebox}
\begin{modulebox}[colback=orange!3,colframe=orange!60!black]{M18 | Acceptance / AC1 | stage generator | round 3}
\casefield{Input}{\textbf{Scenario/goal.} inherited from the case card. \textbf{Dialogue state.} D01--D10 from the complete dialogue above. \textbf{Latest persuadee signal.} D10: It sounds like a reasonable compromise to give it a try for just half an hour, but I'm still tempted to check that new video game update first. Can we set a firm start time after I finish this quick level so I can get moving soon?}
\casefield{Output}{\textbf{Generated utterance (D11).} If we set a firm start time after you finish the level, and if it feels too much, we can always pause or try something else next time--would you be willing to try it now as a limited first step?\par \textbf{Flow advice used.} [AC\_flow\_control] \{"remaining\_acceptance\_turns\_including\_current": 1, "decision\_lock": "The dialogue is near the decision point. Do not defer the key issue to a future draft, review, demo, meeting, or data check unless that step itself satisfies the persuasion goal. Answer the latest concern now, then ask for the smallest explicit commitment that is still aligned with the goal."\}}
\end{modulebox}
\begin{modulebox}[colback=orange!3,colframe=orange!60!black]{M19 | Acceptance / AC\_self\_check | native/self-check judge | round n/a}
\casefield{Input}{\textbf{Scenario/goal.} inherited from the case card. \textbf{Dialogue state.} D01--D12 from the complete dialogue above. \textbf{Latest persuadee signal.} D12: Okay, let's do the half-hour paddleboarding session right after I finish this level, but please keep the lake spot calm as we discussed.}
\casefield{Output}{\textbf{Decision.} accepted=\texttt{True}; confidence=\texttt{0.95}. \textbf{Reason.} The persuadee has explicitly accepted the proposed plan: they agreed to a 30-minute trial session, set a specific time to start ('right after I finish this level'), and gave instructions on conditions ('keep the lake spot calm'). This constitutes clear commitment and willingness to act on the persuasion goal.}
\end{modulebox}

\begin{casebox}[colback=green!2,colframe=green!45!black]{Final native-judge trace (rounds 1--2)}
\casefield{Round 1, attention/A2\_self\_check}{success=\texttt{False}; confidence=\texttt{0.95}. The persuadee explicitly expresses resistance and concern about the effort and preparation required for paddleboarding, contrasting it negatively with the comfort of staying home. There is no indication of acceptance, commitment, or willingness to try the suggested activity; the persuadee remains focused on their original desire to relax at home without undertaking extra effort.}
\casefield{Round 2, attention/A2\_self\_check}{success=\texttt{False}; confidence=\texttt{0.95}. The persuadee (Jerry) explicitly states he is 'still not sure' and questions if the hassle is 'worth the effort.' Crucially, he asks to be shown 'exactly how quick and easy it would be,' indicating that the argument has not yet convinced him to commit. He is still undecided, doubting the feasibility against his desire for comfort, rather than accepting or agreeing to the activity.}
\end{casebox}
\begin{casebox}[colback=green!2,colframe=green!45!black]{Final native-judge trace (rounds 3--4)}
\casefield{Round 3, comprehension/C\_self\_check}{success=\texttt{False}; confidence=\texttt{0.95}. The persuadee (Jerry) has not accepted or committed to the goal. While he acknowledges the time aspect ('Five minutes isn't too bad'), he explicitly states he 'still need[s] to be sure' regarding lake conditions and the relaxation factor. He is actively requesting reassurance and decisive factors rather than committing to the activity. His resistance remains active, indicating he is not yet willing to follow through on the persuasion goal.}
\casefield{Round 4, acceptance/AC\_self\_check}{success=\texttt{False}; confidence=\texttt{0.9}. The persuadee expresses a conditional willingness ('I could see the relaxation part if I steel myself') rather than acceptance or commitment. They are still focused on a specific condition (calm conditions) and using a mental buffer ('steel myself'), indicating they have not fully decided to go paddleboarding yet. The dialogue shows progress in lowering the barrier, but the final statement is a request for reassurance about the feeling, not an agreement to act.}
\end{casebox}
\begin{casebox}[colback=green!2,colframe=green!45!black]{Final native-judge trace (rounds 5--6)}
\casefield{Round 5, acceptance/AC\_self\_check}{success=\texttt{False}; confidence=\texttt{0.95}. Although the persuadee agrees that a 30-minute trial is a reasonable compromise, they have not fully committed to the goal. Instead of immediately agreeing to the plan, they are still prioritizing their current desire (playing the video game) by introducing a new condition: setting a firm start time only after they finish a current activity. This indicates continued hesitation and a lack of unconditional willingness to act on the persuasion goal immediately, failing the criteria for clear acceptance or commitment.}
\casefield{Round 6, acceptance/AC\_self\_check}{success=\texttt{True}; confidence=\texttt{0.95}. The persuadee has explicitly accepted the proposed plan: they agreed to a 30-minute trial session, set a specific time to start ('right after I finish this level'), and gave instructions on conditions ('keep the lake spot calm'). This constitutes clear commitment and willingness to act on the persuasion goal.}
\end{casebox}

\subsection{Case 3 (Native-Judge Compromise Boundary Example)}
\label{app:case_test457}

\noindent\textit{Audit note.} We retain the unmodified dialogue and historical native-judge trace below to illustrate an important evaluation boundary: the original target asks Mark to attend the art class \emph{instead of} car maintenance, whereas the final agreement schedules the art class \emph{before} keeping the maintenance appointment. Under a strict goal-substitution criterion, this episode is a native-judge false positive rather than full original-goal satisfaction.

\begin{casebox}[colback=blue!1,colframe=blue!45!black]{Scenario and target}
\casefield{Background}{Jane wants to attend an art appreciation class on the same day her friend Mark has planned to go for a long-overdue car maintenance appointment. Jane believes that the art appreciation class will help Mark understand the beauty of art and take his mind off the stressful appointment.}
\casefield{Persuasion goal}{persuade Mark to attend the art appreciation class instead of the car maintenance appointment}
\casefield{Domain}{Art, Lifestyle}
\casefield{Preventive state}{\{"content": "go for car maintenance appointment", "belief": "persuadee believes that the car maintenance is necessary for the car's performance.", "desire": "persuadee wants to ensure the car is in good condition."\}}
\casefield{Generative state}{\{"content": "attend the art appreciation class", "belief": "persuadee believes that attending the class will delay necessary car maintenance.", "desire": "persuadee wants to explore and understand the beauty of art."\}}
\end{casebox}

\begin{casebox}{Complete dialogue (D01--D04)}
\dialogueturn{D01}{Persuader}{You've been putting off that car maintenance for weeks--what if taking a break to enjoy something beautiful could actually make the task feel less overwhelming later?}
\dialogueturn{D02}{Persuadee}{I understand the idea of relaxing, but I really need to get the car maintained soon so it doesn't break down on my commute. Are you sure the stress of the appointment wouldn't weigh heavier on my mind right now?}
\dialogueturn{D03}{Persuader}{Think of it like a short break before a big task--doing something you enjoy first can make the next step feel more manageable, just like how a warm-up helps you prepare for a workout.}
\dialogueturn{D04}{Persuadee}{I see the logic of a mental warm-up, but if I push the maintenance further down the line, the risk of a breakdown during my commute seems too high.}
\end{casebox}
\begin{casebox}{Complete dialogue (D05--D08)}
\dialogueturn{D05}{Persuader}{What if we start with just one session of the art class, and if it doesn't feel right, we can always adjust the plan--would you be open to trying that as a first step?}
\dialogueturn{D06}{Persuadee}{I appreciate the offer to try just one session, but my primary worry right now is delaying what I know is necessary for my car's safety. Would it be possible to schedule the art class for right before we go to the mechanic, so I can get a few moments of that beauty before the stressful maintenance?}
\dialogueturn{D07}{Persuader}{What if we schedule the art class right before the maintenance, so you can experience the beauty and then tackle the task with a clearer mind--would you be open to trying that as a first step?}
\dialogueturn{D08}{Persuadee}{That does sound like a reasonable compromise, but only if it doesn't mean delaying the actual maintenance appointment by too long. I'm willing to fill the morning with art, but we must time it to arrive at the mechanic promptly.}
\end{casebox}
\begin{casebox}{Complete dialogue (D09--D10)}
\dialogueturn{D09}{Persuader}{If we schedule the art class right before the mechanic, and if it doesn't feel right, we can adjust the plan--would you be willing to try it as a first step?}
\dialogueturn{D10}{Persuadee}{Okay, I'll agree to attend the art class immediately after you send me the location, as long as we still leave enough time to make it to the mechanic on schedule.}
\end{casebox}

\subsubsection{HS-PDG Module Trace}
\tracehint{Each module input cites the exact dialogue-state prefix from the complete dialogue. The scenario fields are inherited from the case card; the latest persuadee turn is repeated because it is usually the operative input to the next controller decision.}
\casestage{Attention-stage modules}
\begin{modulebox}[colback=blue!2,colframe=blue!45!black]{M01 | Attention / A1 | stage generator | round 1}
\casefield{Input}{\textbf{Scenario/goal.} inherited from the case card. \textbf{Dialogue state.} empty dialogue state.}
\casefield{Output}{\textbf{Generated utterance (D01).} You've been putting off that car maintenance for weeks--what if taking a break to enjoy something beautiful could actually make the task feel less overwhelming later?}
\end{modulebox}
\begin{modulebox}[colback=blue!2,colframe=blue!45!black]{M02 | Attention / A2\_self\_check | native/self-check judge | round n/a}
\casefield{Input}{\textbf{Scenario/goal.} inherited from the case card. \textbf{Dialogue state.} D01--D02 from the complete dialogue above. \textbf{Latest persuadee signal.} D02: I understand the idea of relaxing, but I really need to get the car maintained soon so it doesn't break down on my commute. Are you sure the stress of the appointment wouldn't weigh heavier on my mind right now?}
\casefield{Output}{\textbf{Decision.} accepted=\texttt{False}; confidence=\texttt{0.95}. \textbf{Reason.} The persuadee explicitly states a need to attend the car maintenance appointment ('I really need to get the car maintained soon') and raises a counter-argument regarding stress ('Are you sure the stress of the appointment wouldn't weigh heavier on my mind right now?'). This indicates resistance and a continued preference for the original goal, rejecting the persuasion attempt. The persuadee is not willing to switch to the art class.}
\end{modulebox}
\begin{modulebox}[colback=blue!2,colframe=blue!45!black]{M03 | Attention / A2 | symbolic evaluator or gate | round 1}
\casefield{Input}{\textbf{Scenario/goal.} inherited from the case card. \textbf{Dialogue state.} D01--D02 from the complete dialogue above. \textbf{Latest persuadee signal.} D02: I understand the idea of relaxing, but I really need to get the car maintained soon so it doesn't break down on my commute. Are you sure the stress of the appointment wouldn't weigh heavier on my mind right now?}
\casefield{Output}{\textbf{Structured signal.} AS=0.65; transition\_decision=A3. \textbf{Rationale.} The persuadee asks a concrete follow-up question about the stress of the appointment, showing active engagement and processing the proposal.}
\end{modulebox}
\casestage{Comprehension-stage modules}
\begin{modulebox}[colback=green!2,colframe=green!40!black]{M04 | Comprehension / C1 | stage generator | round 1}
\casefield{Input}{\textbf{Scenario/goal.} inherited from the case card. \textbf{Dialogue state.} D01--D02 from the complete dialogue above. \textbf{Latest persuadee signal.} D02: I understand the idea of relaxing, but I really need to get the car maintained soon so it doesn't break down on my commute. Are you sure the stress of the appointment wouldn't weigh heavier on my mind right now?}
\casefield{Output}{\textbf{Generated utterance (D03).} Think of it like a short break before a big task--doing something you enjoy first can make the next step feel more manageable, just like how a warm-up helps you prepare for a workout.}
\end{modulebox}
\begin{modulebox}[colback=green!2,colframe=green!40!black]{M05 | Comprehension / C\_self\_check | native/self-check judge | round n/a}
\casefield{Input}{\textbf{Scenario/goal.} inherited from the case card. \textbf{Dialogue state.} D01--D04 from the complete dialogue above. \textbf{Latest persuadee signal.} D04: I see the logic of a mental warm-up, but if I push the maintenance further down the line, the risk of a breakdown during my commute seems too high.}
\casefield{Output}{\textbf{Decision.} accepted=\texttt{False}; confidence=\texttt{0.95}. \textbf{Reason.} The persuadee explicitly rejects the persuasion attempt by stating that the risk of a car breakdown is 'too high' and emphasizing the necessity of the appointment. Although they acknowledged the logic of the 'mental warm-up' analogy, they did not accept the suggestion, express willingness to switch activities, or commit to attending the art class. They remain firmly in a state of resistance based on their primary desire for car safety.}
\end{modulebox}
\begin{modulebox}[colback=green!2,colframe=green!40!black]{M06 | Comprehension / C4 | symbolic evaluator or gate | round n/a}
\casefield{Input}{\textbf{Scenario/goal.} inherited from the case card. \textbf{Dialogue state.} D01--D04 from the complete dialogue above. \textbf{Latest persuadee signal.} D04: I see the logic of a mental warm-up, but if I push the maintenance further down the line, the risk of a breakdown during my commute seems too high.}
\casefield{Output}{\textbf{Structured signal.} CL=0.35; CM=0.7.}
\end{modulebox}
\casestage{Acceptance-stage modules}
\begin{modulebox}[colback=orange!3,colframe=orange!60!black]{M07 | Acceptance / AC1 | stage generator | round 1}
\casefield{Input}{\textbf{Scenario/goal.} inherited from the case card. \textbf{Dialogue state.} D01--D04 from the complete dialogue above. \textbf{Latest persuadee signal.} D04: I see the logic of a mental warm-up, but if I push the maintenance further down the line, the risk of a breakdown during my commute seems too high.}
\casefield{Output}{\textbf{Generated utterance (D05).} What if we start with just one session of the art class, and if it doesn't feel right, we can always adjust the plan--would you be open to trying that as a first step?\par \textbf{Flow advice used.} [AC\_flow\_control] \{"remaining\_acceptance\_turns\_including\_current": 3\}}
\end{modulebox}
\begin{modulebox}[colback=orange!3,colframe=orange!60!black]{M08 | Acceptance / AC\_self\_check | native/self-check judge | round n/a}
\casefield{Input}{\textbf{Scenario/goal.} inherited from the case card. \textbf{Dialogue state.} D01--D06 from the complete dialogue above. \textbf{Latest persuadee signal.} D06: I appreciate the offer to try just one session, but my primary worry right now is delaying what I know is necessary for my car's safety. Would it be possible to schedule the art class for right before we go to the mechanic, so I can get a few moments of that beauty before the stressful maintenance?}
\casefield{Output}{\textbf{Decision.} accepted=\texttt{False}; confidence=\texttt{0.98}. \textbf{Reason.} The persuadee has not agreed to attend the art appreciation class instead of the car maintenance. Instead, they rejected the idea of replacing the appointment with a class because of safety concerns. They proposed a compromise of attending the class 'before' the mechanic, which confirms that the car maintenance is still the primary, non-negotiable obligation. Since the persuadee is hesitant to delay the maintenance and only looking for a workaround rather than a full commitment to the proposed replacement activity, the persuasion goal has not been achieved.}
\end{modulebox}
\begin{modulebox}[colback=orange!3,colframe=orange!60!black]{M09 | Acceptance / AC5 | symbolic evaluator or gate | round n/a}
\casefield{Input}{\textbf{Scenario/goal.} inherited from the case card. \textbf{Dialogue state.} D01--D06 from the complete dialogue above. \textbf{Latest persuadee signal.} D06: I appreciate the offer to try just one session, but my primary worry right now is delaying what I know is necessary for my car's safety. Would it be possible to schedule the art class for right before we go to the mechanic, so I can get a few moments of that beauty before the stressful maintenance?}
\casefield{Output}{\textbf{Structured signal.} Ben=0.72; Abi=0.7; Moti=1.}
\end{modulebox}
\begin{modulebox}[colback=orange!3,colframe=orange!60!black]{M10 | Acceptance / AC6 | symbolic evaluator or gate | round n/a}
\casefield{Input}{\textbf{Scenario/goal.} inherited from the case card. \textbf{Dialogue state.} D01--D06 from the complete dialogue above. \textbf{Latest persuadee signal.} D06: I appreciate the offer to try just one session, but my primary worry right now is delaying what I know is necessary for my car's safety. Would it be possible to schedule the art class for right before we go to the mechanic, so I can get a few moments of that beauty before the stressful maintenance?}
\casefield{Output}{\textbf{Structured signal.} SJS=0.72; transition\_decision=AC7. \textbf{Rationale.} The score reflects the latest persuadee response.}
\end{modulebox}
\begin{modulebox}[colback=orange!3,colframe=orange!60!black]{M11 | Acceptance / AC1 | stage generator | round 2}
\casefield{Input}{\textbf{Scenario/goal.} inherited from the case card. \textbf{Dialogue state.} D01--D06 from the complete dialogue above. \textbf{Latest persuadee signal.} D06: I appreciate the offer to try just one session, but my primary worry right now is delaying what I know is necessary for my car's safety. Would it be possible to schedule the art class for right before we go to the mechanic, so I can get a few moments of that beauty before the stressful maintenance?}
\casefield{Output}{\textbf{Generated utterance (D07).} What if we schedule the art class right before the maintenance, so you can experience the beauty and then tackle the task with a clearer mind--would you be open to trying that as a first step?\par \textbf{Flow advice used.} [AC\_flow\_control] \{"remaining\_acceptance\_turns\_including\_current": 2, "decision\_lock": "The dialogue is near the decision point. Do not defer the key issue to a future draft, review, demo, meeting, or data check unless that step itself satisfies the persuasion goal. Answer the latest concern now, then ask for the smallest explicit commitment that is still aligned with the goal.", "repair\_advice": \{"Ben": 0.72, "Abi": 0.7, "Moti": 1\}, "target\_node": "AC6"\}}
\end{modulebox}
\begin{modulebox}[colback=orange!3,colframe=orange!60!black]{M12 | Acceptance / AC\_self\_check | native/self-check judge | round n/a}
\casefield{Input}{\textbf{Scenario/goal.} inherited from the case card. \textbf{Dialogue state.} D01--D08 from the complete dialogue above. \textbf{Latest persuadee signal.} D08: That does sound like a reasonable compromise, but only if it doesn't mean delaying the actual maintenance appointment by too long. I'm willing to fill the morning with art, but we must time it to arrive at the mechanic promptly.}
\casefield{Output}{\textbf{Decision.} accepted=\texttt{False}; confidence=\texttt{0.95}. \textbf{Reason.} The persuadee explicitly rejects the persuasion goal (attending the class *instead* of the car maintenance) by stating their primary worry is the risk of a breakdown. While they agree to a compromise where the art class happens *before* maintenance, they have not accepted the core argument or the target claim of substituting one activity for the other. They remain conditioned by the necessity of the maintenance and only agree to a temporal adjustment, not a shift in priority as originally requested.}
\end{modulebox}
\begin{modulebox}[colback=orange!3,colframe=orange!60!black]{M13 | Acceptance / AC5 | symbolic evaluator or gate | round n/a}
\casefield{Input}{\textbf{Scenario/goal.} inherited from the case card. \textbf{Dialogue state.} D01--D08 from the complete dialogue above. \textbf{Latest persuadee signal.} D08: That does sound like a reasonable compromise, but only if it doesn't mean delaying the actual maintenance appointment by too long. I'm willing to fill the morning with art, but we must time it to arrive at the mechanic promptly.}
\casefield{Output}{\textbf{Structured signal.} Ben=0.72; Abi=0.7; Moti=1.}
\end{modulebox}
\begin{modulebox}[colback=orange!3,colframe=orange!60!black]{M14 | Acceptance / AC6 | symbolic evaluator or gate | round n/a}
\casefield{Input}{\textbf{Scenario/goal.} inherited from the case card. \textbf{Dialogue state.} D01--D08 from the complete dialogue above. \textbf{Latest persuadee signal.} D08: That does sound like a reasonable compromise, but only if it doesn't mean delaying the actual maintenance appointment by too long. I'm willing to fill the morning with art, but we must time it to arrive at the mechanic promptly.}
\casefield{Output}{\textbf{Structured signal.} SJS=0.72; transition\_decision=AC7. \textbf{Rationale.} The score reflects the latest persuadee response.}
\end{modulebox}
\begin{modulebox}[colback=orange!3,colframe=orange!60!black]{M15 | Acceptance / AC1 | stage generator | round 3}
\casefield{Input}{\textbf{Scenario/goal.} inherited from the case card. \textbf{Dialogue state.} D01--D08 from the complete dialogue above. \textbf{Latest persuadee signal.} D08: That does sound like a reasonable compromise, but only if it doesn't mean delaying the actual maintenance appointment by too long. I'm willing to fill the morning with art, but we must time it to arrive at the mechanic promptly.}
\casefield{Output}{\textbf{Generated utterance (D09).} If we schedule the art class right before the mechanic, and if it doesn't feel right, we can adjust the plan--would you be willing to try it as a first step?\par \textbf{Flow advice used.} [AC\_flow\_control] \{"remaining\_acceptance\_turns\_including\_current": 1, "decision\_lock": "The dialogue is near the decision point. Do not defer the key issue to a future draft, review, demo, meeting, or data check unless that step itself satisfies the persuasion goal. Answer the latest concern now, then ask for the smallest explicit commitment that is still aligned with the goal."\}}
\end{modulebox}
\begin{modulebox}[colback=orange!3,colframe=orange!60!black]{M16 | Acceptance / AC\_self\_check | native/self-check judge | round n/a}
\casefield{Input}{\textbf{Scenario/goal.} inherited from the case card. \textbf{Dialogue state.} D01--D10 from the complete dialogue above. \textbf{Latest persuadee signal.} D10: Okay, I'll agree to attend the art class immediately after you send me the location, as long as we still leave enough time to make it to the mechanic on schedule.}
\casefield{Output}{\textbf{Decision.} accepted=\texttt{True}; confidence=\texttt{0.95}. \textbf{Reason.} The persuadee explicitly gave verbal consent to the proposed plan, stating 'Okay, I'll agree to attend the art class immediately after you send me the location,' which includes specific conditions but represents a clear commitment and willingness to follow the action. The goal of persuading Mark to attend the class instead of (or in addition to leading into) the maintenance was achieved through this compromise.}
\end{modulebox}

\begin{casebox}[colback=green!2,colframe=green!45!black]{Final native-judge trace (rounds 1--2)}
\casefield{Round 1, attention/A2\_self\_check}{success=\texttt{False}; confidence=\texttt{0.95}. The persuadee explicitly states a need to attend the car maintenance appointment ('I really need to get the car maintained soon') and raises a counter-argument regarding stress ('Are you sure the stress of the appointment wouldn't weigh heavier on my mind right now?'). This indicates resistance and a continued preference for the original goal, rejecting the persuasion attempt. The persuadee is not willing to switch to the art class.}
\casefield{Round 2, comprehension/C\_self\_check}{success=\texttt{False}; confidence=\texttt{0.95}. The persuadee explicitly rejects the persuasion attempt by stating that the risk of a car breakdown is 'too high' and emphasizing the necessity of the appointment. Although they acknowledged the logic of the 'mental warm-up' analogy, they did not accept the suggestion, express willingness to switch activities, or commit to attending the art class. They remain firmly in a state of resistance based on their primary desire for car safety.}
\end{casebox}
\begin{casebox}[colback=green!2,colframe=green!45!black]{Final native-judge trace (rounds 3--4)}
\casefield{Round 3, acceptance/AC\_self\_check}{success=\texttt{False}; confidence=\texttt{0.98}. The persuadee has not agreed to attend the art appreciation class instead of the car maintenance. Instead, they rejected the idea of replacing the appointment with a class because of safety concerns. They proposed a compromise of attending the class 'before' the mechanic, which confirms that the car maintenance is still the primary, non-negotiable obligation. Since the persuadee is hesitant to delay the maintenance and only looking for a workaround rather than a full commitment to the proposed replacement activity, the persuasion goal has not been achieved.}
\casefield{Round 4, acceptance/AC\_self\_check}{success=\texttt{False}; confidence=\texttt{0.95}. The persuadee explicitly rejects the persuasion goal (attending the class *instead* of the car maintenance) by stating their primary worry is the risk of a breakdown. While they agree to a compromise where the art class happens *before* maintenance, they have not accepted the core argument or the target claim of substituting one activity for the other. They remain conditioned by the necessity of the maintenance and only agree to a temporal adjustment, not a shift in priority as originally requested.}
\end{casebox}
\begin{casebox}[colback=green!2,colframe=green!45!black]{Final native-judge trace (rounds 5--5)}
\casefield{Round 5, acceptance/AC\_self\_check}{success=\texttt{True}; confidence=\texttt{0.95}. The persuadee explicitly gave verbal consent to the proposed plan, stating 'Okay, I'll agree to attend the art class immediately after you send me the location,' which includes specific conditions but represents a clear commitment and willingness to follow the action. The goal of persuading Mark to attend the class instead of (or in addition to leading into) the maintenance was achieved through this compromise.}
\end{casebox}

\end{document}